%% file: main.tex
\pdfoutput=1
\documentclass[11pt]{article}

\usepackage[preprint]{official-acl-template/acl}

\usepackage{times}
\usepackage{latexsym}
\usepackage[T1]{fontenc}
\usepackage[utf8]{inputenc}
\usepackage{microtype}
\usepackage{inconsolata}
\usepackage{graphicx}
\usepackage{stfloats}
\usepackage{amsmath,amssymb,amsthm}
\usepackage{booktabs}
\usepackage{multirow}
\usepackage{array}
\usepackage{colortbl}
\usepackage{makecell}
\usepackage{hhline}
\usepackage{tabularx}
\usepackage{pifont}
\usepackage{enumitem}
\usepackage{subcaption}

\newcolumntype{L}[1]{>{\raggedright\arraybackslash}p{#1}}
\newcolumntype{C}{>{\centering\arraybackslash}X}
\newcolumntype{R}{>{\raggedleft\arraybackslash}X}
\newcolumntype{Y}{>{\raggedright\arraybackslash}X}
\newcolumntype{Z}{>{\leavevmode\hbox\bgroup}X<{\egroup}}

\newcommand{\ie}{\textit{i}.\textit{e}.}

\newcommand{\myhyperlink}[3][black]{\hyperlink{#2}{\color{#1}{#3}}}

\makeatletter
\newcommand{\tableXwidth}{\TX@col@width}
\makeatother
\newcommand{\graymergedcell}[2]{%
  \begingroup
  \setbox0=\hbox{#2}%
  \rlap{\makebox[\wd0][c]{\smash{\color{hdrgray}%
    \rule[-\dp\strutbox]{\dimexpr#1+2\tabcolsep-2\arrayrulewidth\relax}{\dimexpr\ht\strutbox+\dp\strutbox\relax}}}}%
  \box0
  \endgroup}
\newcommand{\graymergedtext}[2]{%
  \begingroup
  \setbox2=\hbox{#1}%
  \graymergedcell{\wd2}{#2}%
  \endgroup}

\input{math_commands}

\title{CanonSpan: Diagnosing Silent Span Failures\\
under Unicode Equivalence}

\author{
  Haochen Shi$^{1}$, \quad Lin Li$^{2,\dagger}$, \quad Jiahui Li$^{3}$, \quad Xuan Luo$^{1}$ \\
  $^{1}$The Hong Kong Polytechnic University \\
  $^{2}$The Hong Kong University of Science and Technology \\
  $^{3}$Ant Group \\
  \texttt{\{24130819d, 24110248d\}@connect.polyu.hk}, \quad \texttt{lllidy@ust.hk} \\
  $^{\dagger}$Corresponding author.
}

\begin{document}
\maketitle

\input{sections/0_abstract}

\input{sections/1_introduction}
\input{sections/2_related_work}
\input{sections/3_contract}
\input{sections/4_audit_design}
\input{sections/5_results}
\input{sections/6_analysis}
\input{sections/8_limitations}
\input{sections/9_ethics}

\bibliography{references}

\clearpage
\appendix
\input{sections/A_appendix}

\clearpage
\setcounter{table}{0}
\renewcommand{\thetable}{S\arabic{table}}
\renewcommand{\theHtable}{S\arabic{table}}
\input{supplementary_archival_body}

\end{document}

%% file: math_commands.tex
\newcommand{\nfc}{\textsc{nfc}}
\newcommand{\nfd}{\textsc{nfd}}
\newcommand{\egc}{\textsc{egc}}
\newcommand{\pcrit}{\mathrm{P1}}

\newcommand{\ind}{\mathbf{1}}
\newcommand{\canon}{\mathrel{\approx_{N}}}
\newcommand{\spancorr}{\mathrel{\leftrightarrow_{N}}}

\definecolor{hdrgray}{gray}{0.85}

\definecolor{gainblue}{HTML}{4263A5}

\newcommand{\kc}{KC}

%% file: sections/0_abstract.tex
\begin{abstract}
Accurate span correspondence is essential for named entity recognition (NER) and extractive question answering, yet canonically equivalent Unicode encodings can differ in character coordinates, causing silent supervision loss or truncated predicted spans. We introduce \textbf{CanonSpan}, a diagnostic protocol pairing raw and NFC-normalized texts with exactly remapped annotations while fixing the tokenizer, settings, and consumer. Paired tests reveal consumer-dependent failures despite identical token offsets, including in \texttt{run\_qa}, spacy-transformers, and GLiNER. Normalizer interventions isolate normalization as a cause: replacing Qwen2.5-0.5B's normalizer eliminates all 1,646 alignment support flips, while NFC grafting into three unaffected tokenizers reproduces them with vocabulary and merges fixed. Keep-and-Close preserves labels and restores final grapheme boundaries, gaining 17--23 F1 over endpoint labeling in four affected Yoruba NER configurations, while canonical grounding adds 15--25 F1 over exact-string lookup whenever LLM outputs and source text differ in Unicode form across nine models from five families.
\end{abstract}

%% file: sections/1_introduction.tex
\section{Introduction}
\label{sec:introduction}

In named entity recognition (NER) and extractive question answering (QA),
annotations identify spans in the source text \citep{adelani2022masakhaner,ruder2023xtremeup,palenmichel2025openner}. These tasks rely on accurate
\textit{span correspondence} between annotated content, model inputs and
returned source spans \citep{zaratiana2024gliner}. Maintaining this correspondence preserves entity or
answer supervision during training and the predicted content during inference.

However, maintaining such correspondence is not always straightforward,
as normalization and tokenization may change the coordinates of annotated
spans while training labels and predicted spans must preserve their content
\citep{dridan-oepen-2012-tokenization,eckart-de-castilho-etal-2017-representation}.
This challenge is particularly relevant under Unicode canonical equivalence,
where the same textual content can have different code-point representations.
For example, \emph{\'e} can be one composed code point (NFC) or \emph{e}
followed by a combining acute accent (NFD) \citep{whistler2025uax15}.
Failures to preserve this correspondence can turn usable annotations into background labels
during training or truncate predicted source spans during inference.

\begin{figure*}[!t]
    \centering
    \includegraphics[width=0.95\linewidth]{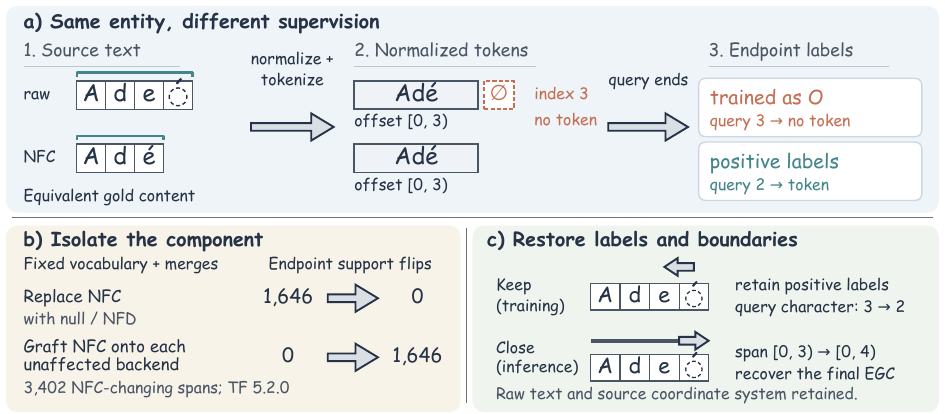}
    \caption{Endpoint supervision loss and repair.
    (a) Missing token address under an endpoint consumer (schematic tokens).
    (b) Alignment support flips under Qwen2.5-0.5B normalizer replacement and NFC grafts into XLM-R, mT5 and mBERT separately (Transformers 5.2.0).
    (c) Keep retains gold training labels, and gold-free Close extends predicted span ends. Teal marks gold spans, and dashed orange marks missing addresses.}
    \label{fig:framework}
\end{figure*}

These failures can occur silently. As seen in Figure~\ref{fig:framework}a,
synthetic Yoruba \emph{Ad\'e} contains A, d, e and a combining acute accent.
Normalization leaves no token mapped to the final accent's position (a missing
\emph{token address}), so code querying both gold endpoints labels the intact annotation as background
\texttt{O}. We call this downstream code a \emph{consumer}. Our endpoint
consumer implements this rule using Transformers' released alignment interface.
In contrast, Transformers' word-level \texttt{run\_ner} recipe preserves
supervision across equivalent encodings in our paired tests, indicating
that failures also depend on how alignment information is used. This discrepancy
raises three questions:
\hypertarget{canonspan-q1}{\ding{182}} \textbf{\textit{Where}} does span processing fail under canonically equivalent encodings?
\hypertarget{canonspan-q2}{\ding{183}} \textbf{\textit{Why}} do these failures occur?
\hypertarget{canonspan-q3}{\ding{184}} \textbf{\textit{What}} can targeted repairs recover?

To address these questions, we introduce \textbf{CanonSpan}, a diagnostic protocol for identifying failures in \textbf{\underline{Canon}}ical \textbf{\underline{Span}} correspondence across equivalent Unicode encodings. Specifically, CanonSpan pairs each source text with its NFC-normalized counterpart and remaps the gold annotations accordingly, preserving the annotated content while allowing its character coordinates to change. Here, two spans correspond when their contents, the text preceding them and the text following them are respectively canonically equivalent~\citep{whistler2025uax15}. Both spans must begin and end at extended grapheme cluster (EGC) boundaries, which keep base characters and their combining marks together~\citep{hadley2025uax29}. With the tokenizer, its settings, and the consumer fixed across each pair, CanonSpan examines whether training supervision and reconstructed spans preserve the annotated content (\S\ref{sec:contract}--\S\ref{sec:design}). Building on this paired design, our investigation proceeds through three complementary stages: \emph{Paired span tests} to locate failures, \emph{Normalizer interventions} to identify their causes, and \emph{Targeted repairs} to assess recovery.

First, to locate failures in \myhyperlink{canonspan-q1}{\ding{182}},
\textbf{\textit{Paired span tests}} distinguish lost supervision from incomplete
content recovery (\S\ref{sec:paired-span-tests}, \S\ref{sec:q1}). An \emph{alignment support flip}
occurs when a consumer can construct a gold-span token interval in only one
encoding. Comparing consumers reveals different outcomes from the same
token offsets. Failures also occur in the released \texttt{run\_qa} feature builder,
spacy-transformers and GLiNER.
These tests locate failures, motivating component controls to identify their cause.

To identify a cause in \myhyperlink{canonspan-q2}{\ding{183}},
we conduct \textbf{\textit{Normalizer interventions}} by replacing or grafting this component with
vocabulary and merges fixed (\S\ref{sec:normalizer-interventions}, \S\ref{sec:q2}).
Under Transformers 5.2.0, replacing Qwen2.5-0.5B's normalizer removes all
1,646 endpoint alignment support flips among 3,402 NFC-changing MasakhaNER-X spans. Grafting NFC into each of
three unaffected tokenizers creates the same flips (Figure~\ref{fig:framework}b).
Library versions matter as well: XLM-R's tokenizer leaves final marks without
token mappings under Transformers 4.57.6, whereas 5.2.0 loads a different
normalizer that preserves these mappings.

Finally, to repair these losses in \myhyperlink{canonspan-q3}{\ding{184}}, we investigate \textbf{\textit{Targeted repairs}} that act on the failing operations (\S\ref{sec:repair}, \S\ref{sec:q3}, and \S\ref{sec:beyond}). For token-classification NER pipelines, we introduce two complementary repairs (\ie, \textbf{\textit{Keep}} and \textbf{\textit{Close}}) targeting training-time supervision and inference-time span reconstruction. \textbf{\textit{Keep}} retains positive
training labels using characters inside gold spans that map to tokens.
\textbf{\textit{Close}} extends predicted span ends to include trailing marks
with no token during inference (Figure~\ref{fig:framework}c). Together,
Keep-and-Close (\kc{}) preserves raw text and gains 17--23 full-test F1 over
endpoint labeling across four model configurations with endpoint loss, trained on
all Yoruba records. Further three-seed mDeBERTa-v3 controls, spanning graded decomposition
in Yoruba and controlled decomposition in Korean, show that retaining
positive labels can recover accuracy with inputs and decoding fixed
(\S\ref{sec:q3}).
For entity strings generated by LLMs, \textbf{\textit{Canonical grounding}}
matches equivalent spellings to unique source occurrences. With generations
fixed, it adds 15--25 F1 on the full Yoruba test over exact-string source
lookup across four Qwen models. Expanding to nine models across five
families shows that the loss follows a Unicode-form mismatch between model
output and source text, not the model family.

Overall, our main contributions are threefold:
\begin{itemize}[leftmargin=*]
\item We introduce \textbf{CanonSpan}, whose \textbf{\textit{Paired span tests}}
separate lost supervision from incomplete content recovery and show that
outcomes depend on the consumer as well as the tokenizer.
\item Our \textbf{\textit{Normalizer interventions}} show that normalization
can switch alignment support loss on and off with vocabulary and merges fixed.
\item Our \textbf{\textit{Targeted repairs}} preserve training supervision and
recover source content, while controlled studies connect retained labels
to task accuracy.
\end{itemize}

%% file: sections/2_related_work.tex
\section{Related Work}
\label{sec:related}

\paragraph{Unicode representation and normalization.}
Unicode preprocessing must account for script-specific encodings
\citep{ansary2024unicode}. Removing diacritics can discard meaningful
distinctions \citep{gorman2025diacritics}.
\citet{boucher2022badcharacters} attack NLP systems with visually
imperceptible changes, which need not preserve canonical equivalence.
\citet{vandergoot2026bytes} surveys pipeline normalizers and finds reduced
language-identification accuracy after normalization in a character n-gram model.
\citet{swarna2026orthographic} measures NFC/NFD token-count differences,
whereas we test whether annotated spans retain supervision and source
coordinates across canonically equivalent texts.

\paragraph{Tokenizer evaluation and extraction.}
\citet{rust2021tokenizer} connect segmentation to multilingual NER
and QA performance. TokSuite \citep{altintas2026toksuite} compares tokenizer
choices through controlled training and multilingual perturbations.
Grapheme Pair Encoding starts token merges from grapheme clusters
\citep{velayuthan2025egalitarian}.
\citet{zheng2025brokentokens} vary token segmentation while keeping the
string fixed. Our paired tests vary its Unicode encoding.
For generative extraction, \citet{sun2023tokenization} align answer
tokenization with the context during training. We evaluate label projection and decoding, then test source grounding
with generated outputs fixed.

\paragraph{Offset alignment and span supervision.}
Alignment interfaces link processed text to source positions. REPP tracks
rewritten tokens \citep{dridan-oepen-2012-tokenization}.
Annotation interchange separates normalized token forms from source offsets
\citep{eckart-de-castilho-etal-2017-representation}.
Hugging Face and OpenNLP expose alignment between processed and source
coordinates \citep{huggingface2026normalizers,huggingface2026batchencoding,apache2026opennlpmanual},
while spaCy maps character offsets to token labels \citep{spacy2026offsets}.
We compare consumers using these alignments and intervene on tokenizer
components to locate losses of supervision or source content.

%% file: sections/3_contract.tex
\section{Defining Span Correspondence}
\label{sec:contract}

\subsection{Canonical span correspondence}
\label{sec:corr}

Equivalent encodings can place the same content at different coordinates.
We use zero-based code-point indices and exclusive span ends. Byte spans are converted
to code-point offsets (Appendix~\ref{sec:appendix-contract}). Tokenizer offsets index the exact
input string. Let $N$ denote \nfc{} and write $u\canon v$ when $N(u)=N(v)$.
Following UAX~\#15, an offset $p$ in $x$ has candidate counterparts
\begin{equation}
 \Gamma_{x\rightarrow y}(p)=
 \left\{q\in\mathcal{U}(y)\ \middle|\
 \substack{x[:p]\canon y[:q],\\x[p:]\canon y[q:]}
 \right\},
 \label{eq:offset-candidates}
\end{equation}
where $\mathcal{U}(y)=\{0,\ldots,|y|\}$ is the set of code-point boundaries.
An offset inside a composed or reordered cluster may have no counterpart.
An existing counterpart is unique (Appendix~\ref{sec:appendix-contract}).
We also require annotation endpoints to lie on UAX~\#29 extended grapheme
cluster (EGC) boundaries, denoted $\mathcal{B}_{\egc}(x)$. An EGC
approximates a user-perceived character, keeping a base and its combining
marks together. For nonempty spans,
\begin{equation}
 [x;a,b)\spancorr[y;a',b')
 \label{eq:span-correspondence}
\end{equation}
holds iff the following conditions all hold. First, $x\canon y$
and all four endpoints lie in their $\mathcal{B}_{\egc}$ sets.
Their offsets satisfy $\Gamma_{x\rightarrow y}(a)=\{a'\}$ and
$\Gamma_{x\rightarrow y}(b)=\{b'\}$. The prefix, interior and suffix also
correspond: $x[:a]\canon y[:a']$, $x[a:b]\canon y[a':b']$ and
$x[b:]\canon y[b':]$. We call Eq.~\ref{eq:span-correspondence}
\emph{canonical span correspondence}. This contract combines Unicode
equivalence with whole-grapheme annotations.

For example, the contract accepts the different endpoints of composed
\emph{\'e} and decomposed \emph{e} plus an acute accent, but rejects a cut
between the base and accent.

\subsection{Measuring consumer failures}
\label{sec:consumers}

A tokenization can succeed while its labels change. A \emph{supervision
consumer} turns text, a gold span and tokenizer metadata into supervision.
From token offsets $o_i=[\ell_i,r_i)$, it reconstructs the source interval
$H_{ij}=[\ell_i,r_j)$, called the offset hull, using the first selected
token's start and the last's end. A source character is \emph{addressed}
when Transformers' \texttt{BatchEncoding.char\_to\_token} returns a token
index for it. Our \emph{endpoint} consumer queries this interface for the
first and last gold characters, then calls \texttt{token\_to\_chars} on the
two returned tokens. A missing
mapping or a hull that does not enclose gold leaves the span unsupported.

Our endpoint consumer uses a released interface but differs from the
word-level \texttt{word\_ids} recipe \citep{huggingface2026tokenclassification}.
To test dependence on token selection, three other consumers reuse the
same token offsets.
\emph{Minimum enclosing} selects the smallest token interval enclosing
gold, while \emph{strict boundary} requires a hull exactly matching gold.
\emph{Any overlap} selects all intersecting tokens
(Appendix~\ref{sec:appendix-endpoints}).

To compare consumers on a common basis, a \emph{cell} is an annotation--tokenizer pair evaluated under a specified consumer. For each encoding $q\in\{\mathrm{raw},\mathrm{nfc}\}$, let $z_q$ denote the input, $[a_q,b_q)$ its gold interval, and $H_q$ the consumer's offset hull, if available. We measure span support and content recovery using
\begin{equation}
\begin{aligned}
S_q &= \ind[H_q\text{ exists}],\\
C_q &= \ind[S_q\land N(z_q[H_q])=N(z_q[a_q:b_q])].
\end{aligned}
\label{eq:arm-predicates}
\end{equation}
Here, $S_q$ indicates whether the consumer supports the span, and $C_q$ whether the reconstructed content is canonically equivalent to the gold surface. Across equivalent encodings, we compute
\begin{equation}
\begin{aligned}
\Delta_S &= S_{\mathrm{raw}}\oplus S_{\mathrm{nfc}},\\
\Delta_C &= S_{\mathrm{raw}}S_{\mathrm{nfc}}(C_{\mathrm{raw}}\oplus C_{\mathrm{nfc}}).
\end{aligned}
\label{eq:critical-endpoints}
\end{equation}
$\Delta_S=1$ is an \emph{alignment support flip}, and $\Delta_C=1$ a \emph{reconstruction flip}, counted only when both encodings support the span. For consumer $c$, the critical-change indicator is $\pcrit(c)=\Delta_S\lor\Delta_C$ on each cell. Since $\pcrit=0$ may indicate stable success or stable failure, we also report $S_q$ and $C_q$ for each encoding.

Two mechanisms can produce alignment support flips. A \emph{boundary shift} changes token boundaries
so a consumer admits gold in only one encoding (\S\ref{sec:q1}). An
\emph{orphaned mark} has no token address, leaving the endpoint consumer
with $S_q=0$ (Figure~\ref{fig:framework}a, \S\ref{sec:q2}).

%% file: sections/4_audit_design.tex
\section{CanonSpan: Diagnostic Protocols and Repairs}
\label{sec:design}

\subsection{Paired span tests}
\label{sec:paired-span-tests}
For \myhyperlink{canonspan-q1}{\ding{182}}, \emph{raw--NFC pairs} compare observed
text and spans with exactly remapped \nfc{} counterparts
(Eq.~\ref{eq:span-correspondence}), fixing the tokenizer, settings and consumer
(Figure~\ref{fig:framework}a).
\emph{Text-only normalization} changes text but retains original offsets to
test omitted remapping. The \emph{exact-remapping control} gives both arms
identical text and remapped spans, so any flip signals nondeterminism
(Appendix~\ref{sec:appendix-results}).

\paragraph{Returning to source coordinates.}
\label{sec:source-return}
To evaluate normalized predictions in raw coordinates, we align equivalent
grapheme clusters in order. We map cluster boundaries exactly and interior
endpoints to the enclosing raw cluster, rejecting non-equivalent clusters.
\emph{Joint NFC} normalizes source text and annotations together and uses
this map to return predictions. The \emph{gold-word} comparator uses the
dataset's supplied word boundaries for word-level training.

\begin{figure*}[!t]
    \centering
    \includegraphics{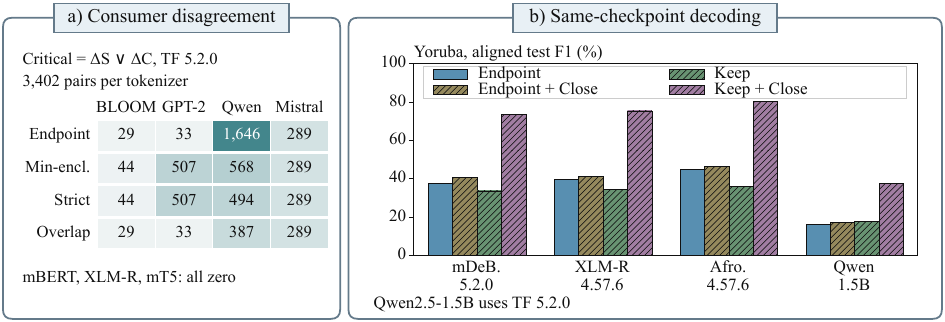}
    \caption{(a) Critical outcomes on 3,402 NFC-changing spans per tokenizer. Qwen: Qwen2.5-0.5B.
    (b) Yoruba F1 on 750 aligned test records after aligned-subset training (ten-seed means).
    Decoder swaps reuse each consumer's checkpoints.
    TF: Transformers release. mDeB.: mDeBERTa-v3. Afro.: AfroXLMR-large.}
    \label{fig:statistics}
\end{figure*}

\subsection{Normalizer interventions}
\label{sec:normalizer-interventions}
For \myhyperlink{canonspan-q2}{\ding{183}}, we \emph{replace} an affected normalizer
with null or \nfd{}, or \emph{graft} a composing normalizer into an unaffected
backend, fixing vocabulary and merges (Figure~\ref{fig:framework}b).
Separately, loading the same pretrained checkpoint across Transformers releases
tests whole-library behavior without isolating a component.

\subsection{Targeted repairs}
\label{sec:repair}

For \myhyperlink{canonspan-q3}{\ding{184}}, Keep-and-Close repairs supervision and span
boundaries, while canonical grounding repairs source lookup.
The Endpoint baseline trains on labels from the endpoint consumer.

\paragraph{Keep (training).} Gold-dependent \emph{backoff} Keep moves each
unaddressed endpoint inward to the nearest addressed gold character
(Figure~\ref{fig:framework}c), testing label retention with tokenization fixed.
Like Endpoint, it rejects spans with tokens assigned to an earlier span.
Historical backoff can retain a visible prefix after truncation, whereas
endpoint requires the full token interval (Appendix~\ref{sec:window-audit}).
The \emph{overlap} variant labels tokens whose offsets intersect gold with
positive length, requiring a contiguous set fully present in the training
window and rejecting label collisions (Appendix~\ref{sec:appendix-x3}).

\paragraph{Close (inference).} We recommend a single rule,
\emph{same-EGC Close}. After tag-to-span conversion and whitespace
trimming, this gold-free rule extends the end over consecutive
unaddressable characters in the final grapheme cluster, then trims again. With
untruncated addresses, Close neither extends for truncation alone nor crosses
addressed characters. Table~\ref{tab:supervision-summary}, the pipeline
studies (Appendices~\ref{sec:pipeline-decomposition}--\ref{sec:word-pipeline}),
and the LLM grounding study (Appendix~\ref{sec:llm-protocol}) evaluate
same-EGC Close directly. Re-decoding all 160 historical-Close cells
(120 aligned-test cells in Table~\ref{tab:mdeberta-main} /
Appendix Table~\ref{tab:x3-full} and 40 full-data KC cells in
Appendix Table~\ref{tab:r79-full}) under same-EGC Close produces identical
span sets on every record (0 differing records, 0.00 max F1 difference;
Appendix~\ref{sec:decoder-replay}), so every reported KC score holds
unchanged under the recommended rule.

\paragraph{Canonical grounding.}
\label{sec:canonical-grounding}
With generated strings fixed, canonical grounding combines exact-string
source matches with NFC candidates preserving canonically equivalent
prefixes, surfaces and suffixes. Each mention is grounded independently without gold labels, returning a span
only when deduplication leaves one source interval.
Exact matches may end inside graphemes, so same-EGC Close remains separate
(Appendix~\ref{sec:llm-protocol}).

%% file: sections/5_results.tex
\section{Experiments}
\label{sec:results}

\subsection{Experimental setup}

\paragraph{Census.} We audit XTREME-UP's MasakhaNER-X, derived from
MasakhaNER and MasakhaNER~2.0
\citep{adelani2021masakhaner,adelani2022masakhaner,ruder2023xtremeup}.
Of 90,916 annotations, we pair 3,402 nonempty, grapheme-bounded,
NFC-changing spans across four languages by Eq.~\ref{eq:span-correspondence}.
We test seven fast tokenizers, 24 revisions and 238 popular Hub tokenizers,
retaining failed cells in denominators
(Appendices~\ref{sec:appendix-tokenizers} and~\ref{sec:appendix-x1}).

\paragraph{Training designs.} Four Yoruba NER model configurations
(backbone--library pairs) have
endpoint loss: mDeBERTa-v3, XLM-R-large, AfroXLMR-large
\citep{alabi2022afroxlmr} and Qwen2.5-1.5B under affected releases.
XLM-R-large and mBERT under 5.2.0 are unaffected controls.
The original grid (Table~\ref{tab:mdeberta-main}) uses records whose spans align with
MasakhaNER~2.0 words, including 750 test records. Each arm selects among eight
dev recipes and trains ten seeds (Appendix~\ref{sec:appendix-x3}).
Figure~\ref{fig:beyond}a retrains on all Yoruba records.
Table~\ref{tab:supervision-summary} uses a separate fixed-recipe Trainer study.
Comparisons stay within each design.
Full-data, transfer, Trainer, masking, legal-IOB2 and Qwen2.5-7B LoRA
studies are post-result extensions \citep{hu2022lora}
(Appendices~\ref{sec:appendix-r79}--\ref{sec:exposure-supervision}).
Appendix Table~\ref{tab:result-map} provides a compact roadmap separating
primary, follow-up (including reused test sets), and exploratory studies,
and every KC score holds identically under same-EGC Close
(\S\ref{sec:repair}).

\paragraph{Evaluation.} NER uses exact raw-source span-and-label micro-F1.
\emph{Plain decoding} converts argmax tags to spans, opening spans at orphan
or cross-type \texttt{I} tags, and trims whitespace without closing.
\emph{Legal IOB2} instead selects a valid BIO sequence from fixed logits:
\texttt{I-X} must follow \texttt{B-X} or \texttt{I-X}. No transitions are
learned, and Close follows tag selection (Appendix~\ref{sec:legal-bio}).
We use paired two-sided $t$-tests, TOST ($\pm1$ F1) and within-study Holm
correction. Table~\ref{tab:supervision-summary} reports three-seed descriptive means;
sample SDs appear in Appendix Table~\ref{tab:supervision-workflows}.

\subsection{Where does span processing fail?}
\label{sec:q1}

Equivalent content can lose supervision under one consumer and retain it
under another. On 3,402 annotations and seven tokenizers, endpoint
projection flags 1,997/23,814 cells covering 1,825 annotations, versus
738--1,408 cells for other consumers (Figure~\ref{fig:statistics}a).
Of Qwen2.5-0.5B's 1,646 alignment support flips, only 387 NFC-side token intervals
recover gold content: gaining an address need not recover content
(Appendix Table~\ref{tab:hf-states}).

\paragraph{Released tools and simplest repairs.}
Table~\ref{tab:released-repairs} summarizes released-tool failures and
their simplest fixes. Transformers' documentation (\emph{Fine-tuning with
custom datasets}, e.g., v4.11.0) maps spans via \texttt{char\_to\_token} on
the first and last characters---the endpoint recipe---and a bounded GitHub
search (574 files, 503 repositories) finds two independent repositories
using native \texttt{char\_to\_token} endpoints (one non-default NER
branch and one QA; Appendix~\ref{sec:appendix-x2}). By contrast,
\texttt{run\_ner} and Label Studio show zero flips because
\texttt{run\_ner} aligns labels by word IDs rather than character
positions.

Keep and Close apply directly to offset-based consumers: applying them to
the released \texttt{run\_qa.prepare\_train\_features} builder eliminates
all 91 alignment support flips and 591 reconstruction flips with
mDeBERTa-v3 (Table~\ref{tab:released-repairs}a; mBERT's 39 flips stem
from \texttt{[UNK]} tokens and remain unchanged,
Appendix~\ref{sec:appendix-x2}). spaCy and GLiNER instead lose spans in
their own tokenizers: switching spaCy 3.8.16 from multilingual to
Bulgarian suffix rules cuts strict flips from 150 to 3
\citep{spacy2026source}, and a grapheme-preserving splitter eliminates
within-EGC splits in GLiNER (Table~\ref{tab:released-repairs}b;
Appendices~\ref{sec:gliner-splitter} and~\ref{sec:appendix-e5-v3}).
spacy-transformers inherits spaCy's tokens before offset mapping, and
Canonical Grounding covers LLM extraction.

\begin{table*}[!t]
\centering
\small
\setlength{\tabcolsep}{4pt}
\textit{(a) \texttt{run\_qa.prepare\_train\_features} repair (3,402 census pairs, mDeBERTa-v3)}\\[2pt]
\begin{tabularx}{0.82\linewidth}{|Y||c|c|c|c|}
\Xhline{1.25pt}
\rowcolor{hdrgray} \multicolumn{1}{|>{\centering\arraybackslash}p{\tableXwidth}||}{Metric} & \multicolumn{1}{c|}{Released} & \multicolumn{1}{c|}{Keep only} & \multicolumn{1}{c|}{Close only} & \multicolumn{1}{c|}{Keep + Close} \\
\hline\hline
Alignment support flips ($\Delta_S$) & 91 & 0 & 91 & 0 \\
Reconstruction flips ($\Delta_C$) & 591 & 613 & 591 & 0 \\
\Xhline{0.5pt}
\end{tabularx}
\par\smallskip
\textit{(b) Released workflows and simplest repairs}\\[2pt]
\begin{tabularx}{\linewidth}{|l||Y|Y|}
\Xhline{1.25pt}
\rowcolor{hdrgray} \multicolumn{1}{|c||}{Workflow} & \multicolumn{1}{>{\centering\arraybackslash}p{\tableXwidth}|}{Observed failure (without repair)} & \multicolumn{1}{>{\centering\arraybackslash}p{\tableXwidth}|}{Simplest repair (after)} \\
\hline\hline
\texttt{run\_ner} (\texttt{word\_ids}) & 0 / 0 flips (word-ID aligned) & None required \\
\texttt{run\_qa} features (mDeBERTa-v3) & 91 support / 591 reconstruction flips & Keep + Close (0 / 0 flips) \\
spaCy 3.8.16 / spacy-transformers & 150 strict / 150+252 flips & Bulgarian suffix rules (3 flips) \\
GLiNER \texttt{predict\_entities} & Recall 3.38\% raw vs.\ 19.84\% NFC & Grapheme-preserving splitter (24.31\% / 24.49\%) \\
HF \texttt{pipeline}, Keep ckpts & Trim only: 33.62 F1 & Trim + Close (73.56 F1) \\
HF \texttt{pipeline}, gold-word ckpts & FIRST aggregation: 32.57 F1 & + Close (70.35 F1) \\
LLM extraction (form mismatch) & Exact lookup (9 models, 5 families) & Canonical Grounding ($+$15.1 to $+$25.6 F1) \\
\Xhline{0.5pt}
\end{tabularx}
\caption{Released-tool failures and targeted repairs. (a) Feature-level replay of Transformers \texttt{run\_qa.prepare\_train\_features} under mDeBERTa-v3/Transformers 5.2.0 (mBERT: 39/0 \texttt{[UNK]} flips unchanged; Appendix Table~\ref{tab:runqa-repair}). (b) Summary across released span-processing paths, linking each failure mechanism to its direct repair (Table~\ref{tab:released}, Appendices~\ref{sec:appendix-x2}, \ref{sec:pipeline-decomposition}--\ref{sec:word-pipeline}, and~\ref{sec:llm-protocol}).}
\label{tab:released-repairs}
\end{table*}

\paragraph{Exposure varies by corpus and split.}
In MasakhaNER-X, NFC changes 3.7\% of annotations overall
(3,402/90,916), but exposure is concentrated in diacritic-rich tonal
languages: 45.3\% of Yoruba and 34.3\% of Ghom\'al\'a' entities change
under NFC (Appendix Table~\ref{tab:exposure}). Auditing 42,035 complete
stored records with our Endpoint and Keep code under
mDeBERTa-v3/Transformers 5.2.0, Endpoint loses 405/1,220 Yoruba and
96/1,052 Ghom\'al\'a' test entities, but none in native KLUE
\citep{park2021klue}. Mossi has training losses but none on test
(Appendix Table~\ref{tab:natural-workflow-full}). Keep has no consumer drops.
NFC remapping removes every Endpoint loss at legal EGC boundaries, with
truncations and collisions counted separately.

\begin{table*}[!t]
    \centering
    \small
    \input{tables/r107/tab_main}
    \caption{Aligned-subset-trained Yoruba NER: exact span-and-label F1 (ten-seed mean).
    Aligned/full test: 750/1,000 records. Joint NFC and gold words: aligned test only.
    Endpoint: plain decoding. KC: backoff Keep and same-EGC Close (identical to historical-Close replays; Appendix~\ref{sec:decoder-replay}).
    Each arm selects its recipe on dev. Aligned-test SDs: Appendix Table~\ref{tab:x3-full}.
    TF: Transformers release.}
    \label{tab:mdeberta-main}
\end{table*}

\subsection{Which component breaks it?}
\label{sec:q2}

\paragraph{Changing the normalizer switches support.}
Qwen2.5's NFC normalizer assigns the composed character its raw base
letter's interval, leaving the mark unaddressed. With vocabulary and merges
fixed, replacing it with null or NFD removes all 1,646 alignment support flips.
Grafting NFC into XLM-R, mT5 or mBERT creates them in each, isolating the
normalizer's role (Figure~\ref{fig:framework}b,
Appendices~\ref{sec:appendix-e2} and~\ref{sec:appendix-e8}).
Under Transformers 5.2.0, eight composing and five accent-stripping
normalizers each lose support for 1,646/3,402 annotations, while eleven
others have no alignment support flips (DeepSeek-V3 via \texttt{tokenizer.json},
Appendix Table~\ref{tab:e1-native}). Native Qwen alignment support flips end in code points
composed away by NFC. In the broader Hub census, at least 96 of 206 loaded
tokenizers are affected under Transformers 5.2.0 (123/194 under 4.57.6;
Appendix Table~\ref{tab:x1-versions}), while falsifying two pre-specified
predictions: alignment support flips occur exactly for composing or accent-stripping
normalizers, and normalizer-free byte-level BPE has no alignment support flips apart
from DeepSeek-V3 (Appendix~\ref{sec:appendix-x1}).

\paragraph{Runtime loading changes the active normalizer.}
XLM-R's 4.57.6 backend orphans marks, whereas its 5.2.0 loader replaces
the declared \texttt{Precompiled} normalizer and preserves their addresses
(Appendix~\ref{sec:appendix-x1}). Separately fine-tuning the same pretrained
checkpoint with endpoint labels yields 40.2/73.9 aligned-Yoruba F1 under
these releases with a shared recipe selected using gold words
(Appendix Table~\ref{tab:x3-shared}). Table~\ref{tab:mdeberta-main} instead
tunes each arm separately. A pinned model revision thus need not pin the
loaded tokenizer.

\paragraph{Token changes and span failures can separate.}
On synthetic Hangul fixtures, mDeBERTa-v3 and Qwen2.5-1.5B keep identical
token IDs yet lose exact gold-coordinate recovery on 50/150 fixtures each.
XLM-R-large under 4.57.6 and 5.2.0 changes every sequence yet recovers every
interval in these fixtures (Appendix Table~\ref{tab:pilot-mechanisms}).
Stable IDs therefore do not establish span recovery. We next test whether
retaining labels and repairing boundaries recover task accuracy.

\subsection{Can label retention and closing recover the span?}
\label{sec:q3}

\begin{figure*}[!t]
    \centering
    \includegraphics{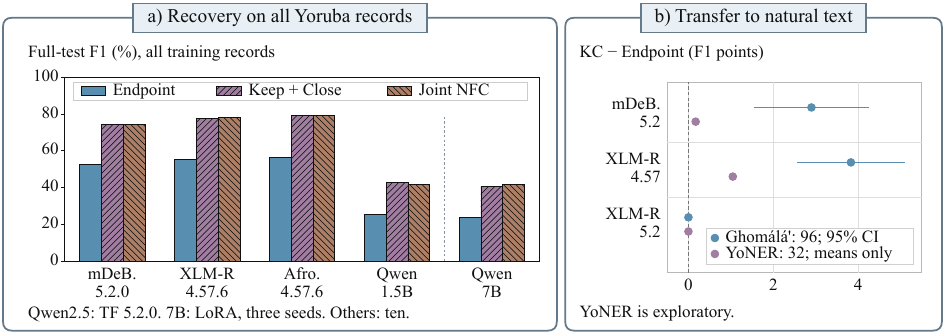}
    \caption{KC recovery with backoff Keep and same-EGC Close (identical to historical-Close replays; Appendix~\ref{sec:decoder-replay}).
    (a) All Yoruba training records and 1,000 test records. Qwen2.5-7B LoRA:
    exploratory, three seeds. Other backbones: ten seeds.
    (b) Ten-seed mean KC minus Endpoint F1 after training on each target corpus.
    Counts (96/32): test entities with
    unaddressable endpoints. Ghom\'al\'a' intervals: record-bootstrap 95\%,
    conditional on trained seeds.
    TF 4.57/5.2: Transformers 4.57.6/5.2.0.}
    \label{fig:beyond}
\end{figure*}

\paragraph{Recovery persists with all training data.}
KC improves all four affected pairs in the aligned grid
(Table~\ref{tab:mdeberta-main}). Full-data retraining retains 17--23 F1
gains over Endpoint on 1,000 Yoruba test records with text and capacity
fixed (Holm $p<10^{-10}$ each, Figure~\ref{fig:beyond}a).
These 17--23 F1 gains measure \emph{recovery from a span-projection
failure}---which also arises in released workflows
(Table~\ref{tab:released-repairs})---rather than a general improvement over
correctly aligned word-level supervision. On the three affected encoders
in Table~\ref{tab:mdeberta-main}, KC trails joint NFC by at most 0.4 F1
and gold words by at most 1.7 F1 (exceeding gold words on AfroXLMR). For
Qwen2.5-1.5B, the gap to gold words (37.6 vs.\ 45.4) lies between
character-span and word-level supervision rather than unrecovered labels:
KC matches joint NFC (37.6 vs.\ 36.8), and gold words also lead on both
unaffected controls (78.7 vs.\ 74.6; 75.6 vs.\ 73.3).
For aligned-subset-trained checkpoints, recovery is smaller outside the
subset, which has a higher proportion of NFC-changing records, and both unaffected
pairs have identical Endpoint/KC predictions
(Table~\ref{tab:mdeberta-main}, Appendices~\ref{sec:appendix-rr}
and~\ref{sec:window-audit}).

Our Qwen2.5-1.5B experiments use \texttt{Qwen2ForTokenClassification}
with full fine-tuning and its default causal mask. To test whether this
mask affects the recovery finding, we rerun all ten seeds under both the
causal mask and a full bidirectional mask (Table~\ref{tab:qwen-bidir}).
Removing the causal mask lifts absolute F1 by 20--23 points, confirming
that the mask limited baseline accuracy, yet KC still beats Endpoint in
every seed under both masks ($+$16.92 causal, $+$20.09 bidirectional)
because labels are lost at the tokenizer before attention acts
(Appendix~\ref{sec:qwen-bidir}).

\begin{table}[!t]
\centering
\small
\setlength{\tabcolsep}{3pt}
\begin{tabularx}{\columnwidth}{|l||c|c|c|C|}
\Xhline{1.25pt}
\rowcolor{hdrgray} \multicolumn{1}{|c||}{Attention} & \multicolumn{1}{c|}{E} & \multicolumn{1}{c|}{KC} & \multicolumn{1}{c|}{N} & \multicolumn{1}{>{\centering\arraybackslash}p{\tableXwidth}|}{KC$-$E [95\% CI]} \\
\hline\hline
Causal & 25.25 & 42.17 & 41.62 & $+$16.92 [15.95, 17.89] \\
Bidirectional & 45.44 & 65.53 & 64.92 & $+$20.09 [19.12, 21.06] \\
\Xhline{0.5pt}
\end{tabularx}
\caption{Qwen2.5-1.5B full fine-tuning on all 1,441 Yoruba records with
1,000 test records (ten-seed mean F1; same-host rerun of Table~\ref{tab:r79-full}
causal row: 25.38/42.72/41.90). E/KC/N: Endpoint, Keep-and-Close, Joint NFC.}
\label{tab:qwen-bidir}
\end{table}

\paragraph{Lost supervision tracks accuracy.}
\label{sec:supervision-comparisons}
A fixed-recipe Trainer study uses mDeBERTa-v3 and three previously used
seeds. Matched character arms share records, inputs, recipe and a
\emph{shared decoder}: legal IOB2 followed by same-EGC Close.
\emph{Representation dose} converts a fraction of decomposable NFC
training graphemes to NFD and remaps annotations. Across 0\%, 10\% and
100\% doses of the same 1,431 records, Endpoint loses more labels and F1 falls,
while Keep's training tensors stay identical (Table~\ref{tab:supervision-summary}).
On natural spellings, Endpoint's 3,672 lost labels and 57.19 F1 fall descriptively
between the 10\% and 100\% doses.

\begin{table}[!t]
\centering\small
\setlength{\tabcolsep}{3pt}
\begin{tabularx}{\columnwidth}{|C||c|c|c|}
\Xhline{1.25pt}
\rowcolor{hdrgray} \ensuremath{\vcenter{\hbox{\shortstack[c]{\strut Training text /\\\strut supervision}}}} & \ensuremath{\vcenter{\hbox{\shortstack[c]{\strut Lost positive\\\strut labels}}}} & Yoruba & YoNER \\
\hline\hline
\multicolumn{4}{|l|}{\textit{Dose from NFC, YoNER: 2,519 records}} \\
\hline
0\% / Endpoint & 0 & 76.98 & 60.96 \\
10\% / Endpoint & 488--594 & 75.44 & 59.96 \\
100\% / Endpoint & 4,834 & 51.39 & 55.62 \\
All doses / Keep & 0 & 76.98 & 60.96 \\
\hline\noalign{\vskip 2pt}\hline
\multicolumn{4}{|l|}{\textit{Natural text, YoNER: 2,520 records}} \\
\hline
Endpoint & 3,672 & 57.19 & 57.08 \\
Random omission & 3,672 & 58.29 & 54.73 \\
Keep & 0 & 76.98 & 60.93 \\
Word-ID & -- & 77.93 & 60.50 \\
\Xhline{0.5pt}
\end{tabularx}
\caption{Three-seed mean F1 for Yoruba-trained mDeBERTa-v3/Transformers 5.2.0.
Evaluation uses 1,000 Yoruba records and zero-shot YoNER \citep{falola2026yoner} (counts shown).
Losses are positive labels changed to O relative to Keep (10\%: seed range).
Decoding, checkpoint reuse, exclusions and SDs: Appendix~\ref{sec:representation-dose}.}
\label{tab:supervision-summary}
\end{table}

Controlled Hangul-NFD extends this contrast to Korean. With 2,000 KLUE
training records, Endpoint scores 9.77 F1 versus Keep's 76.95 on 4,989
legal-EGC dev records, with inputs and decoding shared. Native KLUE has
no Endpoint drops, so this measures controlled decomposition
(Appendix~\ref{sec:controlled-hangul}).

On natural Yoruba training text, \emph{matched random omission} replaces
stratified whole-entity labels
with \texttt{O}, matching Endpoint's 3,672 lost positive-token labels to
test whether their location matters. Both omission patterns trail Keep,
but their mean ordering reverses across corpora, giving no consistently
greater penalty for the Unicode pattern
(Table~\ref{tab:supervision-summary}, Appendix~\ref{sec:matched-omission-control}).

\paragraph{Retained labels need compatible decoding.}
A separate ten-seed full-data \emph{masking} study excludes erroneous
background targets from the loss without restoring positives.
Under plain decoding, masking trails Endpoint on mDeBERTa and XLM-R,
and Keep trails masking on mDeBERTa. With Close shared, masking instead
exceeds Endpoint descriptively, while Keep adds another 7.0--7.2 F1
(Holm $p<3\times10^{-6}$, Appendix~\ref{sec:matched-controls}).
In the aligned grid (750 test records), closing fixed tag predictions adds
40--44 F1 to backoff Keep versus 1.4--3.1 to Endpoint on affected encoders
(Figure~\ref{fig:statistics}b). Why can Keep alone score below Endpoint
(mDeBERTa-v3: 49.40 vs.\ 52.71 F1)? Consider the gold entity \emph{\`Ek\'o}
whose final combining mark lacks a token address: Endpoint assigns no label
and predicts nothing (one FN), whereas Keep labels the remaining tokens so
the model learns the entity---but plain offset decoding returns \emph{\`Eko},
one mark short, incurring both an FP and an FN under exact match. Across
ten seeds, Keep/plain predicts 1,357.6 spans vs.\ Endpoint/plain's 867.4
(TP: 636.7 vs.\ 550.1), with 315 of 721 FPs per seed one mark short,
lowering precision from 63.43 to 46.91; adding Close returns \emph{\`Ek\'o}
(TP 951.7, F1 73.85; Appendix~\ref{sec:matched-controls}).

Legal IOB2 also improves every seed of the full-data XLM-R, AfroXLMR and
Qwen grid (ten seeds, 1,000 test records, fixed logits). Qwen KC rises
42.72$\to$64.33 F1 and joint NFC 41.90$\to$64.23, showing a shared
greedy-decoding loss. KC remains 22.9--24.5 above Endpoint across these
three backbones (Appendix~\ref{sec:legal-bio}).
Same-EGC Close ties \emph{unconditional EGC expansion}, which moves both
endpoints to enclosing grapheme boundaries, in aggregate F1 on two
750-record replays despite differing outputs. This gives no measured
advantage to Close's addressability restriction
(Appendix~\ref{sec:pilot-specificity}).

\paragraph{Normalization and word-level alternatives.}
Full-data KC and joint NFC differ by less than one F1 on four pairs.
TOST establishes equivalence only for mDeBERTa, whose training tensors are
identical (Appendix~\ref{sec:tensor-identity}). Gold words lead KC by 1.7--2.7 F1 on affected encoders' aligned tests
under a shared gold-word-selected recipe
(Appendix Table~\ref{tab:x3-shared}). Unaffected mBERT gains 3.5 aligned-test F1 from
joint NFC despite stable support, an unresolved effect
(Table~\ref{tab:mdeberta-main}).
A text-derived \emph{word-ID workflow} labels first subtokens and returns
original word offsets. Its mean exceeds Keep on Yoruba but trails it on
YoNER. This practical alternative changes segmentation and decoding along
with supervision, covers NER rather than QA or LLM extraction, and still
requires Close when served through the HF pipeline (32.57$\to$70.35 F1;
Table~\ref{tab:supervision-summary}, Appendices~\ref{sec:wordid-workflow}
and~\ref{sec:word-pipeline}).

Beyond leaving raw text unchanged, KC offers three practical advantages
over joint NFC: (i)~\emph{no mandatory normalization at inference}---given
unnormalized text, joint-NFC checkpoints silently drop 12.6--26.6 F1 across
four backbones (e.g., mDeBERTa-v3 74.55$\to$49.84, AfroXLMR
79.19$\to$52.62; Appendix Table~\ref{tab:train-serve-mismatch});
(ii)~\emph{post-hoc recovery}---Close alone restores those checkpoints to
within 0.05 F1 without retraining (e.g., mDeBERTa-v3 74.53); and
(iii)~\emph{preserved source offsets} without requiring a verified
NFC-to-raw return map (\S\ref{sec:source-return}).

\subsection{Transfer and consumer-specific repairs}
\label{sec:beyond}

\paragraph{Natural and controlled transfer.}
Natural transfer requires at least 50 endpoint alignment support flips and 100 test records
with NFC-changing entities. Ghom\'al\'a' passes with 96 test entities having
unaddressable endpoints: KC gains $+2.9$/$+3.8$ F1 on affected pairs
(Holm $p\le0.0032$), while unaffected XLM-R~5.2.0 is unchanged.
In the separate YoNER-trained study, 32 test entities have unaddressable
endpoints, below the gate, so its $+0.2$/$+1.0$ gains remain exploratory
(Figure~\ref{fig:beyond}b).
KC also exceeds Endpoint/plain under controlled NFD on PhoNER
Vietnamese \citep{truong2021phoner} (Appendix~\ref{sec:controlled-phoner}).

\paragraph{Boundary repairs depend on the operation.}
In the Transformers pipeline, trimming and closing together outperform either
alone on 20 aligned-trained mDeBERTa checkpoints (750 aligned records),
with no gain from window matching (Appendix Table~\ref{tab:pipeline-decomposition}). On ten gold-word-trained
checkpoints with supplied-word inputs, Close improves first-subtoken
aggregation but still trails native word decoding
(Appendix~\ref{sec:word-pipeline}).

Natural MLQA \citep{lewis2020mlqa} has no alignment support or reconstruction flips
(Appendix~\ref{sec:appendix-mlqa}).
Under controlled NFD on mark-final answers, Close restores mDeBERTa's
raw-text exact match in Greek (27.1$\to$54.2) and Vietnamese
(Appendix Table~\ref{tab:r79-qa}). It changes no XLM-R predictions.
NFD changes XLM-R's inputs but not mDeBERTa's, leaving the cause of
XLM-R's accuracy loss unresolved (Appendix~\ref{sec:qa-input-audit}).
Close likewise restores Korean QA answer F1 lowered by controlled Hangul
decomposition with mDeBERTa's token IDs unchanged, while trimming alone has no effect
(Appendix~\ref{sec:pilot-qa}).

\paragraph{Canonical grounding recovers equivalent-spelling losses.}
We evaluate nine instruction-tuned LLMs from five families
\citep{qwen2024qwen25,qwen2025qwen3,mistral2025small,mistral2024nemo,abdin2024phi4,grattafiori2024llama3,gemmateam2025gemma3}
with generations fixed on all 1,000 Yoruba test records, scored against
raw gold (Table~\ref{tab:llm-five-families}; exposed recall in Appendix
Table~\ref{tab:r79-llm}). The loss follows a \emph{Unicode-form mismatch}
between model output and source text, not the model family. Qwen tokenizers
compose raw input, so Qwen models return composed spellings even for raw
prompts and exact lookup loses 15--25 F1 in both columns. The other five
models preserve the input's form on raw input (0.0--0.1 F1 gap), yet once
the input is NFC-normalized upstream, exact lookup drops by 13.9--25.0 F1
and canonical grounding recovers 16.8--25.6 F1.

\begin{table}[!t]
\centering
\small
\setlength{\tabcolsep}{3pt}
\begin{tabularx}{\columnwidth}{|l||C|C|}
\Xhline{1.25pt}
\rowcolor{hdrgray} \multicolumn{1}{|c||}{Model} & \multicolumn{1}{>{\centering\arraybackslash}p{\tableXwidth}|}{Raw input (E$\to$C)} & \multicolumn{1}{>{\centering\arraybackslash}p{\tableXwidth}|}{NFC input (E$\to$C)} \\
\hline\hline
Qwen2.5-7B & 28.15 $\to$ 45.19 & 28.02 $\to$ 45.26 \\
Qwen3-8B & 30.76 $\to$ 45.84 & 30.75 $\to$ 45.82 \\
Qwen3-32B & 35.34 $\to$ 57.00 & 35.19 $\to$ 57.09 \\
Qwen2.5-72B & 31.20 $\to$ 56.11 & 31.10 $\to$ 55.93 \\
\hline\hline
Mistral-Small-24B & 54.01 $\to$ 54.01 & 33.48 $\to$ 52.31 \\
Mistral-Nemo-12B$^{\ast}$ & 42.42 $\to$ 42.50 & 28.48 $\to$ 45.26 \\
Phi-4-14B$^{\ast}$ & 46.91 $\to$ 46.91 & 28.44 $\to$ 46.16 \\
Llama-3.1-8B & 51.09 $\to$ 51.09 & 31.30 $\to$ 50.77 \\
Gemma-3-27B & 60.66 $\to$ 60.66 & 35.67 $\to$ 61.26 \\
\Xhline{0.5pt}
\end{tabularx}
\caption{Exact lookup (E) versus canonical grounding (C) on all 1,000
Yoruba test records with fixed outputs, scored against raw gold (micro-F1).
$^{\ast}$Ungated non-preregistered additions (Appendix~\ref{sec:llm-protocol}).}
\label{tab:llm-five-families}
\end{table}

On the five original models, comparing nine additional source matchers
(Appendix Table~\ref{tab:llm-matchers}) shows that canonical-equivalent
matchers stay within 0.7 F1 of ours, whereas non-canonical matchers trail
by 13--25 F1 on Qwen. Character fuzzy matching (@90) exceeds canonical
grounding on Mistral-Small (56.87 vs.\ 54.01) only by returning a single
best match rather than rejecting ambiguity, and returns 32 spans spelled
differently from the output (31 wrong; 0 for canonical grounding).
Uniqueness rejects 4.6--6.5\% of raw outputs (39--77 per model), while
canonical matching adds 172--313 correct matches on Qwen; monotone
order-based assignment resolves 195/293 rejections (149 correct, 46 wrong;
$+$1.0--4.2 F1; Appendix Table~\ref{tab:llm-order}). Separating generation
from grounding, canonical generation F1 (ignoring position) reaches
47.8--60.8 on Qwen versus 28.1--35.3 exact and 45.2--57.0 canonical
end-to-end F1 (Appendix Table~\ref{tab:llm-gen-vs-ground}). Same-EGC Close
leaves all five original models' full-test scores unchanged.

\paragraph{Conditions and exposure scaling.}
Across our studies, the effect arises specifically when a composing or
stripping normalizer meets decomposed text and a character-to-token
consumer (or an output--source Unicode-form mismatch for LLMs), and scales
with exposure: on the 330 exposed Yoruba test records, full-data KC gains
$+$41.1 to $+$41.4 F1 on the three encoders ($+$27.3 on Qwen2.5-1.5B);
on Ghom\'al\'a' (96/1,052 unaddressable test entities), $+$2.9/$+$3.8 F1;
on unaffected pairs (XLM-R~5.2.0, mBERT) and natural MLQA, 0.0 F1 and
0 flips; and across the nine LLMs, $+$15.1 to $+$25.6 F1 with a form
mismatch versus 0.0--0.1 F1 without.

%% file: tables/r107/tab_main.tex
\setlength{\tabcolsep}{3.6pt}
\renewcommand{\arraystretch}{1.02}
\begin{tabularx}{\linewidth}{|c||c|C|C|C|C||C|C|}
\Xhline{1.25pt}
\rowcolor{hdrgray}
\multicolumn{1}{|c||}{}
& \multicolumn{1}{c|}{}
& \multicolumn{4}{c||}{Aligned test (750)}
& \multicolumn{2}{c|}{Full test (1,000)} \\
\hhline{|>{\arrayrulecolor{hdrgray}}->{\arrayrulecolor{black}}||>{\arrayrulecolor{hdrgray}}->{\arrayrulecolor{black}}|-|-|-|-||-|-|}
\rowcolor{hdrgray}
\multicolumn{1}{|c||}{\multirow{-2}{*}{\graymergedtext{AfroXLMR-large}{Backbone}}}
& \multicolumn{1}{c|}{\multirow{-2}{*}{\graymergedtext{4.57.6}{TF}}}
& Endpoint & KC & Joint NFC & Gold words & Endpoint & KC \\
\hline\hline
\multicolumn{8}{|l|}{\textit{Affected pairs: census-observed endpoint loss}} \\
\hline
mDeBERTa-v3 & 5.2.0 & 37.7 & 73.6 & 73.6 & 74.3 & 49.5 & 73.0 \\
XLM-R-large & 4.57.6 & 39.7 & 75.3 & 73.6 & 77.0 & 52.1 & 74.6 \\
AfroXLMR-large & 4.57.6 & 44.8 & 80.5 & 80.9 & 79.7 & 56.5 & 79.9 \\
Qwen2.5-1.5B & 5.2.0 & 16.4 & 37.6 & 36.8 & 45.4 & 23.0 & 39.9 \\
\hline\noalign{\vskip 2pt}\hline
\multicolumn{8}{|l|}{\textit{Unaffected pairs: no census-observed endpoint loss}} \\
\hline
XLM-R-large & 5.2.0 & 74.6 & 74.6 & 74.9 & 78.7 & 73.7 & 73.7 \\
mBERT & 5.2.0 & 73.3 & 73.3 & 76.8 & 75.6 & 72.6 & 72.6 \\
\Xhline{0.5pt}
\end{tabularx}

%% file: sections/6_analysis.tex
\section{Conclusion}
\label{sec:analysis}

CanonSpan diagnoses losses of supervision and source content under
canonical equivalence. Paired span tests locate consumer-dependent failures,
normalizer interventions identify causes, and targeted repairs recover
accuracy while preserving source text. Beyond the repairs themselves,
our study establishes four findings that generalize across pipelines and
models:
\begin{enumerate}[leftmargin=*,nosep]
\item \emph{Unchanged token IDs do not guarantee correct spans.} On
synthetic Hangul fixtures, mDeBERTa-v3 and Qwen2.5-1.5B keep identical
IDs yet lose 50/150 spans each, while XLM-R changes every ID sequence and
recovers all spans. Identical offsets also yield 738--1,997 critical
cells depending on the consumer, so tokenizer inspection alone is
insufficient.
\item \emph{The normalizer switches alignment support loss on and off,
and library loaders can swap it silently.} Fixing vocabulary and merges,
replacing or grafting the normalizer toggles all 1,646 alignment support
flips; 13/24 revisions lose support under TF~5.2.0, and pinning a model
revision does not prevent loader-induced shifts (e.g., XLM-R 4.57.6 vs.\
5.2.0).
\item \emph{Accuracy tracks lost supervision and exposure.} As
decomposition rises from 0\% to 10\% to 100\%, Endpoint F1 drops while
Keep stays constant, and across corpora KC's gain scales with NFC-changing
exposure and vanishes on unaffected pairs.
\item \emph{For LLMs, grounding loss follows Unicode-form mismatch, not
model family.} Across nine models from five families, exact lookup loses
13.9--25.0 F1 whenever output and source differ in Unicode form---whether
due to Qwen's composing tokenizer on raw input or upstream NFC
normalization for the other five models.
\end{enumerate}
Replaying CanonSpan after tokenizer or library updates tests whether the
complete pipeline preserves supervision and source recovery
(Appendix~\ref{sec:upstream-repair}).

%% file: sections/8_limitations.tex
\section*{Limitations}

Natural-text rates describe stored corpora and their preparation, where
language, corpus and encoding practices remain intertwined. The primary
census selects NFC-changing spans, while complete-split rates cover one
model configuration with our Endpoint/Keep labeling code. Endpoint is our
rule over a released interface, and we have not measured its prevalence in
deployed pipelines. QA recovery uses controlled transformations,
and natural MLQA has no alignment support or reconstruction flips
(Appendix~\ref{sec:appendix-mlqa}).
The controlled-supervision Trainer comparisons use one backbone, three previously used seeds,
Yoruba training and controlled Korean decomposition. Follow-ups were designed
after the original results. Those evaluated on reused test sets do not
confirm findings on untouched data. Population, scorer and artifact details
appear in Appendices~\ref{sec:appendix-boundaries},
\ref{sec:generality-pilots} and~\ref{sec:exposure-supervision}.

%% file: sections/9_ethics.tex
\section*{Ethical Considerations and Societal Impact}

The failures diagnosed by CanonSpan fall disproportionately on
underrepresented languages that represent tone or diacritics with
combining marks---for instance, 45.3\% of Yoruba and 34.3\% of
Ghom\'al\'a' entities in MasakhaNER-X change surface under NFC.
Silent label loss and truncated spans can therefore depress benchmark
scores and deployed recall for these communities without raising an
error. Keep-and-Close and canonical grounding mitigate these losses
without altering source orthography. Canonical grounding
matches only canonically equivalent strings (UAX~\#15), and same-EGC
Close stays within grapheme boundaries (UAX~\#29), so names and
expressions differing in a tone mark remain distinct---unlike accent
stripping or fuzzy matching, which can conflate distinct words and
identities.

AI assistants were used to improve the clarity and language of the manuscript.
The authors reviewed the final text and take responsibility for its content.

%% file: sections/A_appendix.tex
\raggedbottom
\section*{Appendix Overview}
The appendix follows Sections~3--5: protocol and repair details (A),
census and natural exposure (B), tokenizer mechanisms (C), NER training
and supervision controls (D), transfer and other consumers (E), and
resources and reproducibility (F). Supplementary Tables~S1--S11 retain
additional rows cited below. Table~\ref{tab:result-map} maps every
study to its corpus, consumer, backbone, training population, seed count,
evidence status, and Close rule.

\begin{table*}[!t]
\centering
\scriptsize
\setlength{\tabcolsep}{2.2pt}
\begin{tabularx}{\linewidth}{|Y||Y|Y|Y|c|c|Y|}
\Xhline{1.25pt}
\rowcolor{hdrgray} \multicolumn{1}{|>{\centering\arraybackslash}p{\tableXwidth}||}{Study / Table} & \multicolumn{1}{>{\centering\arraybackslash}p{\tableXwidth}|}{Corpus} & \multicolumn{1}{>{\centering\arraybackslash}p{\tableXwidth}|}{Consumer / method} & \multicolumn{1}{>{\centering\arraybackslash}p{\tableXwidth}|}{Backbone (TF)} & \multicolumn{1}{c|}{Train} & \multicolumn{1}{c|}{Seeds} & \multicolumn{1}{>{\centering\arraybackslash}p{\tableXwidth}|}{Status / Close rule} \\
\hline\hline
Census (Tab.~\ref{tab:tokenizers}) & MasakhaNER-X (3,402) & 4 projection policies & 7 fast tok.\ (5.2.0) & -- & -- & Primary \\
Native / Hub (Tabs.~\ref{tab:e1-native}, \ref{tab:x1-versions}) & MasakhaNER-X (3,402) & Endpoint consumer & 24 / 238 tok.\ (4.40--5.2) & -- & -- & Primary \\
Interventions (Tab.~\ref{tab:e2-factorial}) & MasakhaNER-X (3,402) & Replace / graft norm. & Qwen, XLM-R, mT5, mBERT & -- & -- & Primary \\
Released tools (Tabs.~\ref{tab:released}, \ref{tab:runqa-repair}) & MasakhaNER-X (3,402) & Shipped builders / E6 & mDeBERTa, mBERT, GLiNER & -- & -- & Primary + Follow-up \\
Orig.\ NER grid (Tabs.~\ref{tab:mdeberta-main}, \ref{tab:x3-full}) & Yoruba (750 / 1,000) & E, KC, NFC, Gold words & 6 pairs (4.57.6/5.2.0) & Aligned & 10 & Primary / same-EGC$^{\dagger}$ \\
Shared recipe (Tab.~\ref{tab:x3-shared}) & Yoruba (750 aligned) & E, KC, NFC, Gold words & 6 pairs (4.57.6/5.2.0) & Aligned & 10 & Follow-up / same-EGC$^{\dagger}$ \\
Full-data NER (Tab.~\ref{tab:r79-full}) & Yoruba (1,000 test) & E, KC, NFC & 4 pairs (4.57.6/5.2.0) & 1,441 & 10 & Follow-up$^{\ddagger}$ / same-EGC$^{\dagger}$ \\
7B LoRA (Tab.~\ref{tab:r79-full}) & Yoruba (1,000 test) & E, KC, NFC & Qwen2.5-7B (5.2.0) & 1,441 & 3 & Exploratory \\
Bidir.\ Qwen (Tab.~\ref{tab:qwen-bidir}) & Yoruba (1,000 test) & Causal vs.\ bidir.\ mask & Qwen2.5-1.5B (5.2.0) & 1,441 & 10 & Follow-up$^{\ddagger}$ / same-EGC$^{\dagger}$ \\
Train/serve (Tab.~\ref{tab:train-serve-mismatch}) & Yoruba (957 / 1,000) & Joint NFC $\to$ raw & 4 pairs (4.57.6/5.2.0) & 1,441 & 10 & Follow-up$^{\ddagger}$ / same-EGC \\
Legal IOB2 (Tab.~\ref{tab:bio-full}) & Yoruba (1,000 test) & Greedy vs.\ legal DP & XLM-R, Afro, Qwen1.5B & 1,441 & 10 & Follow-up$^{\ddagger}$ / same-EGC$^{\dagger}$ \\
Matched mask (Tab.~\ref{tab:matched-mask}) & Yoruba (1,000 test) & E, Masked, Keep & mDeBERTa, XLM-R & 1,441 & 10 & Follow-up$^{\ddagger}$ / same-EGC \\
Trainer dose / omis.\ (Tab.~\ref{tab:supervision-summary}) & Yoruba / YoNER & E, Keep, Omiss., Word-ID & mDeBERTa (5.2.0) & 1,431 & 3 & Follow-up / same-EGC \\
Transfer (Tab.~\ref{tab:r79-second}) & bbj / YoNER / PhoNER & E, KC & mDeBERTa, XLM-R & Target & 10 & Follow-up (YoNER expl.) \\
Pipeline / QA (Tabs.~\ref{tab:r79-pipeline}, \ref{tab:r79-qa}, \ref{tab:pilot-qa}) & Yoruba, el, vi, ko & Trim/Close, NFD & mDeBERTa, XLM-R & Reuse & 10 / 0 & Follow-up / same-EGC \\
LLM grounding (Tabs.~\ref{tab:llm-five-families}, \ref{tab:r79-llm}--\ref{tab:llm-gen-vs-ground}) & Yoruba + 4-lang (2,330) & Exact, Canon., E1/E2 & 9 LLMs, 5 families & Fixed & 1 & Follow-up$^{\ddagger}$ / same-EGC \\
Mechanisms / probes (Tab.~\ref{tab:pilot-mechanisms}) & Synthetic (150/row) & Endpoint recovery & mDeBERTa, Qwen, XLM-R & -- & -- & Exploratory \\
\Xhline{0.5pt}
\end{tabularx}
\caption{Compact result map linking empirical claims to corpus, consumer, backbone, Transformers (TF) release, training population, seed count, evidence status, and Close rule. $^{\dagger}$Originally run with historical Close; verified identical on every record under same-EGC Close (Appendix~\ref{sec:decoder-replay}). $^{\ddagger}$Reuses previously evaluated Yoruba test set.}
\label{tab:result-map}
\end{table*}

\section{Protocol, Repairs and Statistical Units}
\label{sec:appendix-a-contract}

\subsection{Coordinates and canonical counterparts}
\label{sec:appendix-contract}
Write $B_x=\operatorname{encode}_{\mathrm{UTF8}}(x)$. For half-open byte
spans $[\beta_a,\beta_b)$, strictly decode endpoint prefixes:
\begin{equation}
 \begin{aligned}
 a&=|\operatorname{decode}_{\mathrm{UTF8}}(B_x[:\beta_a])|,\\
 b&=|\operatorname{decode}_{\mathrm{UTF8}}(B_x[:\beta_b])|.
 \end{aligned}
 \label{eq:byte-to-codepoint}
\end{equation}
We verify $\operatorname{encode}_{\mathrm{UTF8}}(x[a:b])=B_x[\beta_a:\beta_b]$.
Besides $S_q,C_q$ (Equation~\ref{eq:arm-predicates}), exact recovery is
$E_q=\ind[S_q\land z_q[H_q]=z_q[a_q:b_q]]$ and
$\Delta_E=S_{\mathrm{raw}}S_{\mathrm{nfc}}(E_{\mathrm{raw}}\oplus E_{\mathrm{nfc}})$;
it does not enter $\pcrit$. When task-label validity $V_q$ is defined,
$\Delta_V=V_{\mathrm{raw}}\oplus V_{\mathrm{nfc}}$. $\pcrit$ is N/A when no
outcome applies.

A counterpart in Equation~\ref{eq:offset-candidates}, if present, is unique:
canonical equivalence requires equal canonical decompositions, and
$|\operatorname{NFD}(y[:q])|$ strictly increases with $q$. The unique prefix
candidate must still pass the suffix and interior conditions.
Exact remapping supplies identical text and annotations to both arms, so
zero paired change checks determinism. An enclosing hull with $C_q=1$
coincides with gold, since any extra character adds decomposition length.
Thus $\Delta_E\equiv\Delta_C$ for enclosing consumers, but not generally
for overlapping hulls, task-label validity or QA allocation.

\subsection{Endpoint consumers}
\label{sec:appendix-endpoints}
The alternative consumers share token offsets. Eligible tokens have
nonempty offsets in the analyzed source sequence; special tokens and the
other sequence of a paired input are excluded. Selected tokens must be
uninterrupted in original token order: an ineligible token cannot be
skipped. Minimum enclosing minimizes $(j-i+1,r_j-\ell_i,i,j)$ among
intervals enclosing gold, returning \texttt{gold\_lost} if none exists.
Strict boundary requires exact reconstruction; any overlap selects all
intersecting eligible tokens. All reconstruct $[\ell_i,r_j)$, which is
the full offset hull only if those are the selected tokens' extreme endpoints.
The endpoint consumer (HF in tables) queries $a,b-1$ with
\texttt{char\_to\_token} and reconstructs with \texttt{token\_to\_chars}.

Minimum/strict/overlap positive sets are nested. Across all four policies,
738 cells are critical under every policy and 2,486 under at least one.
P1 measures paired change, not validity: minimum and strict each have
9,817 both-invalid cells. Minimum's task-label validity is N/A.
HF disagrees with minimum/strict/overlap on 1,567/1,641/1,259 cells.
Its 1,997 critical cells involve 1,825 distinct annotations.\footnote{The
artifact's \path{legacy/experiments/hf-char-span-consumer/ADJUDICATION_v3.json}
records this as \texttt{summary.formal\_p1\_pair\_count}.}
Corrected controls have zero P1.

\subsection{QA allocation and reporting units}
\label{sec:appendix-p2}
For an annotation's feature family $F_q$, let $P_q$ be positive (non-null)
windows and $L_q\subseteq P_q$ those with valid labels. Define
$W_q=\ind[P_q\ne\emptyset]$, $S_q^{\rm QA}=\ind[L_q\ne\emptyset]$ and
$C_q^{\rm QA}=\bigvee_{f\in P_q}C_f$. Empty disjunctions and missing flags
are false; construction errors are failures, not empty families. The outcome is
\begin{equation}
 \pcrit^{\rm QA}=(S_{\mathrm{raw}}^{\rm QA}\oplus S_{\mathrm{nfc}}^{\rm QA})\lor
 W_{\mathrm{raw}}W_{\mathrm{nfc}}(C_{\mathrm{raw}}^{\rm QA}\oplus C_{\mathrm{nfc}}^{\rm QA}).
 \label{eq:qa-cell-p1}
\end{equation}
Reconstruction requires positive windows, not valid labels or matched windows:
$(1,0)$ and $(1,1)$ both OR-reduce to 1. Exact and invalid-label flips are
diagnostic. With $n_q=|F_q|$, $p_q=|P_q|$, $z_q=n_q-p_q$, P2 is the
disjunction of inequalities in $n,p$, the unreduced pair $(z,n)$ and
canonical-window multisets. No division is used, including for $(0,0)$.
Cross-encoding windows match through canonical prefix/interior/suffix
correspondence; unmatched boundaries stay unmatched. Order is ignored,
but duplicates count. Allocation can therefore change without losing an answer.

\paragraph{Dependence-aware units.}
\label{sec:appendix-dependence}
The minimum-enclosing critical set yields 1,408/23,814 tokenizer--annotation cells,
973/3,402 annotations, 790/2,330 records, 785/2,302 text hashes and
945/3,311 text--surface--label fingerprints. Tokenizer/language/split/label
partitions share annotations; between-group differences may be confounded.

\subsection{Source return and verification}
\label{sec:appendix-verification}
Let $0=r_0<\cdots<r_m=|y|$ be normalized EGC boundaries and
$0=q_0<\cdots<q_m=|x|$ their aligned raw boundaries, with
$y[r_i:r_{i+1}]\canon x[q_i:q_{i+1}]$. For $0\le u<v\le|y|$, set
$i^*=\max\{k:r_k\le u\}$, $j^*=\min\{k:r_k\ge v\}$ and return
$[q_{i^*},q_{j^*})$: exact at aligned boundaries, otherwise the minimal
source EGC cover. Reject out-of-domain intervals, including nonempty
requests on empty text. Independent enumeration checks minimality, mode,
gold and round-trip enclosure. All natural returns are exact; synthetic controls cover interior endpoints
and rejection of invalid or noncanonical requests.

The UCD 16/\texttt{regex}-17 hybrid and coherent ICU4J 16/17 agree on
all census eligibility and contract decisions. ICU passes official Unicode
conformance tests and independently searches EGC boundaries.
An independent reconstruction from locked inputs reproduces 1,408 positives
with zero decision/return mismatches; it shares the producer's tokenizer backend.

\subsection{Keep-and-Close}
\label{sec:keep-close}
Let $t(i)$ be \texttt{char\_to\_token} for character $i$. Special tokens are
never trainable. For gold $[a,b)$ with label $y$, \emph{backoff} advances an
undefined $t(a)$ to the first addressable character before $b$, and retreats
an undefined $t(b-1)$ to the last addressable character at or after $a$.
Drop spans with no such character or reversed token order. Repeat this
search in the truncated window, restarting from the original character
endpoints; drop failures and spans whose tokens overlap an earlier kept span.
Otherwise tag B-$y$, I-$y$, \ldots. This window search can rescue visible
prefixes even when full-map endpoints exist. \emph{Overlap} instead requires
its full intersecting-token interval to survive truncation; it shares the
collision rule, not the window policy.

The BIO parser returns character spans and trims whitespace.
\emph{Historical Close} extends the end over consecutive characters with
undefined $t(i)$, stopping at the first addressable character, then trims
again. \emph{Same-EGC Close} additionally stops at the end of the original
final code point's cluster; \emph{Mn-only Close} stops at the first character
outside Unicode's nonspacing-mark category. They extend only the end, never
merge predictions and use no gold labels; final trimming can shorten spans.
We recommend same-EGC Close. Original \kc{} uses backoff or overlap with
historical Close (archived backoff name R/abs); all three Close variants have
equal F1 on the tested checkpoint groups (Appendix~\ref{sec:appendix-rr}).

\subsection{Statistical units and evidence status}
\label{sec:stat-units}
Exact span-and-label micro-F1 uses a 0--100 scale. TF 4.57/5.2 denotes
Transformers 4.57.6/5.2.0; Qwen1.5B denotes Qwen2.5-1.5B; NER XLM-R and
AfroXLMR are the large variants. Ten-seed grids use fp32, batch 16, a
256-token window and seeds 101--110, with per-cell checkpoint reload checks.
The census and original ten-seed grid are primary studies. Subsequent
comparisons are post-result; several reuse test sets, and Trainer controls
reuse seeds. Execution locks support traceability, not confirmation on
untouched data. Overlap, YoNER training, untuned three-seed 7B and the
mechanism, specificity and task probes are exploratory.

Ten-seed paired $t$ tests use Holm correction within each study and TOST
at $\pm1$ F1; unadjusted 90\% seed intervals show precision, not adjusted
equivalence decisions. Only mDeBERTa establishes full-data KC--NFC
equivalence (Table~\ref{tab:seed-equivalence}). Record bootstrap
(10,000 resamples, seed 7331) fixes trained seeds, shares record indices
across arms and seeds, sums TP/P/G within each seed and averages its
micro-F1 across seeds. It measures record variability, not training variability.
For zero standard error, paired tests assign $p=1$ to zero and $p=0$ to
nonzero constant differences; TOST uses a point interval with $p=0$ only
strictly inside the margin, otherwise $p=1$, before Holm correction.
Three-seed Trainer controls report descriptive means and sample SDs without
inferential tests.
\section{Census, Consumers and Natural Exposure}
\label{sec:app-census}

\subsection{Census construction}
\label{sec:appendix-data}
MasakhaNER-X \texttt{ba5843cd} contains 60 JSONL files, 20 languages,
60,465 records and 90,916 native annotations. DATE/LOC/ORG/PER spans use
half-open UTF-8 byte endpoints. Eligibility requires the frozen schema,
round-tripping byte endpoints, nonempty EGC-aligned spans, a non-NFC gold
surface and canonical correspondence. All schema, endpoint and EGC checks
pass; only the surface-change criterion excludes annotations. Three Unicode
backends agree on every exposure category and find unique counterparts
for all annotations. The census includes all 3,402 inside-changing spans:
2,074 Yoruba, 883 Ghom\'al\'a', 192 Ewe and 253 Mossi
(Supplementary Table~S9). The manifest binds them to hashes,
file/line/span locators, byte/code-point intervals and labels without text.

Removing Yoruba leaves 124 of
1,408 minimum-enclosing positives, and removing Qwen leaves 840. Igbo has
dot-below vowels but no eligible span here.
\paragraph{Outside-span exposure.}\label{sec:appendix-e6}
All 28 tokenizer--consumer configurations have P1=$0/5{,}600$ on unchanged
gold spans with changed prefixes/suffixes, contrary to the frozen
``nonzero but lower'' prediction. Zero includes stable failures.
The comparison with the separate inside-changing population is descriptive.

\subsection{Consumer decomposition}
\label{sec:appendix-results}
Minimum-enclosing P1=$1{,}408$ comprises 91 support and 1,317 reconstruction
flips (1,260 forward, 57 reverse). Text-only NFC keeps obsolete offsets,
so lacks corresponding gold spans for P1: its historical aggregate reports
23,814 annotation-corruption cells and 5,964 projection failures.
Exact remapping and source return report zero P1, projection and annotation
failures on 23,814 cells; source return has no incorrect return.
These text-only/source-return totals are historical server aggregates,
not independently recounted portable rows, and do not determine the
primary consumer comparison.

\begin{table*}[!t]
    \centering
    \setlength{\tabcolsep}{3.5pt}
\small
    {\setlength{\tabcolsep}{\dimexpr\tabcolsep*7/8\relax}\begin{tabularx}{\linewidth}{|Y||l|r|r|r|r|r|}
\Xhline{1.25pt}
\rowcolor{hdrgray}
\multicolumn{1}{|>{\centering\arraybackslash}p{\tableXwidth}||}{}
& \multicolumn{1}{c|}{}
& \multicolumn{1}{c|}{Minimum enclosing}
& \multicolumn{4}{c|}{\texttt{char\_to\_token} consumer} \\
\hhline{|>{\arrayrulecolor{hdrgray}}->{\arrayrulecolor{black}}||>{\arrayrulecolor{hdrgray}}->{\arrayrulecolor{black}}|-|-|-|-|-|}
\rowcolor{hdrgray}
\multicolumn{1}{|>{\centering\arraybackslash}p{\tableXwidth}||}{\multirow{-2}{*}{\graymergedcell{\tableXwidth}{Repository}}}
& \multicolumn{1}{c|}{\multirow{-2}{*}{\graymergedtext{\texttt{3f076fdb}}{Revision}}}
& \multicolumn{1}{c|}{Crit.}
& \multicolumn{1}{c|}{$\pcrit$}
& \multicolumn{1}{c|}{$\Delta_S$}
& \multicolumn{1}{c|}{$\Delta_C$}
& \multicolumn{1}{c|}{Unal.} \\
\hline\hline
        \texttt{bert-base-multilingual-cased} & \texttt{3f076fdb} & 0 & 0 & 0 & 0 & 0 \\
        \texttt{FacebookAI/xlm-roberta-base} & \texttt{e73636d4} & 0 & 0 & 0 & 0 & 0 \\
        \texttt{google/mt5-small} & \texttt{73fb5dbe} & 0 & 0 & 0 & 0 & 0 \\
        \texttt{bigscience/bloom-560m} & \texttt{ac2ae5fa} & 44 & 29 & 0 & 29 & 0 \\
        \texttt{openai-community/gpt2} & \texttt{607a30d7} & 507 & 33 & 0 & 33 & 0 \\
        \texttt{Qwen/Qwen2.5-0.5B-Instruct} & \texttt{7ae55760} & 568 & 1,646 & 1,646 & 0 & 1,646 \\
        \texttt{mistralai/Mistral-7B-Instruct-v0.3} & \texttt{c170c708} & 289 & 289 & 0 & 289 & 0 \\
\hline
        Total (23,814 cells) & & 1,408 & 1,997 & 1,646 & 351 & 1,646 \\
\Xhline{0.5pt}
    \end{tabularx}}
    \caption{Consumer comparison on 3,402 annotations per tokenizer revision.
    Crit.: minimum-enclosing critical cells. Endpoint-consumer columns follow
    Equation~\ref{eq:critical-endpoints}. Unal.: raw
    \texttt{character\_unaligned}. All other statuses are \texttt{ok}.}
    \label{tab:tokenizers}
\end{table*}

The positives partition into inside-only 39, inside+suffix 257,
prefix+inside 251 and all-three 861; all contain marks, 254 multiple marks.
Equation~\ref{eq:critical-endpoints} counts reconstruction flips only when
both arms are supported, giving HF $1{,}997=1{,}646+351$
(Table~\ref{tab:hf-states}). Token-count change is neither necessary
(16 unchanged/critical cells) nor sufficient (16,022 changed/noncritical).

\begin{table*}[!t]
\centering
\begin{minipage}[t]{0.47\textwidth}

\small
    {\setlength{\tabcolsep}{\dimexpr\tabcolsep*3/4\relax}\begin{tabularx}{\linewidth}[t]{|Z||r|r|r|}
\Xhline{1.25pt}
        \rowcolor{hdrgray} \multicolumn{1}{|>{\centering\arraybackslash}p{\tableXwidth}||}{raw $\rightarrow$ \nfc{}} & \multicolumn{1}{c|}{Unsup.} & \multicolumn{1}{c|}{Noncan.} & \multicolumn{1}{c|}{Valid} \\
\hline\hline
        Unsupported & 0 & 1,259 & 387 \\
        Noncanonical & 0 & 9,457 & 294 \\
        Valid & 0 & 57 & 12,360 \\
\Xhline{0.5pt}
    \end{tabularx}}
    \caption{HF transitions from raw rows to \nfc{} columns (23,814 cells).
    Unsup.: unsupported. Noncan.: supported but noncanonical.
    P1 includes alignment support flips from the unsupported row and reconstruction
    flips between noncanonical and valid states.}
    \label{tab:hf-states}
\end{minipage}\hfill
\begin{minipage}[t]{0.49\textwidth}
\small

\setlength{\tabcolsep}{4pt}
\begin{tabularx}{\linewidth}[t]{|R||r|r|}
\Xhline{1.25pt}
\rowcolor{hdrgray} \multicolumn{1}{|>{\centering\arraybackslash}p{\tableXwidth}||}{Released path} & \multicolumn{1}{c|}{$\Delta_S$} & \multicolumn{1}{c|}{$\Delta_C$} \\
\hline\hline
\texttt{run\_ner} (\texttt{word\_ids})$^{\dagger}$ & 0 & 0 \\
\texttt{run\_qa} features & 91 & 591 \\
\texttt{run\_qa} features (mBERT) & 39 & 0 \\
spaCy \texttt{char\_span}, \texttt{xx} & 150 & 0 \\
spaCy \texttt{char\_span}, \texttt{bg} & 3 & 0 \\
spacy-transformers alignment & 150 & 252 \\
Label Studio converter & 0 & 0 \\
\hline\hline
GLiNER \texttt{predict\_entities}$^{\ddagger}$ & 570 & -- \\
\Xhline{0.5pt}
\end{tabularx}
    \caption{Released paths on 3,402 pairs. $\Delta_S$/\,$\Delta_C$:
    support/reconstruction flips. $^{\dagger}$3,324 word-aligned pairs.
    $^{\ddagger}$Exact span-and-type recovery in one form only.}
    \label{tab:released}
\end{minipage}
\end{table*}

\subsection{Released paths and GLiNER splitter}
\label{sec:appendix-x2}
Table~\ref{tab:released} calls pinned shipped entry points, using
mDeBERTa-v3 unless marked: Transformers' \texttt{tokenize\_and\_align\_labels}
(\texttt{run\_ner.py}) and \texttt{prepare\_train\_features}
(\texttt{run\_qa.py}) \citep{huggingface2026examples}; spaCy
\texttt{Doc.char\_span} in strict/contract/expand modes for
\texttt{xx/yo/vi/en/bg} \citep{spacy2026span}; spacy-transformers 1.4.0
\texttt{get\_alignment\_via\_offset\_mapping}
\citep{explosion2026spacytransformers}; and Label Studio Converter 0.0.59
\texttt{create\_tokens\_and\_tags} \citep{humansignal2026converter}.
The historical full-census spaCy-BILUO aggregate has 150 raw-invalid to
NFC-valid pairs and no reverse transitions; its per-pair decomposition
cannot be regenerated from the portable package.

For \texttt{xx}, contract trades support for reconstruction flips (98/54),
while expand turns all 150 into reconstruction flips. English and Yoruba
behave like \texttt{xx}; Vietnamese strict flips 65 pairs.
The mBERT QA path loses support for 39 pairs. spacy-transformers adds 54
source-return errors. This audit covers 39/69 planned cells; SpanMarker's
pre-split trainer was not tested. Trained token-classification pipelines
appear in Appendix~\ref{sec:pipeline-decomposition}. Structural N/A
combinations are excluded from denominators. A historical XQuAD NFC--NFD
allocation path lacks per-cell replay and supports no claim.

\paragraph{Released \texttt{run\_qa} repair (E6).}
Applying Keep and same-EGC Close directly to the released
\texttt{run\_qa.prepare\_train\_features} builder (Transformers v4.57.6
source, run under mDeBERTa-v3/Transformers 5.2.0) eliminates all 91
alignment support flips and 591 reconstruction flips
(Table~\ref{tab:runqa-repair}). On mBERT, all four conditions retain 39
alignment support flips and 5 stable-invalid pairs because each is a
Ghom\'al\'a' span containing an \texttt{[UNK]} token in raw form.

\begin{table}[!t]
\centering
\footnotesize
\setlength{\tabcolsep}{2.5pt}
\begin{tabularx}{\columnwidth}{|Y||c|c|c|c|}
\Xhline{1.25pt}
\rowcolor{hdrgray} \multicolumn{1}{|>{\centering\arraybackslash}p{\tableXwidth}||}{Tokenizer} & \multicolumn{1}{c|}{Released} & \multicolumn{1}{c|}{Keep} & \multicolumn{1}{c|}{Close} & \multicolumn{1}{c|}{K+C} \\
\hline\hline
mDeBERTa-v3 & 91 / 591 & 0 / 613 & 91 / 591 & 0 / 0 \\
mBERT & 39 / 0 & 39 / 0 & 39 / 0 & 39 / 0 \\
\Xhline{0.5pt}
\end{tabularx}
\caption{Feature-level replay of \texttt{run\_qa.prepare\_train\_features}
on 3,402 census pairs (Transformers 5.2.0). Entries report alignment
support flips / reconstruction flips ($\Delta_S / \Delta_C$). K+C:
Keep+Close. mBERT flips involve \texttt{[UNK]} tokens in raw form.}
\label{tab:runqa-repair}
\end{table}

\paragraph{GLiNER splitter.}\label{sec:gliner-splitter}
GLiNER 0.2.29 \citep{zaratiana2024gliner} calls \texttt{predict\_entities}
with \texttt{gliner\_multi-v2.1}, threshold 0.5 and all four types together
on 3,402 pairs (2,330 source documents), returning NFC predictions to raw
coordinates.\footnote{\href{https://pypi.org/project/gliner/0.2.29/}{GLiNER 0.2.29};
\href{https://huggingface.co/urchade/gliner_multi-v2.1/tree/443d26d654e0324125a96bebd8e796c14ff2efe6}{pinned model}.}
The released splitter gives exact span/type recall 3.38\% raw versus
19.84\% NFC: $+16.46$ points $[15.13,17.86]$ (source-document bootstrap).
Preserving its rules but forbidding within-EGC cuts gives 24.31\%/24.49\%:
$+0.18$ $[-0.06,0.42]$. Within-EGC word intervals fall from 104,765 raw
and 24,193 NFC to zero. Table~\ref{tab:released}'s 570 one-form pairs use
this all-types, exact-span criterion.

A bounded GitHub search (574 files, 503 repositories) finds two independent
repositories using native \texttt{char\_to\_token} endpoints for annotated
spans, one NER \citep{binder2026pytorchie} and one QA. This does not estimate
deployment frequency; the NER skip is in a non-default branch whose
end-to-end operation we could not verify.

\subsection{spaCy training check}
\label{sec:appendix-e5-v3}
A blank multilingual spaCy pipeline with one transition-based recognizer
(30 epochs, batch 64, dropout 0.2) trains on the Yoruba training split
(1,441 records, 2,305 annotated spans). Raw/O passes strict-aligned raw entities; raw/missing also
passes unalignable entities with their tokens unannotated; NFC/common
passes entities aligned in both forms; NFC/all passes all NFC-aligned
entities. Evaluation uses each arm's native form.
Across 24 seeds (primes 151--277), full-test F1 is 62.86/63.28/65.25/66.55.
NFC/all minus raw/O is $+3.689$ $[3.107,4.270]$, positive in every seed;
raw/missing minus raw/O is $+0.416$ $[-0.106,0.939]$, inconclusive as in
the disjoint earlier 24-seed run ($-0.011$ $[-0.525,0.503]$).
Brackets are paired-seed $t$ intervals on the same corpus. Saved counts
reproduce scores/intervals, but prepared gold and historical input/order
hashes are unavailable for independent rescoring. Supplementary Tables
S3--S4 retain the initial five-seed study.

\subsection{Natural exposure surveys}
\label{sec:appendix-exposure}
\begin{table}[!t]
    \centering
\setlength{\tabcolsep}{3.5pt}
\small
{\setlength{\tabcolsep}{\dimexpr\tabcolsep*4/7\relax}\begin{tabularx}{\linewidth}{|Z||r|r|r|r|}
\Xhline{1.25pt}
\rowcolor{hdrgray} \multicolumn{1}{|>{\centering\arraybackslash}p{\tableXwidth}||}{Corpus} & \multicolumn{1}{c|}{Spans} & \multicolumn{1}{c|}{Chg.} & \multicolumn{1}{c|}{Final} & \multicolumn{1}{c|}{Flips} \\
\hline\hline
MLQA (answers) & 173,830 & 0$^{a}$ & 0 & 0$^{b}$ \\
UD treebanks ($\times$4) & 519,023 & 0 & 0 & -- \\
\hline\hline
Yor\`ub\'a Global Voices & 1,366 & 10 & 2 & 2 \\
PhoNER\_COVID19 & 34,980 & 205 & 50 & 50 \\
HiNER-original & 710,748 & 569 & n/a$^{\dagger}$ & 0 \\
OpenNER-standardized$^{\ddagger}$ & 1,416,559 & 10,775 & 5,681 & 5,676 \\
OpenNER-core-types$^{\ddagger}$ & 1,037,087 & 8,502 & 4,871 & 4,870 \\
\hline\hline
13 other Hub corpora & 5,303,777 & 28 & 0 & n/s \\
\Xhline{0.5pt}
\end{tabularx}}

\vspace{1pt}
\begin{minipage}{\columnwidth}\footnotesize\raggedright
Chg.\ = \nfc{}-changed. Final = span-final composing. Flips = Qwen2.5 endpoint flips. n/s = not surveyed. $^{a}$No changed context or answer. $^{b}$P1\,=\,0 in all 3,210 cells. $^{\dagger}$Direction not classified in the receipt (not 0).
\end{minipage}
    \caption{Natural exposure outside the main census.
$^{\ddagger}$OpenNER aggregates overlap sources used here, including MasakhaNER.}
    \label{tab:exposure}
\end{table}
\begin{table*}[!t]
\centering
\small
\setlength{\tabcolsep}{5pt}
\begin{tabular}{|c||c|r|r|r|r|r|}
\Xhline{1.25pt}
\rowcolor{hdrgray} Corpus & Split & \multicolumn{1}{c|}{Records} & \multicolumn{1}{c|}{Entities} & \multicolumn{1}{c|}{Endpoint drops} & \multicolumn{1}{c|}{\ensuremath{\vcenter{\hbox{\shortstack[c]{\strut Window\\\strut Endpoint/Keep}}}}} & \multicolumn{1}{c|}{Collisions} \\
\hline\hline
Yoruba & Train & 1,441 & 2,305 & 530 & $0/0$ & 1 \\
 & Validation & 1,000 & 1,050 & 372 & $0/0$ & 0 \\
 & Test & 1,000 & 1,220 & 405 & $0/0$ & 0 \\
\hline\hline
Ghom\'al\'a' & Train & 1,441 & 1,168 & 137 & $0/0$ & 0 \\
 & Validation & 483 & 354 & 37 & $0/0$ & 0 \\
 & Test & 966 & 1,052 & 96 & $0/0$ & 0 \\
\hline\hline
Ewe & Train & 1,441 & 2,212 & 4 & $0/0$ & 0 \\
 & Validation & 501 & 1,157 & 1 & $0/0$ & 0 \\
 & Test & 1,000 & 2,342 & 3 & $0/0$ & 0 \\
\hline\hline
Mossi & Train & 1,441 & 1,370 & 61 & $0/0$ & 0 \\
 & Validation & 648 & 797 & 0 & $0/0$ & 2 \\
 & Test & 1,000 & 957 & 0 & $0/0$ & 0 \\
\hline\hline
YoNER & Train & 745 & 1,298 & 5 & $5/5$ & 0 \\
 & Validation & 400 & 727 & 1 & $0/0$ & 0 \\
 & Test & 2,520 & 3,543 & 32 & $9/8$ & 0 \\
\hline\hline
KLUE & Train & 21,008 & 51,373 & 0 & $0/0$ & 37 \\
 & Dev & 5,000 & 14,257 & 0 & $0/0$ & 5 \\
\Xhline{0.5pt}
\end{tabular}
\caption{Complete stored-split audit under mDeBERTa-v3/Transformers 5.2.0.
Consumer drops, window omissions and collisions are distinct counts.
Window counts list Endpoint/Keep separately. Keep has zero consumer drops in every row. Collision counts are the same
for both labeling variants.}
\label{tab:natural-workflow-full}
\end{table*}
Both OpenNER aggregates \citep{palenmichel2025openner} overlap sources
already used here: 4,970/10,552 span-final composing spans come from
MasakhaNER~2.0 Yoruba. Their other 32 independent sub-corpora have
1,266,594 spans, 39 NFC-changed and none span-final composing.
Wikipedia sampling (10,000 articles per language where available) finds
non-NFC text in four Yoruba articles and none in Igbo, Hausa, Ewe,
Vietnamese, Hindi, Korean, Greek or French; dumps are source-normalized,
and planned raw-web downloads failed. Four UD treebanks (519,023 aligned
tokens) have no exposed token span, so no consumer run followed.

\paragraph{Endpoint condition.}\label{sec:appendix-e10}
Among four corpora ordered before download, HiNER first meets the 500-span
exposure floor (569). All endpoint support-flip counts are zero; its
four-consumer/seven-revision grid has only one strict-boundary BLOOM flip.
Two of four predictions fail: in-span canonical variation alone produces
no alignment support flip in this grid.
In all downloaded corpora with span-final composing spans, Qwen flips
exactly the composing set (PhoNER 50 of 205 exposed; Global Voices 2);
the other six revisions flip none, matching all four narrower predictions.

\paragraph{Mechanical selection.}\label{sec:appendix-e12}
A frozen top-300 Hub query and metadata filter lock 17 datasets; 15 read
as BIO, totaling 7,757,423 spans. Four have exposure; only the two OpenNER
aggregates exceed 100 span-final composing spans. All 10,552 such spans
come from 31 previously used sub-corpora. Qwen flips 5,676/5,681 and
4,870/4,871 composing spans; the other six revisions flip none. The six
exceptions (base, class-220 mark, composing mark) remain unexplained:
span-final composition is necessary here, not sufficient. On the larger
aggregate, Qwen alignment support flips are 5,676/1,420/231/0 for endpoint/strict/
minimum/overlap; normalizer-free GPT-2/Mistral/BLOOM strict consumers still
flip 1,945/1,056/25 pairs under external raw--NFC comparison.

\subsection{Complete stored-split audit}
\label{sec:natural-workflow-audit}
We audit every entity in 42,035 stored records with mDeBERTa-v3,
Transformers 5.2.0, length 256 and our Endpoint/Keep labeling code.
Consumer drops, window omissions and collisions are distinct.
MasakhaNER-X preserves released strings with byte-to-code-point conversion;
YoNER reconstructs tokens with spaces under existing domain/overlap filters;
KLUE \citep{park2021klue} preserves official TSV text/spaces. No decomposition
is injected. The 1,441 Yoruba training records precede the ten-record
removal in training controls. Rates describe these prepared releases,
not independent samples of language use.

NFC remapping removes every natural Endpoint drop at legal EGC boundaries;
Keep has none, but truncations/collisions remain. Native KLUE has zero drops
in 26,008 records, 42 collisions and 48 illegal-EGC annotations. Gold-word
alignment covers only part of MasakhaNER-X, so its word-ID counts cannot
use the full character-span denominator; matched workflows derive
boundaries from text.
\section{Tokenizer and Normalizer Mechanisms}
\label{sec:app-mechanisms}
\label{sec:appendix-tokenizers}
The census uses mBERT,\footnote{\href{https://github.com/google-research/bert/blob/master/multilingual.md}{Multilingual BERT release documentation}.} XLM-R, mT5, BLOOM, GPT-2, Qwen2.5-0.5B-Instruct
and Mistral-7B. Table~\ref{tab:e1-native} includes the expanded panel and
all model references. Revisions, assets and loader settings are frozen.

\subsection{Loaded backends}
Although XLM-R's \texttt{tokenizer.json} declares \texttt{Precompiled},
its native \texttt{AutoTokenizer} class under 5.2.0 rebuilds a
\texttt{Strip}/\texttt{Replace} backend. Direct
\texttt{Tokenizer.from\_file} retains Precompiled; the frozen file matches
the same-commit download. Frozen mT5 has no \texttt{tokenizer.json} and is
rebuilt from sentencepiece. The census measures instantiated objects,
not declared configurations.

\subsection{Expanded panel}
\label{sec:appendix-e1}
Across 24 revisions, eight composing and five accent-stripping normalizers
each cause 1,646 endpoint alignment support flips; eleven others cause none when
DeepSeek-V3 uses its released file. Its two-file AutoTokenizer conversion
instead gives 320 (Appendix~\ref{sec:appendix-e8}). The expanded native
panel has 18 revisions (17 new plus XLM-R-base), under Transformers
5.2.0/tokenizers 0.22.2. Four gated candidates and one without a fast
tokenizer are N/A. No acquired native backend uses Precompiled;
fresh-NFC controls reproduce payloads. These are observed revisions,
not independent family replications.

\begin{table*}[!t]
\centering
\small
\setlength{\tabcolsep}{4pt}
\begin{tabularx}{\linewidth}{|l|X|r|r|r|}
\Xhline{1.25pt}
\rowcolor{hdrgray} \multicolumn{1}{|c|}{Live class} & \multicolumn{1}{>{\centering\arraybackslash}p{\tableXwidth}|}{Revisions (model references)} & \multicolumn{1}{c|}{$\Delta_S$} & \multicolumn{1}{c|}{$\Delta_C$} & \multicolumn{1}{c|}{P1} \\
\hline\hline
Composing (8) & GPT-NeoX-20B \citep{black2022gptneox}; Qwen2-7B \citep{qwen2024qwen2}; Qwen2.5-0.5B/7B-Instruct \citep{qwen2024qwen25}; Qwen3-8B \citep{qwen2025qwen3}; mBART-50 \citep{tang2021mbart50}; NLLB-200-distilled-600M \citep{nllb2022nllb}; mDeBERTa-v3-base \citep{he2021debertav3} & 1,646 & 0 & 1,646 \\\hline
Strip accents (5) & ALBERT-base-v2 \citep{lan2019albert}; DistilBERT-base-uncased \citep{sanh2019distilbert}; BERT-base-uncased \citep{devlin2019bert}; ELECTRA-base-discriminator \citep{clark2020electra}; XLNet-base-cased \citep{yang2019xlnet} & 1,646 & 0 & 1,646 \\\hline
None/other (5) & mBERT-cased \citep{devlin2019bert}; XLM-R-base \citep{conneau2020xlmr}; mT5-small \citep{xue2021mt5}; BGE-M3 \citep{chen2024bgem3}; multilingual-E5-base \citep{wang2024multilinguale5} & 0 & 0 & 0 \\\hline
None & BLOOM-560m \citep{bigscience2023bloom} & 0 & 29 & 29 \\
None & GPT-2 \citep{radford2019gpt2} & 0 & 33 & 33 \\
None & Mistral-7B-Instruct-v0.3 \citep{jiang2023mistral} & 0 & 289 & 289 \\
None & Meta-Llama-3.1-8B \citep{grattafiori2024llama3} & 0 & 106 & 106 \\
None & OLMo-2-1124-7B \citep{olmo2024olmo2} & 0 & 51 & 51 \\
Auto/none & DeepSeek-V3 \citep{deepseekai2024deepseekv3} & 320 & 462 & 782 \\
Released/none & \quad Same DeepSeek-V3 revision, released file & 0 & 131 & 131 \\\hline
\end{tabularx}
\caption{Endpoint outcomes for all 24 main-panel revisions, 3,402 cells each. Grouped rows give counts per revision, not group totals. The last two rows are alternative loading paths of one revision. The eight composing and five accent-stripping revisions each flip 1,646 supports; the remaining eleven have zero alignment support flips when DeepSeek uses its released file. Other rows use native loading under Transformers 5.2.0/tokenizers 0.22.2. Full repository names and hashes are in the manifest.}
\label{tab:e1-native}
\end{table*}

\subsection{Component interventions}
\label{sec:appendix-e2}
We fresh-load each base and modify only its live component, keeping
vocabulary, merges and added tokens fixed. Preliminary file edits were
overwritten by native loaders. Table~\ref{tab:e2-factorial} uses the
locked released XLM-R Precompiled donor and identical spans/encodings
across consumers.

\begin{table*}[!t]
    \centering
\small
    {\setlength{\tabcolsep}{\dimexpr\tabcolsep*6/7\relax}\begin{tabularx}{\linewidth}{|Z||r|r|r|r|r|r|}
\Xhline{1.25pt}
        \rowcolor{hdrgray} \multicolumn{1}{|>{\centering\arraybackslash}p{\tableXwidth}||}{Active configuration} & \multicolumn{1}{c|}{HF $\Delta_S$} & \multicolumn{1}{c|}{HF $\Delta_C$} & \multicolumn{1}{c|}{HF P1} & \multicolumn{1}{c|}{Min. P1} & \multicolumn{1}{c|}{Strict P1} & \multicolumn{1}{c|}{Overlap P1} \\
\hline\hline
        Qwen native & 1,646 & 0 & 1,646 & 568 & 494 & 387 \\
        Qwen null & 0 & 116 & 116 & 325 & 325 & 116 \\
        Qwen NFD & 0 & 0 & 0 & 567 & 567 & 0 \\
        Qwen Precompiled & 1,661 & 1 & 1,662 & 571 & 497 & 391 \\
        Qwen trim & 1,646 & 0 & 1,646 & 1,560 & 1,560 & 1,560 \\
        mBERT native & 0 & 0 & 0 & 0 & 0 & 0 \\
        mBERT strip accents & 1,646 & 0 & 1,646 & 1,646 & 1,646 & 1,646 \\
        GPT-2 native & 0 & 33 & 33 & 507 & 507 & 33 \\
        GPT-2 trim & 0 & 0 & 0 & 2 & 2 & 2 \\
        BLOOM native & 0 & 29 & 29 & 44 & 44 & 29 \\
        BLOOM trim & 0 & 39 & 39 & 39 & 39 & 39 \\
\Xhline{0.5pt}
    \end{tabularx}}
    \caption{Component interventions with vocabulary and merges fixed (3,402 cells
    per consumer/configuration). HF denotes endpoint \texttt{char\_to\_token},
    and Min. denotes minimum enclosing. Trim sets \texttt{trim\_offsets=true} in the
    active post-processor. Consumers share encodings.}
    \label{tab:e2-factorial}
\end{table*}

Removing Qwen composition eliminates alignment support flips, but null leaves HF
P1=116, below the predicted 367--407; NFD gives HF P1 zero while
minimum/strict flips remain. All 1,646 accent-stripping mBERT support
flips end in Unicode nonspacing marks (\texttt{Mn}). Qwen's Precompiled
graft changes raw token IDs on 425 pairs, no NFC IDs, and produces
1,661 alignment support flips (P1=1,662), refuting the predicted zero.
Trim improves absolute validity yet raises BLOOM P1 from 29 to 39:
paired change and validity are different outcomes.

\paragraph{Upstream repair.}\label{sec:upstream-repair}
Normalizer replacement need not preserve token IDs. An alternative would
preserve normalized text/model inputs while retaining composed characters'
full source coverage in alignment metadata
\citep{huggingface2026normalizers,huggingface2026batchencoding}.
Endpoint lookup and returned intervals must both use that coverage,
with conventions for reordering, shared coverage and removed characters.
This unimplemented repair could replace Keep/Close for the diagnosed
orphaned-mark interface; it needs consumer regression tests. Models already
trained with lost labels still need corrected supervision, and generated
string grounding remains separate (\S\ref{sec:beyond}).

\subsection{Grafts and loading paths}
\label{sec:appendix-e8}
All three graft predictions hold: native controls reproduce the census;
NFC grafts on XLM-R, mT5 and mBERT yield exactly Qwen's 1,646-flip set;
and released Precompiled gives a superset, 1,661. XLM-R receives NFC
prepended to or replacing its native Sequence, mT5 an added NFC component,
and mBERT NFC before BertNormalizer. Minimum enclosing has 91 support
flips throughout; strict has 494 for native Qwen and 1,646 for each graft.
The \texttt{NormalizedString} interface identifies the same 1,646
annotations: source intervals start correctly but end one code point early,
a $(0,-1)$ discrepancy.

DeepSeek-V3's released \texttt{tokenizer.json} at \texttt{e815299b} is
byte-level BPE with no normalizer; it gives $\Delta_S=0$, $\Delta_C=131$
under all four surveyed releases. AutoTokenizer instead gives 320 support
flips, attributing them to the constructor path.
Supplementary Table S7 reports each tokenizer's encode--decode round trip.
Five composing byte-level revisions return canonical text but never raw
surfaces (0/3,402), relevant to grounding
(Appendix~\ref{sec:llm-protocol}). Classifying DeepSeek-V3 as lossless
from configuration does not guarantee an exact round trip.

\subsection{Hub cohort and library releases}
\label{sec:appendix-x1}
Before Unicode probing, we select the 100 most-downloaded fast tokenizers
among token-classification/fill-mask models, the top ten token-classification
releases from two African-NER authors, generation models with over one
million downloads, and all named panel repositories: 238 total, queried
3 October 2026. Each is loaded natively under four releases; the instantiated
normalizer is recorded. Failed loads remain in lower-bound/download-share
denominators, with no imputation; loaded download share instead conditions
on successfully loaded repositories (Table~\ref{tab:x1-versions}).

\begin{table*}[!t]
    \centering
\small
\setlength{\tabcolsep}{4pt}

{\setlength{\tabcolsep}{\dimexpr\tabcolsep*5/6\relax}\begin{tabularx}{\linewidth}{|Z||r|r|r|r|r|}
\Xhline{1.25pt}
\rowcolor{hdrgray} \multicolumn{1}{|>{\centering\arraybackslash}p{\tableXwidth}||}{Transformers} & \multicolumn{1}{c|}{Loaded} & \multicolumn{1}{c|}{Failed} & \multicolumn{1}{c|}{Affected} & \multicolumn{1}{c|}{Download share (LB)} & \multicolumn{1}{c|}{Loaded download share} \\
\hline\hline
4.40.2 & 161 & 77 & $\ge$102 & $\ge$48.5\% & 74.5\% \\
4.46.3 & 199 & 39 & $\ge$125 & $\ge$64.8\% & 74.9\% \\
4.57.6 & 194 & 44 & $\ge$123 & $\ge$64.7\% & 75.8\% \\
5.2.0 & 206 & 32 & $\ge$96 & $\ge$51.2\% & 57.7\% \\
\Xhline{0.5pt}
\end{tabularx}}
    \caption{Hub census across four Transformers releases (238 repositories).
    Affected shares are lower bounds retaining failed loads. Loaded download
    share uses only loaded repositories.}
    \label{tab:x1-versions}
\end{table*}
\begin{table*}[!b]
\centering
\small
\begin{tabular}{|l||l|c|c|c|}
\Xhline{1.25pt}
\rowcolor{hdrgray} \multicolumn{1}{|c||}{Backend / Transformers} & \multicolumn{1}{c|}{Mechanism} & Changed IDs & Exact before & Exact after \\
\hline\hline
\makecell[l]{mDeBERTa-v3 and\\Qwen2.5-1.5B / 5.2.0} & Latin & 0 & 150 & 100 \\
 & Reordering & 0 & 150 & 150 \\
 & Hangul & 0 & 150 & 100 \\
 & Singleton/exclusion & 0 & 150 & 150 \\
\hline\hline
XLM-R-large / 4.57.6 & Latin & 0 & 150 & 100 \\
 & Reordering & 120 & 120 & 140 \\
 & Hangul & 150 & 150 & 150 \\
 & Singleton/exclusion & 0 & 150 & 150 \\
\hline\hline
XLM-R-large / 5.2.0 & Latin & 150 & 150 & 150 \\
 & Reordering & 150 & 150 & 150 \\
 & Hangul & 150 & 150 & 150 \\
 & Singleton/exclusion & 150 & 150 & 150 \\
\Xhline{0.5pt}
\end{tabular}
\caption{Exact endpoint-consumer recovery of gold source coordinates:
150 held-out synthetic pairs per backbone and row; the first block reports identical results for both backbones. Changed IDs counts differing token-ID
sequences. Before/after follow each mechanism's transformation direction.}
\label{tab:pilot-mechanisms}
\end{table*}

The XLM-R release prediction holds: 4.57.6 loads
\texttt{XLMRobertaTokenizerFast}/Precompiled, whereas 5.2.0 loads \texttt{XLMRobertaTokenizer} and rebuilds the
Strip/Replace Sequence backend; we found no maintainer explanation. Two broader
predictions fail: seven loaded cells contradict ``alignment support flips exactly
when composing or stripping'', and six also contradict ``normalizer-free
byte-BPE never flips, except DeepSeek''.
Llama-3.1-8B and Mistral-Nemo flip only under 4.40.2 (1,835 and 100);
a bundled tokenizers offset bug is a possible, unconfirmed cause
\citep{huggingface2024offsetsissue}. The test repository
\texttt{julien-c/dummy-unknown} flips 207 pairs under every release;
\texttt{Kimi-K3-DSpark} composes under 5.2.0 yet has zero flips because
all endpoint queries fail in both arms.

Download shares describe this cohort, not deployed span pipelines.
Excluding four test-only repositories yields a 50.2\% lower bound under
5.2.0 (93 affected among 202 loaded of 234). Supplementary Table S8 groups
repositories by model-card language and loaded normalizer.

\subsection{Input changes versus boundary recovery}
\label{sec:pilot-mechanisms}
Four synthetic families each contain 300 paired fixtures split by character
template into 150 development and 150 held-out fixtures. Repeated equivalent
strings have known positions. Four backend--library configurations evaluate
four character consumers and a word-ID control. Templates recur across
contexts, and these character families appeared in earlier technical checks.

Table~\ref{tab:pilot-mechanisms} measures exact recovery of gold source
coordinates, including occurrence. Directions are composed to decomposed
for Latin/Hangul, canonical to reversed mark order, and original to NFC for
singleton/exclusion pairs. With unchanged token IDs, mDeBERTa and Qwen
lose 50/150 Latin and Hangul spans. Conversely, XLM-R 5.2.0 changes all
IDs while retaining every interval; 4.57.6 reordering improves recovery
from 120 to 140. ID changes and boundary failures can occur separately.
The word-ID control retains annotated-word visibility on every fixture
in both views for all four configurations.
\section{NER Training and Supervision Controls}
\label{sec:app-ner}
\label{sec:appendix-downstream}
\label{sec:appendix-r79}

\subsection{Aligned ten-seed study}
\label{sec:appendix-x3}
Gold words from MasakhaNER~2.0 are aligned to MasakhaNER-X by exact token and entity matching at raw-source EGC boundaries. Alignment retains 75.7\% of Yoruba records (Ghom\'al\'a'/Ewe/Mossi: 96.7/96.7/87.5\%); every arm excludes failures. The gold-word baseline gate requires mDeBERTa-v3 and AfroXLMR to fall within five F1 points of published scores: 87.05/89.59 pass against 86.7/89.3 \citep{adelani2022masakhaner}.

Each backbone--library--arm selects among eight recipes on development F1 with seed~1: learning rates $\{1,2,3,5\}\times10^{-5}$ and 10/20 epochs. Training uses seeds 101--110, batch 16, AdamW (weight decay 0.01), 10\% linear warm-up and linear decay. Projection and Close variants are defined in Appendix~\ref{sec:keep-close}. MinEnc uses minimum-enclosing labels; W-proxy/W-gold use whitespace/official words. R/plain and R/abs are separately tuned, while Qwen2.5-1.5B uses full fine-tuning.

Table~\ref{tab:x3-full} reports all arms and planned contrasts. The 19 contrasts and six TOST tests share one 25-test Holm family. Exposure concentration is the endpoint-minus-gold-word difference on records containing an NFC-changing entity minus that difference elsewhere. Difference in differences subtracts the unaffected pairs' mean KC-minus-endpoint effect from the affected pairs' mean: $+32.07$ $[28.89,35.40]$ (record bootstrap).

A shared-recipe check reruns all eight arms using each pair's gold-word-selected recipe (Table~\ref{tab:x3-shared}). Recovery remains 21.9--35.6 F1, with DiD $+31.6$ $[28.4,34.9]$. Only mDeBERTa establishes KC--NFC equivalence. Gold words lead KC by 1.7--2.7 on affected encoders under this gold-word-selected recipe. XLM-R's two releases share $3\times10^{-5}$/20 epochs, making endpoint F1 40.2 versus 73.9 a same-recipe comparison.

\begin{table*}[!t]
\centering
\setlength{\tabcolsep}{3pt}

\small
{\setlength{\tabcolsep}{\dimexpr\tabcolsep*8/9\relax}\begin{tabularx}{\linewidth}{|Z||l|r|r|r|r|r|r|r|}
\Xhline{1.25pt}
\rowcolor{hdrgray} \multicolumn{1}{|>{\centering\arraybackslash}p{\tableXwidth}||}{Backbone} & \multicolumn{1}{c|}{TF} & \multicolumn{1}{c|}{E/plain} & \multicolumn{1}{c|}{KC} & \multicolumn{1}{c|}{Joint \nfc{}} & \multicolumn{1}{c|}{Gold words} & \multicolumn{1}{c|}{KC$-$E/plain} & \multicolumn{1}{c|}{Gold words$-$KC} & \multicolumn{1}{c|}{KC$-$N (TOST)} \\
\hline\hline
mDeBERTa-v3 & 5.2.0 & 38.1 & 71.6 & 71.7 & 74.3 & +33.6 [29.8, 37.5]$^{\ast}$ & +2.7 [1.3, 4.1]$^{\ast}$ & $-$0.06 eq. \\
XLM-R-large & 4.57.6 & 40.2 & 75.3 & 75.7 & 77.0 & +35.1 [31.3, 39.2]$^{\ast}$ & +1.7 [0.6, 2.8] & $-$0.39 n.e. \\
AfroXLMR-large & 4.57.6 & 41.9 & 77.5 & 76.3 & 79.7 & +35.6 [31.8, 39.7]$^{\ast}$ & +2.2 [1.0, 3.3] & +1.24 n.e. \\
Qwen2.5-1.5B & 5.2.0 & 15.1 & 37.0 & 36.8 & 45.4 & +21.9 [18.8, 25.0]$^{\ast}$ & +8.4 [6.8, 9.9]$^{\ast}$ & +0.24 n.e. \\
\hline\hline
XLM-R-large & 5.2.0 & 73.9 & 73.9 & 74.9 & 78.7 & 0.0 [0.0, 0.0] & +4.8 [3.5, 6.1]$^{\ast}$ & $-$1.00 n.e. \\
mBERT & 5.2.0 & 73.3 & 73.3 & 76.8 & 75.6 & 0.0 [0.0, 0.0] & +2.3 [1.3, 3.3]$^{\ast}$ & $-$3.49 n.e. \\
\hline
\multicolumn{6}{|l|}{Difference in differences (affected $-$ unaffected repair effect)} & +31.6 [28.4, 34.9]$^{\ast}$ & & \\
\Xhline{0.5pt}
\end{tabularx}}
\caption{Shared gold-word-recipe results: 750 aligned Yoruba test records, ten-seed means. Brackets: record-bootstrap 95\% CIs. $^{\ast}$Holm $p<.05$ within this contrast family; TOST uses $\pm1$ F1.}
\label{tab:x3-shared}
\end{table*}

\begin{table*}[!t]
\centering
\textit{(a) All training arms}\\[2pt]
\setlength{\tabcolsep}{2pt}

\small
{\setlength{\tabcolsep}{\dimexpr\tabcolsep*9/10\relax}\begin{tabularx}{\linewidth}{|Z||l|r|r|r|r|r|r|r|r|}
\Xhline{1.25pt}
\rowcolor{hdrgray} \multicolumn{1}{|>{\centering\arraybackslash}p{\tableXwidth}||}{Backbone} & \multicolumn{1}{c|}{TF} & \multicolumn{1}{c|}{E/plain} & \multicolumn{1}{c|}{E/abs} & \multicolumn{1}{c|}{R/plain} & \multicolumn{1}{c|}{R/abs (KC)} & \multicolumn{1}{c|}{MinEnc} & \multicolumn{1}{c|}{N/raw} & \multicolumn{1}{c|}{W-proxy} & \multicolumn{1}{c|}{W-gold} \\
\hline\hline
mDeBERTa-v3 & 5.2.0 & 37.7$\pm$0.9 & 40.7$\pm$0.8 & 33.6$\pm$0.8 & 73.6$\pm$1.0 & 36.9$\pm$1.0 & 73.6$\pm$1.0 & 49.7$\pm$1.3 & 74.3$\pm$0.7 \\
XLM-R-large & 4.57.6 & 39.7$\pm$1.1 & 41.2$\pm$1.3 & 33.9$\pm$1.0 & 75.3$\pm$0.7 & 30.1$\pm$0.9 & 73.6$\pm$0.9 & 50.1$\pm$0.5 & 77.0$\pm$1.1 \\
AfroXLMR-large & 4.57.6 & 44.8$\pm$0.7 & 46.3$\pm$1.0 & 35.7$\pm$0.4 & 80.5$\pm$1.5 & 31.3$\pm$1.2 & 80.9$\pm$0.8 & 53.6$\pm$0.8 & 79.7$\pm$1.6 \\
Qwen2.5-1.5B & 5.2.0 & 16.4$\pm$1.2 & 17.2$\pm$1.3 & 17.6$\pm$0.8 & 37.6$\pm$1.1 & 16.7$\pm$0.6 & 36.8$\pm$1.6 & 17.4$\pm$1.5 & 45.4$\pm$1.2 \\
\hline\hline
XLM-R-large & 5.2.0 & 74.6$\pm$0.6 & 74.6$\pm$0.6 & 74.6$\pm$0.6 & 74.6$\pm$0.6 & 73.6$\pm$1.4 & 74.9$\pm$1.7 & 49.8$\pm$1.0 & 78.7$\pm$0.9 \\
mBERT & 5.2.0 & 73.3$\pm$1.6 & 73.3$\pm$1.6 & 73.3$\pm$1.6 & 73.3$\pm$1.6 & 73.3$\pm$1.6 & 76.8$\pm$1.2 & 48.0$\pm$1.0 & 75.6$\pm$1.1 \\
\Xhline{0.5pt}
\end{tabularx}}
\par\smallskip
\textit{(b) Planned contrasts}\\[2pt]
\setlength{\tabcolsep}{4pt}

\small
{\setlength{\tabcolsep}{\dimexpr\tabcolsep*5/6\relax}\begin{tabularx}{\linewidth}{|Z||l|r|r|r|r|}
\Xhline{1.25pt}
\rowcolor{hdrgray} \multicolumn{1}{|>{\centering\arraybackslash}p{\tableXwidth}||}{Backbone} & \multicolumn{1}{c|}{TF} & \multicolumn{1}{c|}{KC$-$E/plain} & \multicolumn{1}{c|}{Gold words$-$KC} & \multicolumn{1}{c|}{Exposure conc.} & \multicolumn{1}{c|}{KC$-$N (TOST)} \\
\hline\hline
mDeBERTa-v3 & 5.2.0 & +35.89 [32.32, 39.63]$^{\ast}$ & +0.79 [-0.58, 2.18] & $-$41.02 [-49.00, -33.58]$^{\ast}$ & $-$0.03 eq. \\
XLM-R-large & 4.57.6 & +35.60 [31.72, 39.65]$^{\ast}$ & +1.67 [0.55, 2.83] & $-$41.84 [-50.82, -33.49]$^{\ast}$ & +1.77 n.e. \\
AfroXLMR-large & 4.57.6 & +35.62 [31.82, 39.81]$^{\ast}$ & $-$0.77 [-2.06, 0.50] & $-$38.17 [-46.02, -30.73]$^{\ast}$ & $-$0.46 n.e. \\
Qwen2.5-1.5B & 5.2.0 & +21.17 [18.11, 24.26]$^{\ast}$ & +7.80 [6.28, 9.34]$^{\ast}$ & $-$24.07 [-30.50, -17.72]$^{\ast}$ & +0.80 n.e. \\
\hline\hline
XLM-R-large & 5.2.0 & 0.00 [0.00, 0.00] & +4.13 [2.76, 5.57]$^{\ast}$ & $-$0.14 [-3.67, 4.03] & $-$0.31 n.e. \\
mBERT & 5.2.0 & 0.00 [0.00, 0.00] & +2.28 [1.30, 3.27]$^{\ast}$ & $-$3.63 [-5.90, -1.44]$^{\ast}$ & $-$3.49 n.e. \\
\Xhline{0.5pt}
\end{tabularx}}
\caption{Aligned Yoruba (750 records). (a) F1 mean $\pm$ SD over ten seeds. E/R: endpoint/backoff; plain/abs: trimming alone/with historical Close; N/raw: joint NFC with source return. R/plain and R/abs are separately tuned. (b) All 19 planned contrasts and six TOST decisions; $^{\ast}$Holm $p<.05$ over 25 tests. Brackets: record-bootstrap 95\% CIs; equivalence margin $\pm1$ F1. Difference in differences: $+32.07$ $[28.89,35.40]$.}
\label{tab:x3-full}
\label{tab:x3-contrasts}
\end{table*}

\subsection{Projection, boundary replay and population sensitivity}
\label{sec:appendix-rr}
The GLiNER splitter and controlled PhoNER follow-ups appear in Appendices~\ref{sec:gliner-splitter} and~\ref{sec:controlled-phoner}. The following controls reuse the primary test set.

Overlap selects its recipe by development O/abs F1 from the same eight candidates, then trains seeds 101--110. Backoff and overlap assign identical labels and attain the same F1 with closing on five encoder pairs. Qwen differs on 112/1,090 records (152 labels): overlap/backoff with closing score 38.2/37.6 F1, with neither equivalence nor difference established (Holm $p=1$ for both). Six additional TOST and six paired tests join the original family (37 tests; equivalence margin $\pm1$ F1).

\paragraph{Fixed-checkpoint boundary replay and same-EGC unification.}
\label{sec:decoder-replay}
We re-decode endpoint, backoff, MinEnc and overlap checkpoints. The three closing rules have identical F1 in all 36 checkpoint groups and never harm a correct span. Historical Close reaches only nonspacing marks and whitespace, which is trimmed. A further verification re-decodes all 160 historical-Close cells---120 aligned-test cells from Table~\ref{tab:mdeberta-main} / Table~\ref{tab:x3-full} (six pairs $\times$ E/R $\times$ ten seeds) and 40 full-data KC cells from Table~\ref{tab:r79-full} (four backbones $\times$ ten seeds)---under same-EGC Close and Mn-only Close. Every cell yields identical span sets on every record (0 differing records, 0.00 max $|\Delta\text{F1}|$), so every reported KC score holds unchanged under the recommended same-EGC Close rule. Supplementary Table~S11 reports same-checkpoint plain scores and ten-seed event totals, not distinct entities. These plain scores differ from the separately tuned R/plain arm in Table~\ref{tab:x3-full}.

\paragraph{Aligned versus full populations.}
\label{sec:aligned-full}
Alignment is selective: retained/excluded test records differ in NFC-changing text (0.980/0.000), mark-final entities per record (0.368/0.056), mark-final share of entities (0.564/0.033), entities per record (1.013/1.840), and mean length (121.3/151.7 code points). We rescore the aligned-trained E/plain, KC and NFC checkpoints on all 1,000 records. Full-test F1 sums counts across subsets. Using one-decimal arm means, KC minus Endpoint on the 250 excluded records is $+7.6/+6.2/+7.8/+12.4$ F1 for mDeBERTa-v3~5.2.0, XLM-R~4.57.6, AfroXLMR~4.57.6 and Qwen2.5-1.5B~5.2.0, respectively; on the 750 aligned records it is $+35.9/+35.6/+35.7/+21.2$. The unaffected XLM-R~5.2.0 and mBERT~5.2.0 pairs have zero KC--Endpoint difference on both subsets.

\subsection{Full-data retraining and window sensitivity}
Full-data E/plain, KC and NFC retrain on all 1,441 Yoruba records and evaluate all 1,000 test records (Table~\ref{tab:r79-full}). Within each pair they share the recipe: mDeBERTa~5.2.0/XLM-R~4.57.6 use $3\times10^{-5}$/20 epochs; AfroXLMR~4.57.6 uses $2\times10^{-5}$/10; Qwen2.5-1.5B~5.2.0 uses $2\times10^{-5}$/20. mDeBERTa reuses the earlier full-data run. Four recovery contrasts and four TOST tests form separate Holm families; only mDeBERTa establishes KC--NFC equivalence. The three-seed 7B LoRA extension uses an untuned recipe: rank~16, $\alpha=32$, learning rate $10^{-4}$, ten epochs, frozen base and bf16 autocast; its test is uncorrected.

\begin{table*}[!t]
\centering\setlength{\tabcolsep}{2.5pt}
\small
\begin{tabular}{|l||l|r|r|r|l|l|l|l|}
\Xhline{1.25pt}
\rowcolor{hdrgray} \multicolumn{1}{|c||}{Backbone} & \multicolumn{1}{c|}{TF} & \multicolumn{1}{c|}{E} & \multicolumn{1}{c|}{KC} & \multicolumn{1}{c|}{N} & \multicolumn{1}{c|}{\ensuremath{\vcenter{\hbox{\shortstack[c]{\strut KC$-$E\\\strut 95\% CI}}}}} & \multicolumn{1}{c|}{\ensuremath{\vcenter{\hbox{\shortstack[c]{\strut Holm\\\strut $p$}}}}} & \multicolumn{1}{c|}{\ensuremath{\vcenter{\hbox{\shortstack[c]{\strut KC$-$N\\\strut 90\% seed CI}}}}} & \multicolumn{1}{c|}{\ensuremath{\vcenter{\hbox{\shortstack[c]{\strut Holm\\\strut TOST $p$}}}}} \\
\hline\hline
mDeBERTa-v3 & 5.2.0 & 52.69 & 74.53 & 74.55 & \makecell{$+$21.84\\$[19.07, 24.59]$} & 2.2e$-$11 & \makecell{$-$0.02\\$[-0.034,0.003]$} & $1.57\times10^{-14}$ \\
XLM-R & 4.57.6 & 55.29 & 77.61 & 78.18 & \makecell{$+$22.31\\$[19.61, 25.08]$} & 3.7e$-$11 & \makecell{$-$0.57\\$[-1.526,0.390]$} & 0.509 \\
AfroXLMR & 4.57.6 & 56.19 & 79.16 & 79.46 & \makecell{$+$22.97\\$[20.31, 25.74]$} & 8.6e$-$12 & \makecell{$-$0.30\\$[-1.573,0.976]$} & 0.509 \\
Qwen2.5-1.5B & 5.2.0 & 25.38 & 42.72 & 41.90 & \makecell{$+$17.34\\$[15.08, 19.66]$} & 3.7e$-$11 & \makecell{$+$0.82\\$[0.074,1.575]$} & 0.509 \\
\makecell[l]{Qwen2.5-7B\\(LoRA)} & 5.2.0 & 23.83 & 40.38 & 41.59 & $+$16.55 & 2e$-$4$^{\ast}$ & $-$1.21 & -- \\
\Xhline{0.5pt}
\end{tabular}
\caption{Original greedy-tag full-data Yoruba results (ten seeds; three for 7B LoRA). KC$-$E brackets: record-bootstrap 95\% CIs conditional on trained seeds. KC$-$N brackets: unadjusted paired-seed 90\% CIs; Holm TOST has four tests and margin $\pm1$ F1. $^{\ast}$Uncorrected three-seed test; 7B TOST not reported.}
\label{tab:r79-full}\label{tab:seed-equivalence}
\end{table*}

\paragraph{Qwen2.5-1.5B causal versus bidirectional attention.}
\label{sec:qwen-bidir}
To verify that the recovery finding does not depend on
\texttt{Qwen2ForTokenClassification}'s default causal mask, we rerun all
ten seeds (101--110, 60 valid cells with full reload checks) using the
frozen full-data Yoruba recipe under both causal and full bidirectional
attention masks (Table~\ref{tab:qwen-bidir} in the main text). Causal
means $\pm$ SDs are $25.25\pm0.69$ (E), $42.17\pm1.29$ (KC), and
$41.62\pm1.43$ (N); bidirectional means $\pm$ SDs are $45.44\pm1.17$ (E),
$65.53\pm0.47$ (KC), and $64.92\pm0.95$ (N). Paired-seed KC$-$E gains are
$+16.92$ $[15.95, 17.89]$ (causal, 10/10 seeds positive) and $+20.09$
$[19.12, 21.06]$ (bidirectional, 10/10 positive); the gain difference is
$+3.17$ $[1.72, 4.62]$. Bidirectional KC$-$N is $+0.61$ $[-0.21, 1.42]$
(causal KC$-$N: $+0.55$ $[-0.41, 1.51]$). Removing the mask raises
absolute F1 by $+23.35$ (KC) and $+23.30$ (N), while label loss remains
at the tokenizer.

\paragraph{Training-window eligibility.}\label{sec:window-audit}
A CPU audit requires both full-map addressable endpoints to remain inside the 256-token training window, holding order and collisions fixed. Yoruba labels are unchanged for mDeBERTa, XLM-R~4.57.6/5.2.0 and AfroXLMR; Qwen changes one entity in one record in both aligned/full training. Ten matched-seed Qwen retrainings compare historical and strict eligibility: strict removes 16 positive labels. Strict minus historical F1 is $-0.62$ $[-1.58,0.34]$ on all 1,000 test records, $-1.07$ $[-1.88,-0.26]$ on the 750 aligned records and $+0.18$ $[-1.85,+2.21]$ on the 250 excluded records (descriptive paired-seed 95\% CIs). The full and excluded intervals include zero; the aligned interval excludes it. These new single-GPU runs have historical-policy mean 42.17, versus 42.72 in the earlier four-GPU model-parallel batch. The contrast pairs policies within the new batch, not across batches. No labels change on the three Ghom\'al\'a' or YoNER pairs; mBERT, PhoNER and 7B are outside this audit.

\subsection{Legal IOB2 decoding}
\label{sec:legal-bio}
We reuse original full-data XLM-R, AfroXLMR and Qwen checkpoints (E, KC, NFC; seeds 101--110), holding logits, inputs, offsets and masks fixed. Greedy parsing opens a span at orphan/cross-type I tags; dynamic programming instead maximizes summed logits subject to legal IOB2 transitions. Special tokens are excluded; an already legal greedy path stays unchanged. Each arm keeps its trimming, closing and source return. Qwen uses the original 42.72-F1 weights, not the new window batch. mDeBERTa was outside the fixed pilot grid; its response remains unmeasured, with no model-specific exclusion criterion recorded.

Legal decoding improves every group in every seed (Table~\ref{tab:bio-full}); KC gains 2.44/2.63/21.61 on XLM-R/AfroXLMR/Qwen, while NFC gains 2.08/2.69/22.33. Holding legal decoding fixed, KC exceeds Endpoint by 22.95/23.23/24.46; KC--NFC differences of $-0.21/-0.35/+0.10$ do not establish equivalence. Thus, Qwen's original low scores include substantial tag-decoding loss, but recovery persists. All nine exploratory Holm-adjusted $p<2\times10^{-5}$. Across ten seeds, KC corrects 108/128/2,039 previously missed seed--gold-span cases while harming 6/17/23 correct cases. Supplementary Table S1 reports subsets and development scores. The decoder was fixed after a four-seed development pilot; both splits had been used previously, making this a post-result sensitivity analysis.

\begin{table*}[!t]
\centering
\small
\setlength{\tabcolsep}{5pt}
\begin{tabularx}{\linewidth}{|C||c|c|c|c|c|}
\Xhline{1.25pt}
\rowcolor{hdrgray} Backbone & TF & Arm & Greedy & Legal IOB2 & $\Delta$ [95\% CI] \\
\hline\hline
XLM-R & 4.57.6 & Endpoint/plain & 55.29 & 57.10 & 1.81 [1.34, 2.27] \\
XLM-R & 4.57.6 & \kc{} & 77.61 & 80.05 & 2.44 [2.06, 2.83] \\
XLM-R & 4.57.6 & Joint \nfc{} & 78.18 & 80.26 & 2.08 [1.65, 2.51] \\
\hline\hline
AfroXLMR & 4.57.6 & Endpoint/plain & 56.19 & 58.56 & 2.37 [2.10, 2.64] \\
AfroXLMR & 4.57.6 & \kc{} & 79.16 & 81.79 & 2.63 [2.20, 3.06] \\
AfroXLMR & 4.57.6 & Joint \nfc{} & 79.46 & 82.15 & 2.69 [1.95, 3.42] \\
\hline\hline
Qwen2.5-1.5B & 5.2.0 & Endpoint/plain & 25.38 & 39.87 & 14.49 [13.91, 15.06] \\
Qwen2.5-1.5B & 5.2.0 & \kc{} & 42.72 & 64.33 & 21.61 [20.29, 22.92] \\
Qwen2.5-1.5B & 5.2.0 & Joint \nfc{} & 41.90 & 64.23 & 22.33 [21.20, 23.46] \\
\Xhline{0.5pt}
\end{tabularx}
\caption{Legal IOB2 on all 1,000 Yoruba test records using original full-data checkpoints, ten seeds per row. Exact source-span F1; $\Delta$: legal minus greedy. Brackets: paired-seed $t$ 95\% CIs, not record-bootstrap intervals.}
\label{tab:bio-full}
\end{table*}

\subsection{Matched masking and tensor identity}
\label{sec:matched-controls}
Endpoint (E), masked endpoint (M) and Keep (R) use all 1,441 training records. M preserves retained positive labels but ignores visible overlapping tokens that E labels O when a full-map gold endpoint is unaddressable; it excludes truncation-only/collision-only drops. The mDeBERTa~5.2.0/XLM-R~4.57.6 pairs mask 3,679/3,886 token targets for 530/541 omitted entities. Each M pair retains one fully ignored record; no batch is fully ignored. This is a separately trained matched grid, not the earlier full-data checkpoints: ten seeds, fp32, batch 16, evaluation batch 32, length 256, $3\times10^{-5}$/20 epochs. Record orders match across arms. Historical and same-EGC Close return identical spans.

\begin{table*}[!t]
\centering
\small
\textit{(a) Matched supervision policies}\\[2pt]
\begin{tabular}{|l||l|r|r|}
\Xhline{1.25pt}
\rowcolor{hdrgray} \multicolumn{1}{|c||}{Pair} & \multicolumn{1}{c|}{Labels} & \multicolumn{1}{c|}{Plain} & \multicolumn{1}{c|}{Close} \\
\hline\hline
mDeBERTa 5.2 & Endpoint & $52.71\!\pm\!0.76$ & $55.17\!\pm\!0.92$ \\
 & Masked & $50.50\!\pm\!0.85$ & $66.88\!\pm\!1.48$ \\
 & Keep & $49.40\!\pm\!0.55$ & $73.85\!\pm\!0.87$ \\
\hline\hline
XLM-R 4.57 & Endpoint & $55.29\!\pm\!1.12$ & $56.91\!\pm\!1.06$ \\
 & Masked & $51.85\!\pm\!0.50$ & $70.42\!\pm\!1.18$ \\
 & Keep & $51.65\!\pm\!0.99$ & $77.61\!\pm\!1.33$ \\
\Xhline{0.5pt}
\end{tabular}
\par\smallskip
\textit{(b) All planned contrasts}\\[2pt]
\begin{tabular}{|l||l|r|r|r|r|}
\Xhline{1.25pt}
\rowcolor{hdrgray} \multicolumn{1}{|c||}{Pair} & \multicolumn{1}{c|}{Contrast} & \multicolumn{1}{c|}{$\Delta$ F1} & \multicolumn{1}{c|}{Seed 95\% CI} & \multicolumn{1}{c|}{Record 95\% CI} & \multicolumn{1}{c|}{Holm $p$} \\
\hline\hline
mDeBERTa 5.2 & M/plain $-$ E/plain & $-2.20$ & $[-2.75,-1.66]$ & $[-3.56,-0.80]$ & $3\times10^{-5}$ \\
 & R/plain $-$ M/plain & $-1.10$ & $[-1.76,-0.44]$ & $[-2.08,-0.08]$ & $0.0089$ \\
 & R/close $-$ M/close & $+6.96$ & $[5.86,8.07]$ & $[5.36,8.63]$ & $1.1\times10^{-6}$ \\
 & M/close $-$ M/plain & $+16.38$ & $[15.68,17.08]$ & $[14.10,18.75]$ & $1.1\times10^{-11}$ \\
\hline\hline
XLM-R 4.57 & M/plain $-$ E/plain & $-3.44$ & $[-4.34,-2.54]$ & $[-4.80,-1.99]$ & $3.5\times10^{-5}$ \\
 & R/plain $-$ M/plain & $-0.21$ & $[-0.81,0.40]$ & $[-1.06,0.68]$ & $0.46$ \\
 & R/close $-$ M/close & $+7.19$ & $[5.91,8.47]$ & $[5.74,8.64]$ & $2.3\times10^{-6}$ \\
 & M/close $-$ M/plain & $+18.57$ & $[17.81,19.32]$ & $[16.15,21.10]$ & $7.8\times10^{-12}$ \\
\Xhline{0.5pt}
\end{tabular}
\caption{Separately trained matched grid, full-data Yoruba and 1,000 test records; distinct from Table~\ref{tab:r79-full}. The matching XLM-R E/plain and R/close scores reflect deterministic reruns with the same recipe and seeds. (a) Mean $\pm$ SD over ten seeds; plain/close reuse each checkpoint. (b) Eight paired-seed contrasts form one Holm family. Seed: paired-$t$ 95\% CIs; Record: bootstrap 95\% CIs conditional on trained seeds. Both CIs are unadjusted. E/M/R: endpoint/masked/Keep.}
\label{tab:matched-mask}\label{tab:matched-mask-contrasts}
\end{table*}

M/plain falls 2.20/3.44 below E/plain; closing those M checkpoints adds 16.38/18.57. With closing fixed, M exceeds E by 11.71/13.51 (descriptive, outside the planned contrasts), and R exceeds M by 6.96/7.19. R/plain instead falls below M/plain by 1.10/0.21: only the former is significant. On 250 excluded, NFC-unchanged records, E/M/R score 68.96/75.51/75.01 for mDeBERTa and 72.55/77.96/79.43 for XLM-R; closing changes none. Omitting false negatives can therefore help unexposed text. For unaddressable-endpoint entities, closed E/M/R recall is 6.35/49.04/77.80\% and 4.10/55.23/81.56\%, respectively; this entity-defined denominator differs from full-test F1.

Table~\ref{tab:keep-alone-decomp} breaks down the four mDeBERTa-v3 arms of Table~\ref{tab:matched-mask}a by prediction count, TP, and F1 (ten-seed means). Keep/plain increases predicted spans from 867.4 to 1,357.6 while raising TP only from 550.1 to 636.7, because 315 of 721 false positives per seed are truncated one combining mark short (precision drops from 63.43 to 46.91). Adding Close converts those truncated spans into true positives without changing the prediction count.

\begin{table}[!t]
\centering
\small
\setlength{\tabcolsep}{4pt}
\begin{tabularx}{\columnwidth}{|Y||r|r|r|}
\Xhline{1.25pt}
\rowcolor{hdrgray} \multicolumn{1}{|>{\centering\arraybackslash}p{\tableXwidth}||}{Labels / decoding} & \multicolumn{1}{c|}{\#Pred} & \multicolumn{1}{c|}{TP} & \multicolumn{1}{c|}{F1} \\
\hline\hline
Endpoint / plain & 867.4 & 550.1 & 52.71 \\
Endpoint / Close & 867.4 & 575.8 & 55.17 \\
Keep / plain & 1,357.6 & 636.7 & 49.40 \\
Keep / Close & 1,357.6 & 951.7 & 73.85 \\
\Xhline{0.5pt}
\end{tabularx}
\caption{Decomposition of the four mDeBERTa-v3 arms in
Table~\ref{tab:matched-mask}a (ten-seed means on 1,000 Yoruba test
records). Under Keep/plain, 315 of 721 false positives per seed end one
combining mark short.}
\label{tab:keep-alone-decomp}
\end{table}

\paragraph{Joint-NFC train/serve mismatch.}
\label{sec:train-serve-mismatch}
Table~\ref{tab:train-serve-mismatch} tests serving full-data joint-NFC
checkpoints on unnormalized raw input without repeating normalization.
Across all four affected backbones, raw text is accepted silently (with
identical token IDs on all 1,000 records for mDeBERTa-v3 and
Qwen2.5-1.5B, and 957/1,000 for XLM-R and AfroXLMR), yet plain offset
decoding loses 12.6--26.6 F1. Applying same-EGC Close alone restores
every backbone to within 0.05 F1 without retraining.

\begin{table}[!t]
\centering
\footnotesize
\setlength{\tabcolsep}{2.2pt}
\begin{tabularx}{\columnwidth}{|Y||c|c|c|r|}
\Xhline{1.25pt}
\rowcolor{hdrgray} \multicolumn{1}{|>{\centering\arraybackslash}p{\tableXwidth}||}{Backbone (TF)} & \multicolumn{1}{c|}{NFC} & \multicolumn{1}{c|}{Raw/p} & \multicolumn{1}{c|}{Raw/C} & \multicolumn{1}{c|}{Recs} \\
\hline\hline
mDeBERTa-v3 (5.2) & 74.55 & 49.84 & 74.53 & 1,000 \\
Qwen2.5-1.5B (5.2) & 41.90 & 29.30 & 41.86 & 1,000 \\
XLM-R (4.57.6) & 78.07 & 52.03 & 78.07 & 957 \\
AfroXLMR (4.57.6) & 79.19 & 52.62 & 79.18 & 957 \\
\Xhline{0.5pt}
\end{tabularx}
\caption{Serving full-data joint-NFC checkpoints on raw test text
(ten-seed mean F1 on common-ID records). NFC: NFC+remap; Raw/p:
raw/plain; Raw/C: raw with same-EGC Close (no retraining).}
\label{tab:train-serve-mismatch}
\end{table}

\paragraph{KC--NFC tensor identity.}
\label{sec:tensor-identity}
At fixed tokenizer construction and length 256, we compare IDs, attention, labels, loss and trainable masks on 1,441/1,000/1,000 train/dev/test records. Every train/dev/test tensor matches for mDeBERTa, explaining its close agreement. XLM-R/AfroXLMR~4.57.6 differ on 298 training records; Qwen has identical IDs but different labels in one training and two test records. For identical-tensor records, prescribed fixed tags return identical source spans under both pipelines; this does not establish equality for arbitrary predictions. XLM-R~5.2.0 is the unaffected endpoint control, although KC and NFC input IDs differ on 1,064 training records.

\subsection{Fixed-recipe Trainer supervision controls}
\label{sec:trainer-controls}\label{sec:pilot-trainer}\label{sec:generality-pilots}
These studies train mDeBERTa-v3 with Transformers~5.2.0 \texttt{Trainer}, using our Endpoint and Keep labeling code rather than an unchanged \texttt{run\_ner.py}. Training retains 1,431 Yoruba records after removing ten whose NFC text matches either test set. The fixed recipe uses seeds 121--123, 20 epochs, length 256, batch 16, $3\times10^{-5}$, AdamW (weight decay 0.01), 10\% linear warm-up/decay and deterministic fp32, without development search. Same-seed initial weights match within compatible label spaces. Character arms share legal IOB2 and same-EGC Close, holding inputs and inference fixed within each matched contrast. Natural-spelling Endpoint retains 1,773/2,303 entities, drops 529 and rejects one collision; Keep retains 2,302. Evaluation uses Yoruba's 1,000 test records (1,220 entities) and YoNER's 2,520 records as zero-shot transfer within Yoruba. Pilot Keep improves all three seeds on both sets; the omission-study reruns use the same seeds and means, not independent replications.

\paragraph{Representation dose.}
\label{sec:representation-dose}
From NFC training text, a seed-fixed nested selection decomposes 0/10/100\% of 48,746 eligible EGCs (10\%: 4,874), with annotations remapped jointly. Within each dose inputs match; all Keep tensors equal zero-dose Endpoint, so Keep reuses that seed's zero-dose checkpoint. Zero dose has no drop and one collision; 10\% loses 79/67/81 entities and 594/488/543 positive labels; full dose loses 674 entities and 4,834 labels (40.32\%). F1 decreases across these three levels, not a general dose law. Raw/NFC evaluations agree; dose excludes one illegal-EGC YoNER record (2,519 remain). Natural-text Keep was trained separately but has identical ordered tensors and Yoruba predictions to zero-dose Endpoint.

\begin{table*}[!t]
\centering
\small
\setlength{\tabcolsep}{5pt}
\begin{tabularx}{\linewidth}{|C||c|c||c|c|}
\Xhline{1.25pt}
\multicolumn{5}{|l|}{\textit{(a) Decomposition dose, starting from NFC training text}} \\
\hline
\rowcolor{hdrgray} & \multicolumn{2}{c||}{Yoruba (1,000 records)} & \multicolumn{2}{c|}{YoNER (2,519 records)} \\
\hhline{|>{\arrayrulecolor{hdrgray}}->{\arrayrulecolor{black}}||-|-||-|-|}
\rowcolor{hdrgray} \multirow{-2}{*}{\graymergedcell{\tableXwidth}{EGC dose}} & Endpoint & Keep & Endpoint & Keep \\
\hline\hline
0\% & $76.98\pm0.49$ & $76.98\pm0.49$ & $60.96\pm0.77$ & $60.96\pm0.77$ \\
10\% & $75.44\pm1.15$ & $76.98\pm0.49$ & $59.96\pm0.56$ & $60.96\pm0.77$ \\
100\% & $51.39\pm0.63$ & $76.98\pm0.49$ & $55.62\pm0.32$ & $60.96\pm0.77$ \\
\hline\noalign{\vskip 2pt}\hline
\multicolumn{5}{|l|}{\textit{(b) Matched omissions and supervision workflows on natural-spelling training text}} \\
\hline
\rowcolor{hdrgray} Supervision / workflow & \multicolumn{2}{c||}{Yoruba (1,000 records)} & \multicolumn{2}{c|}{YoNER (2,520 records)} \\
\hline\hline
Endpoint & \multicolumn{2}{c||}{$57.19\pm0.92$} & \multicolumn{2}{c|}{$57.08\pm0.45$} \\
Matched random omission & \multicolumn{2}{c||}{$58.29\pm1.26$} & \multicolumn{2}{c|}{$54.73\pm0.65$} \\
Keep & \multicolumn{2}{c||}{$76.98\pm0.49$} & \multicolumn{2}{c|}{$60.93\pm0.77$} \\
Text-derived word-ID & \multicolumn{2}{c||}{$77.93\pm1.04$} & \multicolumn{2}{c|}{$60.50\pm0.75$} \\
\Xhline{0.5pt}
\end{tabularx}
\caption{Supervision controls on the same 1,431 Yoruba training records.
Exact source-span F1, mean $\pm$ sample SD over three seeds.
(a) Dose selects from 48,746 eligible EGCs. Keep reuses each seed's zero-dose checkpoint.
YoNER dose evaluations omit one record with an illegal EGC endpoint.
Natural-text Keep was run separately but has the same ordered training tensors
and Yoruba predictions as zero-dose Endpoint.
Both panels use legal IOB2 and same-EGC Close for character arms.
Word-ID uses word-level decoding.}
\label{tab:representation-dose}
\label{tab:supervision-workflows}
\end{table*}

\paragraph{Matched random omissions.}
\label{sec:matched-omission-control}
Starting from natural-text Keep labels, random whole-entity replacement with O removes exactly 3,672 positive tokens per seed, stratified by type, token count, four EGC-length bins and four training-frequency bins. Inputs, initialization and inference match. Masks overlap Endpoint omissions by about 64.7\%. Random-minus-Endpoint averages $+1.10$ F1 on Yoruba with mixed seed signs and $-2.35$ on YoNER with all signs negative; both trail Keep. Unicode-induced omissions are not consistently more harmful than matched random omissions. Mask choice and training randomness vary together, so the overlapping three-seed comparison does not establish pattern equivalence.

\paragraph{Text-derived word IDs.}
\label{sec:wordid-workflow}
The comparator groups runs of Unicode letters, numbers, marks and connector punctuation, separating other punctuation; it uses first-subtoken labels, legal word-BIO decoding and original word offsets, without gold segmentation. All records are eligible. Word-ID and Keep both retain 2,302/2,303 entities, losing one to truncation/collision respectively. Word-ID scores $77.93\pm1.04$/$60.50\pm0.75$ on Yoruba/YoNER versus Keep's $76.98\pm0.49$/$60.93\pm0.77$. Segmentation and decoding differ: this is a workflow comparison, not unchanged \texttt{run\_ner.py}. Word-ID shares the omission study's Endpoint and Keep controls.

\paragraph{Controlled Hangul and the negative XLM-R gate.}
\label{sec:controlled-hangul}\label{sec:xlmr-mechanism-gate}
Native KLUE has zero Endpoint drops (Table~\ref{tab:natural-workflow-full}). From 21,008 training records, we exclude 33 records with illegal-EGC annotation endpoints, remove canonical train/dev overlap and select 2,000 records by hash. Both arms train on Hangul-NFD; a 200-record mDeBERTa gate finds identical raw/NFD inputs. Endpoint/Keep retain 780/4,846 of 4,851 entities (4,068 Endpoint drops; three/five collisions). On 4,989/5,000 dev records, excluding 11 illegal-EGC records, three-seed F1 is $9.77\pm0.15$/$76.95\pm0.07$, identical in raw/NFD views. This is controlled evidence, not official KLUE scoring; no Korean word-ID or joint-NFC training was run.

On a different 200-record Korean sample, XLM-R~4.57.6/5.2.0 adds no drop under decomposition but changes every input tensor; its six planned training jobs were not run. Each view has 494 entities and the same one space-final missing endpoint. The separate 200-record Yoruba gate gives 70/292 drops under 4.57.6 and zero under 5.2.0, without a Yoruba tensor-change estimate. Thus, this gate provides no second-model Korean training comparison.
\section{Transfer and Other Consumers}
\label{sec:app-transfer}
\label{sec:exposure-supervision}

\subsection{Natural-text transfer and controlled Vietnamese}
\label{sec:transfer-gate}
The frozen transfer gate requires at least 50 endpoint alignment support flips and 100 test
records with an NFC-changing entity. Ghom\'al\'a' passes with 96 such
entities and 279 exposed records (333 spans); Ewe has three flips and
Mossi no exposed test span, so neither was trained. YoNER
\citep{falola2026yoner} fails with 32 flips, all in Blogs. Its preparation
excludes Movies because the pinned release contains missing labels,\footnote{The
\href{https://huggingface.co/datasets/Peasomama/MultidomainYorubaNER/resolve/f2b331026cdd1aa4ab3175d54a00276f732f2f7b/Multidomain\%20YoNER\%20Dataset.zip}{snapshot \texttt{f2b33102}}
contains literal \texttt{nan} tags in Movies.}
removes 55 train records matching validation/test under NFC, and retains
all 2,520 remaining-domain test records. Its full grid was rerun after a
format correction and prior prediction inspection; it remains exploratory.

Both datasets train five arms on three backbone--library pairs with ten
seeds, learning rate $3\times10^{-5}$ and 20 epochs, without target-language
tuning (Table~\ref{tab:r79-second}). Each has one nine-test Holm family.
On Ghom\'al\'a', only mDeBERTa establishes KC--overlap and KC--NFC equivalence;
XLM-R does not (Holm $p=0.51$--$0.74$). YoNER KC and overlap give identical
seed scores; KC--NFC equivalence holds for mDeBERTa, not XLM-R ($p=0.08$).

\begin{table*}[!t]
\centering
\small
\setlength{\tabcolsep}{3pt}
\begin{tabularx}{\linewidth}{|Z||c|c|c|c|c|c|c|c|}
\Xhline{1.25pt}
\rowcolor{hdrgray} \multicolumn{1}{|>{\centering\arraybackslash}p{\tableXwidth}||}{Backbone} & \multicolumn{1}{c|}{TF} & \multicolumn{1}{c|}{E} & \multicolumn{1}{c|}{\kc{}} & \multicolumn{1}{c|}{O} & \multicolumn{1}{c|}{N} & \multicolumn{1}{c|}{W} & \multicolumn{1}{c|}{\kc{} $-$ E} & \multicolumn{1}{c|}{Holm $p$} \\
\hline\hline
\multicolumn{9}{|l|}{\textit{Ghom\'al\'a' (bbj), 966 test records, 96 entities with unaddressable endpoints: passes the gate}} \\
\hline
mDeBERTa-v3 & 5.2.0 & 61.19 & 64.08 & 64.08 & 64.10 & 65.96 & $+$2.90 [1.55, 4.25] & 7.6e$-$4 \\
XLM-R & 4.57.6 & 64.06 & 67.89 & 67.56 & 67.73 & 68.93 & $+$3.83 [2.56, 5.11] & 3.2e$-$3 \\
XLM-R$^{\circ}$ & 5.2.0 & 68.29 & 68.29 & 67.55 & 68.42 & 69.52 & 0.00 (identical) & 1.0 \\
\hline\hline
\multicolumn{9}{|l|}{\textit{YoNER, 2,520 test records, 32 entities with unaddressable endpoints: fails the gate, exploratory}} \\
\hline
mDeBERTa-v3 & 5.2.0 & 76.22 & 76.39 & 76.39 & 76.39 & 78.64 & $+$0.17 & 0.64 \\
XLM-R & 4.57.6 & 76.74 & 77.79 & 77.79 & 77.69 & 78.78 & $+$1.05 & 0.024 \\
XLM-R$^{\circ}$ & 5.2.0 & 77.07 & 77.07 & 77.07 & 77.30 & 78.87 & 0.00 (identical) & 1.0 \\
\Xhline{0.5pt}
\end{tabularx}
\caption{Natural-text transfer: ten-seed mean F1; brackets are record-bootstrap
95\% CIs conditional on trained seeds. E/N/O/W: endpoint/plain, joint NFC,
overlap with Close, gold words. $^{\circ}$Unaffected per the census.}
\label{tab:r79-second}
\end{table*}

\paragraph{Controlled Vietnamese.}\label{sec:controlled-phoner}
PhoNER\_COVID19 \citep{truong2021phoner} (5,027/2,000/3,000 sentences,
ten types) is jointly converted to NFD word by word; rebuilt coordinates
preserve entity types and canonical surfaces. The frozen Yoruba
mDeBERTa-v3 gold-word recipe, without Vietnamese tuning (ten seeds,
Transformers 5.2.0), gives F1 $89.11\pm0.19$ for Endpoint/plain,
$94.19\pm0.12$ for backoff KC, $94.14\pm0.15$ for both overlap KC and
joint NFC, and $94.55\pm0.11$ for gold words. This is controlled
conversion. The gate-failing natural-text PhoNER study is reported in the
evidence package only.

\subsection{Pipeline aggregation and boundary repair}
\label{sec:pipeline-decomposition}
On 20 aligned-trained mDeBERTa-v3 checkpoints and 750 aligned Yoruba test
records, matching the released pipeline to the 256-token training window
leaves F1 unchanged. Trimming plus same-EGC Close reproduces native repaired
spans; neither operation alone explains the joint gain
(Table~\ref{tab:pipeline-decomposition}).

\begin{table}[!t]
\centering\setlength{\tabcolsep}{3pt}
\small
\begin{tabular}{|l||r|r|r|r|}
\Xhline{1.25pt}
\rowcolor{hdrgray} \multicolumn{1}{|c||}{Checkpoint} & \multicolumn{1}{c|}{Neither} & \multicolumn{1}{c|}{Trim} & \multicolumn{1}{c|}{Close} & \multicolumn{1}{c|}{Both} \\
\hline\hline
Endpoint & 14.29 & 37.68 & 14.94 & 40.74 \\
Keep & 13.26 & 33.62 & 29.89 & 73.56 \\
\Xhline{0.5pt}
\end{tabular}
\caption{Pipeline F1, ten checkpoints per labeling variant. Both means trim
then same-EGC Close. Matching the training window changes no score.
Both reproduces native decoding with Close and reduces final-mark truncations
from 41 to 4 (Endpoint) and 1,339 to 1 (Keep), summed over seeds.}
\label{tab:r79-pipeline}
\label{tab:pipeline-decomposition}
\end{table}

\paragraph{Word-trained checkpoints.}\label{sec:word-pipeline}
Ten separate gold-word checkpoints use Transformers 5.2.0 and the same
750 records. With supplied words, inputs match native inference. Prespecified
FIRST aggregation scores 32.57 F1, or 70.35 with Close; trimming changes
neither, versus native 74.35. Raw-input mode changes IDs on 682 records,
so its deficit is not solely aggregation. Supplementary Table~S6 retains
all 32 conditions.
Replacing the word-boundary heuristic with supplied word IDs holds logits,
inputs and checkpoints fixed. On the 764-record development set only,
FIRST+Close rises from $67.15\pm1.16$ to $71.35\pm1.01$ and reproduces native
spans. SIMPLE is unchanged; no held-out test
was run for this intervention (Supplementary Table~S2).

\subsection{Natural and controlled QA}
\label{sec:appendix-mlqa}
MLQA \citep{lewis2020mlqa} has zero P1 under raw--NFC and exact remapping.
Among 173,830 annotations, 1,605 change only the question, giving 3,210
mBERT/XLM-R cells. Commit \texttt{24bf470b} contains 98 language-pair files
and 46,418 unique answer anchors. With length 384, stride 128 and
only-context truncation, allocation changes without support/reconstruction
flips; two cells have stable gold-survival failures.

\paragraph{Controlled decomposition.}\label{sec:appendix-x5}
Pinned \texttt{deepset/xlm-roberta-large-squad2} and
\texttt{timpal0l/mdeberta-v3-base-squad2} run under Transformers 5.2.0.
Contexts and answers undergo joint NFD with exact offset remapping;
138 source-offset failures are excluded before inference. Standard SQuAD
normalization is not language-aware. Predicted offsets return to the source
without error. Supplementary Table~S10 reports XQuAD
\citep{artetxe2020crosslingual} and Korean TyDi QA GoldP
\citep{clark2020tydiqa}: XLM-R answer F1 falls from 29.89 to 0.68 in Korean
without any final-mark gold answers, and from 72.03 to 36.09 in Vietnamese;
Hindi/Thai do not deteriorate. mDeBERTa's largest decline is also in Korean, from 31.08 to 24.50.
The 192 Korean records differ from the 170-record held-out probe below.

Closing restores mDeBERTa's original exact match on Greek/Vietnamese,
without changing raw-text predictions; XLM-R predictions never change
(Table~\ref{tab:r79-qa}).
\begin{table*}[!t]
\centering
\small
\setlength{\tabcolsep}{3pt}
\begin{tabularx}{\linewidth}{|Z||c|c|c|c|c|c|c|c|}
\Xhline{1.25pt}
\rowcolor{hdrgray} \multicolumn{1}{|>{\centering\arraybackslash}p{\tableXwidth}||}{} & \multicolumn{1}{c|}{} & \multicolumn{3}{c|}{All questions} & \multicolumn{3}{c|}{Mark-final answers} & \multicolumn{1}{c|}{} \\
\hhline{|>{\arrayrulecolor{hdrgray}}->{\arrayrulecolor{black}}||>{\arrayrulecolor{hdrgray}}->{\arrayrulecolor{black}}|-|-|-|-|-|-|>{\arrayrulecolor{hdrgray}}->{\arrayrulecolor{black}}|}
\rowcolor{hdrgray} \multicolumn{1}{|>{\centering\arraybackslash}p{\tableXwidth}||}{\multirow{-2}{*}{\graymergedcell{\tableXwidth}{Model}}} & \multicolumn{1}{c|}{\multirow{-2}{*}{\graymergedtext{Lang.}{Lang.}}} & \multicolumn{1}{c|}{Raw} & \multicolumn{1}{c|}{\nfd{}} & \multicolumn{1}{c|}{+ Close} & \multicolumn{1}{c|}{Raw} & \multicolumn{1}{c|}{\nfd{}} & \multicolumn{1}{c|}{+ Close} & \multicolumn{1}{c|}{\multirow{-2}{*}{\graymergedtext{Chg.}{Chg.}}} \\
\hline\hline
mDeBERTa-v3 & el & 55.55 & 53.11 & 55.55 & 54.21 & 27.10 & 54.21 & 51 \\
mDeBERTa-v3 & vi & 51.39 & 50.13 & 51.39 & 34.07 & 17.58 & 34.07 & 35 \\
XLM-R & el & 54.20 & 50.84 & 50.84 & 56.07 & 45.79 & 45.79 & 0 \\
XLM-R & vi & 53.84 & 26.24 & 26.24 & 40.66 & 8.79 & 8.79 & 0 \\
\Xhline{0.5pt}
\end{tabularx}
\caption{QA exact match under NFD, on 1,190 Greek and 1,185 Vietnamese records.
Mark-final: 107 Greek and 91 Vietnamese answers. Chg.: predictions changed by Close.}
\label{tab:r79-qa}
\end{table*}

\paragraph{Input audit.}\label{sec:qa-input-audit}
NFD changes XLM-R IDs on all 2,375 records, versus none for mDeBERTa.
Its median full-sequence lengths rise 257$\to$402 (Greek) and
210$\to$510 (Vietnamese); counts above 384 rise 183$\to$680 and
71$\to$960. NFC restores text and IDs. Returning archived original
predictions preserves exact match (XLM-R 54.20/53.84; mDeBERTa 55.55/51.39),
with no noncontiguous rejection. This replay uses no new forward pass and
does not explain XLM-R's accuracy loss.

\paragraph{Fixed-model probes.}\label{sec:pilot-qa}
Yoruba NER reordering uses a frozen XLM-R Keep checkpoint, Transformers
4.57.6 and simple aggregation. Vietnamese XQuAD reordering and Korean
TyDi QA Hangul decomposition use the above mDeBERTa model
\citep{timpal0l2026mdebertasquad2}, length 384, stride 128 and maximum answer
length 64. Reordering starts from NFD; Hangul starts from NFC and decomposes
only syllables. Questions stay fixed. Document-separated dev/held-out sizes
are 20/250, 50/250 and 22/170; corpora were previously used.
The 170 Korean records contain 197 distinct gold source spans.
Coordinate F1 includes all acceptable spans; answer F1 uses SQuAD v1.1
normalization and best-reference whitespace-token scoring per question.
Scoring agrees with the prescribed QA evaluator.
Korean window IDs stay identical, while Close restores answer F1
25.38$\to$31.93. Vietnamese gains mainly from trimming; Yoruba's large
Close gain predates reordering (Table~\ref{tab:pilot-qa}).
\begin{table*}[!t]
\centering
\small
\setlength{\tabcolsep}{4pt}
\begin{tabularx}{\linewidth}{|l||C|C|C|C|C|C|}
\Xhline{1.25pt}
\rowcolor{hdrgray} \multicolumn{1}{|c||}{Task / metric} & \ensuremath{\vcenter{\hbox{\shortstack[c]{\strut Before\\\strut original}}}} & \ensuremath{\vcenter{\hbox{\shortstack[c]{\strut After\\\strut original}}}} & \ensuremath{\vcenter{\hbox{\shortstack[c]{\strut Before\\\strut trim}}}} & \ensuremath{\vcenter{\hbox{\shortstack[c]{\strut After\\\strut trim}}}} & \ensuremath{\vcenter{\hbox{\shortstack[c]{\strut After\\\strut Close}}}} & \ensuremath{\vcenter{\hbox{\shortstack[c]{\strut After\\\strut trim + Close}}}} \\
\hline\hline
Yoruba NER / coordinates & 43.75 & 42.88 & 43.75 & 42.88 & 73.13 & 73.13 \\
Vietnamese QA / coordinates & 2.11 & 2.11 & 32.07 & 32.07 & 2.11 & 32.91 \\
Korean QA / coordinates & 0.57 & 0.00 & 7.43 & 0.00 & 0.57 & 7.43 \\
\hline\hline
Vietnamese QA / answer & 68.78 & 68.78 & 68.78 & 68.78 & 69.77 & 69.77 \\
Korean QA / answer & 31.93 & 25.38 & 31.93 & 25.38 & 31.93 & 31.93 \\
\Xhline{0.5pt}
\end{tabularx}
\caption{Held-out fixed-model probes, with F1 in percentage points.
Yoruba and Vietnamese each have 250 records, Korean 170. Before/after refer
to the controlled canonical transformation. Coordinate and answer
scores have different definitions and denominators.}
\label{tab:pilot-qa}
\end{table*}

\subsection{Scope of Close}
\label{sec:pilot-specificity}
Five constructed groups contain 100 predictions each. Both Close and
unconditional expansion to enclosing EGC boundaries repair all 100 missing
final marks and preserve all 100 correct predictions. Missing whole EGCs,
wrong types and wrong occurrences each retain zero F1 under both rules.
On fixed endpoint/Keep checkpoint replays (750 records and 760 gold spans
each), both rules raise exact span-and-label F1 from 38.37 to 40.92 and
32.49 to 72.29, respectively, adding 15/321 matches and losing none.
Their TP/P/G counts agree, but outputs differ on 11/1,500 record--checkpoint
pairs. There is no measured advantage to Close's restriction over expanding
both endpoints.

\subsection{Grounding generated strings}
\begin{table*}[!t]
\centering
\small
\setlength{\tabcolsep}{3pt}
\begin{tabularx}{\linewidth}{|l||C|C|C|C|C|C|C|C|}
\Xhline{1.25pt}
\rowcolor{hdrgray} \multicolumn{1}{|c||}{} & \multicolumn{2}{c|}{Raw F1} & \multicolumn{2}{c|}{NFC F1} & \multicolumn{2}{c|}{Raw exp.\ rec.} & \multicolumn{1}{c|}{} & \multicolumn{1}{c|}{} \\
\hhline{|>{\arrayrulecolor{hdrgray}}->{\arrayrulecolor{black}}||-|-|-|-|-|-|>{\arrayrulecolor{hdrgray}}->{\arrayrulecolor{black}}|>{\arrayrulecolor{hdrgray}}->{\arrayrulecolor{black}}|}
\rowcolor{hdrgray} \multicolumn{1}{|c||}{\multirow{-2}{*}{\graymergedtext{Mistral-Small-24B}{Model}}} & \multicolumn{1}{c|}{Exact} & \multicolumn{1}{c|}{Canon.} & \multicolumn{1}{c|}{Exact} & \multicolumn{1}{c|}{Canon.} & \multicolumn{1}{c|}{Exact} & \multicolumn{1}{c|}{Canon.} & \multicolumn{1}{c|}{\multirow{-2}{*}{\graymergedcell{\tableXwidth}{\nfc{} out}}} & \multicolumn{1}{c|}{\multirow{-2}{*}{\graymergedcell{\tableXwidth}{Invalid}}} \\
\hline\hline
Qwen2.5-7B & 28.15 & 45.19 & 28.02 & 45.26 & 0.0 & 31.5 & 100\% & 215 \\
Qwen3-8B & 30.76 & 45.84 & 30.75 & 45.82 & 0.0 & 33.8 & 100\% & 121 \\
Qwen3-32B & 35.34 & 57.00 & 35.19 & 57.09 & 0.0 & 43.3 & 100\% & 1 \\
Qwen2.5-72B & 31.20 & 56.11 & 31.10 & 55.93 & 0.0 & 49.5 & 100\% & 172 \\
\hline\hline
Mistral-Small-24B & 54.01 & 54.01 & 33.48 & 52.31 & 40.0 & 39.9 & 29\% & 17 \\
Mistral-Nemo-12B$^{\ast}$ & 42.42 & 42.50 & 28.48 & 45.26 & 34.7 & 34.8 & -- & 109 \\
Phi-4-14B$^{\ast}$ & 46.91 & 46.91 & 28.44 & 46.16 & 33.7 & 33.7 & -- & 140 \\
Llama-3.1-8B & 51.09 & 51.09 & 31.30 & 50.77 & 40.6 & 40.5 & -- & 35 \\
Gemma-3-27B & 60.66 & 60.66 & 35.67 & 61.26 & 49.4 & 49.3 & -- & 137 \\
\Xhline{0.5pt}
\end{tabularx}
\caption{Nine-model, five-family extraction: full-Yoruba micro-F1 (1,000
records, raw and NFC inputs scored against raw gold) and recall on 3,402
exposed entities (raw input; NFC-input exact exposed recall is 0.0 for
all models). NFC out: NFC share on 735 non-NFC Yoruba records (original
five models). Invalid: Yoruba records without valid JSON.
$^{\ast}$Ungated non-preregistered additions; Llama-3.1-8B and
Gemma-3-27B are preregistered.}
\label{tab:r79-llm}
\end{table*}
\label{sec:llm-protocol}
Nine instruction-tuned models from five families
\citep{qwen2024qwen25,qwen2025qwen3,mistral2025small,mistral2024nemo,abdin2024phi4,grattafiori2024llama3,gemmateam2025gemma3}
generate fixed outputs for exact-string lookup, canonical grounding and
canonical grounding plus Close. Full F1 uses 1,000 Yoruba test records;
a separate four-language cohort has 2,330 records and 3,402 exposed gold
entities, supporting recall only (Table~\ref{tab:r79-llm}). Both raw and
NFC inputs are scored against raw gold. Invalid JSON yields no predictions
but stays in evaluation; its frequency alone does not quantify lost F1.

\paragraph{Prompt and generation.}
Each language uses five fixed raw training demonstrations containing an
entity and at most 512 characters. After excluding evaluated text hashes,
selection shuffles sorted training IDs with seed 20261003. Demonstrations
stay fixed across views. The system requests only a JSON object with key
\texttt{entities}, containing \texttt{text}/\texttt{label} objects, labels
DATE/LOC/ORG/PER and exact source spelling. User messages contain
\texttt{Source:}, a newline and text; demonstration JSON responses alternate
before the query. Pinned chat templates add a generation prompt; Qwen3
thinking is disabled. vLLM 0.8.5.post1 uses temperature 0, seed 1, batch 8,
at most 1,024 output tokens and context 8,192. Overlength prompts are rejected.
Malformed JSON, extra keys or invalid labels invalidate the whole record.
Exact prompts, parsers and receipts are located through the evidence index.

\paragraph{Occurrence allocation and scoring.}
Exact lookup enumerates overlapping raw substrings and accepts only a
unique occurrence. Canonical grounding unions those occurrences with
candidates whose normalized prefix, surface and suffix agree with an NFC
source match, accepting only a unique candidate. Ambiguity is rejected
without gold allocation or joint assignment across predictions. Unique
exact matches may end inside an EGC; this operational grounder therefore
does not enforce all conditions of Eq.~\ref{eq:span-correspondence}.
Close extends only within the final EGC across natively unaddressable
characters. TP span--label matches are deduplicated, but every parsed
prediction, including duplicates and ungrounded outputs, stays in the
precision denominator.

Canonical matching can introduce ambiguity: Mistral's exposed raw-input
TP falls from 1,361 to 1,357 of 3,402 gold entities (40.0$\to$39.9 recall), across three records,
because each lost match acquires a second canonical candidate. Full-Yoruba
TP remains 623/1,220. Raw-Yoruba ambiguity affects 23--47 records under
exact and 38--47 under canonical lookup. With NFC input, exact exposed
recall is zero for every model; canonical recall differs from raw by less
than 0.3 points. Close changes no full-test F1. Only Qwen2.5-7B triggers it
on exposed data: four unique Ghom\'al\'a' records per view, adding two matches
and losing none in each.

In 200 constructed contexts, both rules recover all 67 single-occurrence
targets. With composed/decomposed occurrences together, exact matching
accepts all 67 but selects the wrong target in 34; canonical matching
rejects all. Both reject 66 three-occurrence cases. Correct local anchors
resolve all targets, but these are supplied, not model outputs; cached
gold spans do not identify every generated mention's intended occurrence.

\paragraph{Additional matcher baselines (E1).}
Table~\ref{tab:llm-matchers} compares canonical grounding against nine
additional matchers on the exact same raw-input Yoruba generations for
the five original models. NFKC ties canonical grounding on every model
(Yoruba has no compatibility characters). Strip marks exceeds canonical
grounding by 0.20 F1 on Qwen2.5-7B with 4 correct and 2 wrong
diacritic-only rewrites, while trailing on the other four models.
Character fuzzy matching (@90) exceeds canonical grounding on
Mistral-Small (56.87 vs.\ 54.01) only because its \emph{best} policy
selects one candidate instead of rejecting ambiguous outputs; across the
five models it also returns 32 rewritten spans (31 wrong, including 4
wrong occurrences on Mistral-Small), versus 0 for canonical grounding.

\begin{table*}[!t]
\centering
\small
\setlength{\tabcolsep}{3pt}
\begin{tabularx}{\linewidth}{|Y||l|r|r|r|r|r|r|}
\Xhline{1.25pt}
\rowcolor{hdrgray} \multicolumn{1}{|>{\centering\arraybackslash}p{\tableXwidth}||}{Matcher} & \multicolumn{1}{c|}{Policy} & \multicolumn{1}{c|}{Q2.5-7B} & \multicolumn{1}{c|}{Q3-8B} & \multicolumn{1}{c|}{Q3-32B} & \multicolumn{1}{c|}{Q2.5-72B} & \multicolumn{1}{c|}{Mistral-S} & \multicolumn{1}{c|}{Rewr.\ (FP)} \\
\hline\hline
Exact & unique & 28.15 & 30.76 & 35.34 & 31.20 & 54.01 & 0 (0) \\
Canonical (ours) & unique & 45.19 & 45.84 & 57.00 & 56.11 & 54.01 & 0 (0) \\
NFKC & unique & 45.19 & 45.84 & 57.00 & 56.11 & 54.01 & 0 (0) \\
Casefold & unique & 28.25 & 30.76 & 35.43 & 31.44 & 54.01 & 12 (7) \\
NFKC+casefold & unique & 45.29 & 45.84 & 57.17 & 56.43 & 54.01 & 22 (15) \\
Strip marks & unique & 45.39 & 45.57 & 56.74 & 55.79 & 53.66 & 11 (6) \\
Strip marks+casefold & unique & 45.19 & 45.40 & 56.65 & 56.03 & 53.40 & 32 (21) \\
Whitespace & unique & 28.15 & 30.76 & 35.34 & 31.20 & 54.01 & 2 (2) \\
RapidFuzz char @90 & best & 29.83 & 32.95 & 37.83 & 33.43 & 56.87 & 32 (31) \\
RapidFuzz token @90 & best & 29.34 & 32.16 & 36.97 & 32.71 & 54.44 & 33 (30) \\
difflib token @90 & best & 29.34 & 32.16 & 36.97 & 32.71 & 54.44 & 33 (30) \\
\Xhline{0.5pt}
\end{tabularx}
\caption{Full matcher comparison on fixed raw-input generations across
1,000 Yoruba test records (micro-F1). Rewr.\ (FP): total accepted
non-canonically-equivalent rewritten spans (and false positives among
them) summed across the five models.}
\label{tab:llm-matchers}
\end{table*}

\paragraph{Order-based disambiguation (E2).}
Table~\ref{tab:llm-order} reports ambiguity rejections and
inference-time order disambiguation on raw Yoruba test outputs. Across
1,222 testable model--record pairs with at least two unique anchors,
1,173 follow source order. Monotone assignment resolves 195 of 293
rejected predictions across the five models (149 correct, 46 wrong;
76.4\% precision), gaining $+$1.0 to $+$4.2 F1 over uniqueness. Because a
substantial fraction of recovered assignments are wrong, we keep
uniqueness as the lossless default and report order-based recovery
alongside it.

\begin{table*}[!t]
\centering
\small
\setlength{\tabcolsep}{3pt}
\begin{tabularx}{\linewidth}{|l||r|r|C|C|C|r|c|}
\Xhline{1.25pt}
\rowcolor{hdrgray} \multicolumn{1}{|c||}{Model} & \multicolumn{1}{c|}{Amb.} & \multicolumn{1}{c|}{Unique} & \multicolumn{1}{>{\centering\arraybackslash}p{\tableXwidth}|}{Multip.\ (ok/bad)} & \multicolumn{1}{>{\centering\arraybackslash}p{\tableXwidth}|}{Monotone (ok/bad)} & \multicolumn{1}{>{\centering\arraybackslash}p{\tableXwidth}|}{Cursor (ok/bad)} & \multicolumn{1}{c|}{Oracle} & \multicolumn{1}{c|}{Ordered} \\
\hline\hline
Qwen2.5-7B & 39 & 45.19 & 45.19 (0/0) & 46.18 (10/4) & 47.67 (25/14) & 47.77 & 135/148 \\
Qwen3-8B & 49 & 45.84 & 45.84 (0/0) & 47.94 (24/5) & 48.82 (34/14) & 48.90 & 220/228 \\
Qwen3-32B & 57 & 57.00 & 57.77 (9/3) & 59.31 (27/8) & 60.59 (42/13) & 60.76 & 268/277 \\
Qwen2.5-72B & 77 & 56.11 & 58.81 (34/5) & 60.33 (54/12) & 60.72 (58/18) & 60.80 & 310/316 \\
Mistral-Small & 71 & 54.01 & 56.09 (24/8) & 56.96 (34/17) & 57.74 (43/21) & 58.08 & 240/253 \\
\Xhline{0.5pt}
\end{tabularx}
\caption{Ambiguity and inference-time order disambiguation on raw Yoruba
test generations (micro-F1; ok/bad: recovered gold / non-gold spans).
Oracle: any-gold upper bound. Ordered: records with $\ge$2 unique anchors
appearing in source order (total 1,173/1,222).}
\label{tab:llm-order}
\end{table*}

\paragraph{Generation versus source grounding.}
Table~\ref{tab:llm-gen-vs-ground} separates entity-generation accuracy
(canonical string match, ignoring position) from end-to-end grounded F1.
On the four Qwen models, canonical matching adds 172--313 correct
matches while increasing ambiguity rejections by 13--21 per model.

\begin{table}[!t]
\centering
\footnotesize
\setlength{\tabcolsep}{2.2pt}
\begin{tabularx}{\columnwidth}{|Y||r|r|r|r|c|}
\Xhline{1.25pt}
\rowcolor{hdrgray} \multicolumn{1}{|>{\centering\arraybackslash}p{\tableXwidth}||}{Model} & \multicolumn{1}{c|}{Gen.} & \multicolumn{1}{c|}{Exact} & \multicolumn{1}{c|}{Canon.} & \multicolumn{1}{c|}{$\Delta$TP} & \multicolumn{1}{c|}{Amb.\ (E/C)} \\
\hline\hline
Qwen2.5-7B & 47.77 & 28.15 & 45.19 & $+$172 & 24/39 \\
Qwen3-8B & 48.90 & 30.76 & 45.84 & $+$172 & 34/49 \\
Qwen3-32B & 60.76 & 35.34 & 57.00 & $+$253 & 44/57 \\
Qwen2.5-72B & 60.80 & 31.20 & 56.11 & $+$313 & 56/77 \\
Mistral-S & 58.08 & 54.01 & 54.01 & 0 & 71/71 \\
\Xhline{0.5pt}
\end{tabularx}
\caption{Canonical entity-generation F1 (position ignored) versus
end-to-end exact (E) and canonical (C) grounded F1 on 1,000 raw Yoruba
test records. $\Delta$TP: added correct matches from canonical grounding.
Amb.\ (E/C): rejected ambiguous outputs.}
\label{tab:llm-gen-vs-ground}
\end{table}

\section{Resources and Reproducibility}
\label{sec:app-evidence}
\label{sec:appendix-boundaries}

\subsection{Resources and release scope}
\label{sec:resource-terms}

MasakhaNER-X annotations use CC BY-NC 4.0; underlying news retains its
source terms. MLQA uses CC BY-SA 3.0, XQuAD \citep{artetxe2020crosslingual}
and KLUE \citep{park2021klue} CC BY-SA 4.0, and TyDi QA Apache 2.0.\footnote{\href{https://github.com/google-deepmind/xquad/blob/7d30520c717524000f0d9d2f9c10a069acd9d285/CC-BY-SA4.0.txt}{XQuAD license}; \href{https://github.com/KLUE-benchmark/KLUE/blob/main/License.md}{KLUE license}, accessed 12 October 2026.}
The UD treebanks \citep{demarneffe2021ud} Vietnamese-VTB
\citep{nguyen2009vtb}, Bengali-BRU and Naija-NSC use CC BY-SA 4.0;
Hindi-HDTB \citep{palmer2009hindi} uses CC BY-NC-SA 4.0.\footnote{Fixed license snapshots:
\href{https://github.com/UniversalDependencies/UD_Vietnamese-VTB/blob/3c971fd1c5d03561e00b267d3d0057b81a9bea84/LICENSE.txt}{Vietnamese-VTB},
\href{https://github.com/UniversalDependencies/UD_Bengali-BRU/blob/368fd57f51577cbb26bde10ac361927a45688d97/LICENSE.txt}{Bengali-BRU},
\href{https://github.com/UniversalDependencies/UD_Naija-NSC/blob/e1208ebb7111cf1180964d5a0012b6b273752324/LICENSE.txt}{Naija-NSC},
\href{https://github.com/UniversalDependencies/UD_Hindi-HDTB/blob/71630e5d38d65fa1af8c295fc70f5f05c662498f/LICENSE.txt}{Hindi-HDTB}, accessed 24 September 2026. Receipts pin content and terms, not acquisition-time repository revisions.}
Wikipedia dumps use CC BY-SA 4.0/GFDL; OpenNER aggregates use CC BY 4.0.
The Hub manifest retains declared licenses. Unsupported tag schemes
are excluded without retaining text or evidence, including \texttt{beki/privy}.

YoNER \citep{falola2026yoner}, snapshot \texttt{f2b33102}, is publicly
accessible but its reuse permission remains unverified; we exclude its
text from release. PhoNER\_COVID19 \citep{truong2021phoner} permits research
or educational use without redistribution of original or modified data.
Only its derived counts are included.

Model terms are MIT for mDeBERTa-v3, XLM-R, AfroXLMR, Phi-4-14B and the
mDeBERTa QA checkpoint; Apache 2.0 for mBERT, Qwen2.5-1.5B, GLiNER,
Qwen2.5-7B-Instruct, Qwen3-8B/32B, Mistral-Nemo-Instruct-2407 and
Mistral-Small-24B; CC BY 4.0 for the XLM-R QA checkpoint; the Qwen
license for Qwen2.5-72B-Instruct; the Llama 3.1 Community License for
Llama-3.1-8B-Instruct; and the Gemma Terms of Use for Gemma-3-27B-it.
The submitted supplement contains code, protocols and text-free evidence;
reproduction requires separately licensed data and model/tokenizer assets.
The evidence index maps results to artifacts.

\subsection{Runtime}
\label{sec:appendix-provenance}

The main NER grid uses deterministic fp32 on NVIDIA H20 (60.3 GPU-hours
for the primary grid). NER follow-ups use H20 or RTX 3090; only
7B LoRA uses bf16 autocast. Post-review additions run the 60-cell
Qwen2.5-1.5B causal/bidirectional control and vLLM inference for four
additional LLMs (Llama-3.1-8B, Gemma-3-27B, Phi-4-14B, Mistral-Nemo-12B)
on single H20 GPUs. Tokenizer audits, interface probes and
blank-model spaCy training run on CPU.

Runtime locks record audit Python/UCD 3.14.4/16.0.0, spaCy Python/UCD
3.10.12/13.0.0, \texttt{regex} 2026.2.19, Transformers \citep{wolf2020transformers}/Tokenizers
5.2.0/0.22.2 and spaCy/Thinc/NumPy 3.8.16/8.3.13/2.2.6.
The census uses batch size 64 without a seed; training recipes and seeds
accompany their comparisons.

\subsection{Evidence availability}

Replay and metric recomputation are not independent reruns. Tokenizer
checks share the producer's backend. Some census subcounts are historical
aggregates; additional natural-corpus surveys lack independent replay.
Recovered spaCy outputs support 24-seed score/interval recomputation but
lack prepared gold and input/order hashes; five-seed payloads are missing.

Controlled-supervision artifacts retain predictions and reload records,
not weights; duplicate Keep preparations were discarded after ordered-tensor
digest checks. Cached generations, Korean QA annotations and YoNER
preparation lack complete source-to-export replay. Closing-specificity and
repeated-occurrence outputs lack successful process receipts. The evidence
index records these limits and study-specific inputs.

Earlier development studies used different recipes or populations and
support no claim in this paper; Supplementary Table~S5 summarizes them.
The supplement's checker reports a loaded tokenizer's active normalizer and
endpoint flips on built-in probes and user spans. User spans must have
EGC-aligned boundaries, which callers must verify, because canonical
separability alone does not establish EGC alignment.

%% file: supplementary_archival_body.tex
\begin{table*}[!tp]
\begin{minipage}[t]{\columnwidth}
\normalsize
\section*{Supplementary Archival Tables}
The main paper retains the findings, conditions and caveats of these comparisons. This file preserves their detailed rows for inspection. No new experiment is reported here.
\end{minipage}\hfill
\begin{minipage}[t]{\columnwidth}
\normalsize
\section*{Archival table S1}
Full-data Yoruba checkpoints from the original ten-seed grid are decoded twice with fixed logits. The development means include the four pilot seeds and six additional seeds. They do not form a new replication. The paper retains the full-test paired contrasts. KC uses backoff Keep with historical Close. Joint NFC normalizes both source text and annotations. XLM-R and AfroXLMR are the large models under Transformers 4.57.6, and Qwen2.5-1.5B uses 5.2.0.
\end{minipage}
\par\medskip
{
    \centering
\small
\setlength{\tabcolsep}{4pt}
\begin{tabularx}{\linewidth}{|C||c|c|c|c|c|c|c|}
\Xhline{1.25pt}
\rowcolor{hdrgray} & & \multicolumn{2}{c|}{Full} & \multicolumn{2}{c|}{Aligned} & \multicolumn{2}{c|}{Excluded} \\
\hhline{|>{\arrayrulecolor{hdrgray}}->{\arrayrulecolor{black}}||>{\arrayrulecolor{hdrgray}}->{\arrayrulecolor{black}}|-|-|-|-|-|-|}
\rowcolor{hdrgray} \multirow{-2}{*}{\graymergedcell{\tableXwidth}{Backbone}} & \multirow{-2}{*}{\graymergedtext{Endpoint/plain}{Arm}} & G & L & G & L & G & L \\
\hline\hline
\multicolumn{8}{|l|}{Test} \\
\hline
XLM-R & Endpoint/plain & 55.29 & 57.10 & 41.45 & 42.71 & 72.55 & 75.14 \\
XLM-R & \kc{} & 77.61 & 80.05 & 76.50 & 79.07 & 79.43 & 81.65 \\
XLM-R & Joint \nfc{} & 78.18 & 80.26 & 77.49 & 79.75 & 79.30 & 81.07 \\
\hline\hline
AfroXLMR & Endpoint/plain & 56.19 & 58.56 & 42.85 & 44.76 & 73.06 & 76.16 \\
AfroXLMR & \kc{} & 79.16 & 81.79 & 78.16 & 80.56 & 80.79 & 83.80 \\
AfroXLMR & Joint \nfc{} & 79.46 & 82.15 & 78.53 & 81.03 & 80.98 & 83.97 \\
\hline\hline
Qwen2.5-1.5B & Endpoint/plain & 25.38 & 39.87 & 16.37 & 26.25 & 37.14 & 57.78 \\
Qwen2.5-1.5B & \kc{} & 42.72 & 64.33 & 39.13 & 62.75 & 48.59 & 66.90 \\
Qwen2.5-1.5B & Joint \nfc{} & 41.90 & 64.23 & 38.36 & 62.57 & 47.63 & 66.94 \\
\hline\hline
\multicolumn{8}{|l|}{Development (pilot and additional seeds combined)} \\
\hline
XLM-R & Endpoint/plain & 50.43 & 53.14 & 41.28 & 43.80 & 68.46 & 71.48 \\
XLM-R & \kc{} & 70.80 & 73.79 & 70.69 & 73.99 & 71.08 & 73.31 \\
XLM-R & Joint \nfc{} & 70.70 & 73.32 & 70.33 & 73.16 & 71.62 & 73.71 \\
\hline\hline
AfroXLMR & Endpoint/plain & 54.34 & 57.25 & 46.27 & 49.27 & 70.82 & 73.43 \\
AfroXLMR & \kc{} & 75.10 & 77.91 & 75.93 & 78.81 & 72.99 & 75.61 \\
AfroXLMR & Joint \nfc{} & 75.80 & 78.50 & 76.56 & 79.27 & 73.83 & 76.49 \\
\hline\hline
Qwen2.5-1.5B & Endpoint/plain & 22.64 & 36.30 & 14.52 & 25.21 & 38.77 & 58.17 \\
Qwen2.5-1.5B & \kc{} & 34.02 & 57.05 & 32.18 & 56.37 & 38.57 & 58.73 \\
Qwen2.5-1.5B & Joint \nfc{} & 33.35 & 57.00 & 31.40 & 56.04 & 38.13 & 59.33 \\
\hline
\end{tabularx}
\par}
\caption{Descriptive F1 by population for the legal IOB2 diagnostic
    (ten-seed means, full-data training). Test: 1,000 records, with 750
    aligned and 250 excluded. Development: 1,000 records, with 764 aligned
    and 236 excluded. G/L: greedy/legal IOB2.}
    \label{tab:bio-subsets}
\end{table*}

\begin{table*}[!tp]
\begin{minipage}[t]{\columnwidth}
\normalsize
\section*{Archival table S2}
This development-only diagnostic reuses ten gold-word-trained mDeBERTa-v3 checkpoints. Supplying token-to-word IDs changes aggregation while holding inputs and logits fixed. The paper reports the 4.21-F1 mean gain and its scope.
\par\medskip
{
    \centering
\small
\setlength{\tabcolsep}{2.5pt}
\begin{tabularx}{\linewidth}{|C||C|c|c|c|c|}
\Xhline{1.25pt}
\rowcolor{hdrgray} Grouping & Aggregation & Neither & Trim & Close & Both \\
\hline\hline
Released heuristic & SIMPLE & $27.98$ & $27.98$ & $52.92$ & $52.92$ \\
Released heuristic & FIRST & $33.65$ & $33.65$ & $67.15$ & $67.15$ \\
Released heuristic & AVERAGE & $34.91$ & $34.91$ & $67.57$ & $67.57$ \\
Released heuristic & MAX & $34.56$ & $34.56$ & $66.56$ & $66.56$ \\
\hline\hline
Word IDs & SIMPLE & $27.98$ & $27.98$ & $52.92$ & $52.92$ \\
Word IDs & FIRST & $35.70$ & $35.70$ & $71.35$ & $71.35$ \\
Word IDs & AVERAGE & $35.87$ & $35.87$ & $69.62$ & $69.62$ \\
Word IDs & MAX & $35.94$ & $35.94$ & $69.09$ & $69.09$ \\
\hline\hline
\multicolumn{2}{|c||}{Native word decoder} & \multicolumn{4}{c|}{$71.35$} \\
\Xhline{0.5pt}
\end{tabularx}
\par}
\caption{Development-only word-ID diagnostic: all 32 conditions on 764
    aligned Yoruba records (F1 mean over ten seeds). Both: trim then same-EGC Close.
    Native word-decoder F1 is the separate reference.}
    \label{tab:wordid-dev}
\end{minipage}\hfill
\begin{minipage}[t]{\columnwidth}
\normalsize
\section*{Archival table S3}
The historical five-seed spaCy study compares raw/native, NFC/common and NFC/all training. The common arm uses the intersection of alignable training spans. This is distinct from the later 24-seed study.
\par\medskip
{
    \centering
\small
    \setlength{\tabcolsep}{2.5pt}
    {\setlength{\tabcolsep}{\dimexpr\tabcolsep*4/5\relax}\begin{tabularx}{\linewidth}{|Y||r|r|r|r|}
\Xhline{1.25pt}
        \rowcolor{hdrgray} \multicolumn{1}{|>{\centering\arraybackslash}p{\tableXwidth}||}{Alignment state} & \multicolumn{1}{c|}{Train} & \multicolumn{1}{c|}{Dev} & \multicolumn{1}{c|}{Test} & \multicolumn{1}{c|}{Total} \\
\hline\hline
        Valid in both & 2,208 & 1,008 & 1,152 & 4,368 \\
        Invalid in both & 38 & 24 & 37 & 99 \\
        Raw invalid, \nfc{} valid & 59 & 18 & 31 & 108 \\
\hline
        Gold spans & 2,305 & 1,050 & 1,220 & 4,575 \\
\Xhline{0.5pt}
    \end{tabularx}}
\par}
\caption{Strict-alignment counts for Yoruba gold entity spans
    under raw and joint-\nfc{} encoding.}
    \label{tab:ner-alignment-states}
\end{minipage}
\end{table*}

\begin{table*}[!tp]
\begin{minipage}[t]{\columnwidth}
\normalsize
\section*{Archival table S4}
The same historical spaCy comparison is reported per seed here. Differences use unrounded scores. These are the five original seeds, not five additional runs.
\end{minipage}
\par\medskip
{
    \centering
\small
    \setlength{\tabcolsep}{3pt}
    {\setlength{\tabcolsep}{\dimexpr\tabcolsep*6/7\relax}\begin{tabularx}{\linewidth}{|l||r|r|r|r|r|Y|}
\Xhline{1.25pt}
        \rowcolor{hdrgray} \multicolumn{1}{|c||}{Full-test entity micro-F1 (points)} & \multicolumn{1}{c|}{13} & \multicolumn{1}{c|}{17} & \multicolumn{1}{c|}{23} & \multicolumn{1}{c|}{29} & \multicolumn{1}{c|}{31} & \multicolumn{1}{>{\centering\arraybackslash}p{\tableXwidth}|}{Mean $\pm$ sample SD} \\
\hline\hline
        Raw/native & 65.33 & 61.25 & 63.56 & 63.10 & 62.90 & $63.23\pm1.46$ \\
        \nfc{}/common & 64.99 & 65.88 & 64.95 & 65.64 & 65.18 & $65.33\pm0.41$ \\
        \nfc{}/all & 67.15 & 66.37 & 67.15 & 66.18 & 68.83 & $67.13\pm1.04$ \\
\hline\hline
        \nfc{}/common $-$ raw & $-0.34$ & $+4.62$ & $+1.39$ & $+2.54$ & $+2.27$ & $+2.10\pm1.81$ \\
        \nfc{}/all $-$ \nfc{}/common & $+2.16$ & $+0.49$ & $+2.20$ & $+0.54$ & $+3.65$ & $+1.81\pm1.32$ \\
        \nfc{}/all $-$ raw & $+1.82$ & $+5.11$ & $+3.58$ & $+3.08$ & $+5.92$ & $+3.90\pm1.63$ \\
\Xhline{0.5pt}
    \end{tabularx}}
\par}
\caption{Five matched seeds: primary raw/native versus \nfc/all, with exploratory
\nfc/common. Deltas and aggregates use unrounded scores.}
    \label{tab:ner-seeds}
\end{table*}

\begin{table*}[!tp]
\begin{minipage}[t]{\columnwidth}
\normalsize
\section*{Archival table S5}
These earlier studies motivated the final design. Their recipes, populations and execution checks differ from the main experiments.
\end{minipage}\hfill
\begin{minipage}[t]{\columnwidth}
\normalsize
No main-text performance claim rests on these runs. Arm letters are E: endpoint, O: minimum-enclosing offset hull, R: backoff, N: joint NFC, and W: text-derived words.
\end{minipage}
\par\medskip
{
    \centering
\small
    {\setlength{\tabcolsep}{\dimexpr\tabcolsep*4/5\relax}{\setlength{\tabcolsep}{\dimexpr\tabcolsep*3/4\relax}\begin{tabularx}{\linewidth}{|l||L{0.27\textwidth}|Y|L{0.23\textwidth}|}
\Xhline{1.25pt}
        \rowcolor{hdrgray} \multicolumn{1}{|c||}{Study} & \multicolumn{1}{>{\centering\arraybackslash}p{0.27\textwidth}|}{Setting} & \multicolumn{1}{>{\centering\arraybackslash}p{\tableXwidth}|}{Outcome (full-test F1)} & \multicolumn{1}{>{\centering\arraybackslash}p{0.23\textwidth}|}{Evidence limitation} \\
\hline\hline
        mDeBERTa-v3 & 3 seeds, 1,000 test records, one untuned recipe &
            R/absorbing 68.89 vs.\ E/plain 47.55, same direction as
            the main ten-seed study & untuned recipe, text-derived words \\
        E9 & Qwen2.5-0.5B and XLM-R base, raw vs.\ joint \nfc{}, 5 seeds &
            Qwen gap $+15.91$ $[14.56,17.26]$. XLM-R gap $+2.48$, where no gap
            was predicted & model and tokenizer both differ, amended protocol \\
        E13 & Qwen consumer swap, four arms & minimum enclosing loses $1.01$
            instead of recovering part of the gap & reruns spread up to 2.39 F1 \\
        E14 & Qwen, backoff and decode absorption & $+16.40$ $[14.92,17.88]$
            over endpoint projection, and $+1.14$ $[-0.78,3.06]$ over joint
            \nfc{} & one model and corpus, reruns move 0.28--0.65 \\
        E15 & two decoders on saved Qwen tags & decoder gain $+12.88$ with
            backoff vs.\ $+0.90$ with endpoint labels & historical runs only \\
        Matrix & Qwen, 5 Yoruba and 3 PhoNER seeds, E/O/R/N/W & descriptive
            saved-output scores & 13 of 39 executions change tags on reload \\
\Xhline{0.5pt}
    \end{tabularx}}}
\par}
\caption{Development studies. Brackets: paired-seed Student-$t$ 95\% CIs
(five seeds in E9 and E14). Arm letters follow each study's protocol.}
    \label{tab:earlier}
\end{table*}

\begin{table*}[!tp]
\begin{minipage}[t]{\columnwidth}
\normalsize
\section*{Archival table S6}
Word-trained checkpoints: complete pipeline conditions.
\par\medskip
{
    \centering
\small
\setlength{\tabcolsep}{3pt}
\begin{tabularx}{\linewidth}{|C||c|c|c|c|c|}
\Xhline{1.25pt}
\rowcolor{hdrgray} Input & Aggregation & Neither & Trim & Close & Both \\
\hline\hline
Raw & SIMPLE & $6.37$ & $26.83$ & $16.05$ & $56.41$ \\
Raw & FIRST & $4.21$ & $19.42$ & $7.78$ & $39.91$ \\
Raw & AVERAGE & $2.45$ & $19.39$ & $4.82$ & $39.32$ \\
Raw & MAX & $2.74$ & $21.10$ & $5.27$ & $42.05$ \\
\hline\hline
Words & SIMPLE & $27.66$ & $27.66$ & $56.54$ & $56.54$ \\
Words & FIRST & $32.57$ & $32.57$ & $70.35$ & $70.35$ \\
Words & AVERAGE & $33.89$ & $33.89$ & $71.27$ & $71.27$ \\
Words & MAX & $33.36$ & $33.36$ & $70.12$ & $70.12$ \\
\Xhline{0.5pt}
\end{tabularx}
\par}
\caption{Word-trained mDeBERTa-v3: all 32 pipeline conditions on 750 aligned
    Yoruba test records (F1 mean over ten seeds). Both: trim then same-EGC Close.
    Each row reuses its predictions.}
    \label{tab:word-pipeline-test}
\end{minipage}\hfill
\begin{minipage}[t]{\columnwidth}
\normalsize
\section*{Archival table S7}
Tokenizer encode--decode round trips.
\par\medskip
{
    \centering
    \small
    \setlength{\tabcolsep}{3pt}
    \small
    {\setlength{\tabcolsep}{\dimexpr\tabcolsep*6/7\relax}
    \begin{tabularx}{\linewidth}{|Z||r|r|r|r|r|}
    \Xhline{1.25pt}
    \rowcolor{hdrgray}
    \multicolumn{1}{|>{\centering\arraybackslash}p{\tableXwidth}||}{}
    & \multicolumn{1}{c|}{}
    & \multicolumn{2}{c|}{raw arm}
    & \multicolumn{2}{c|}{\nfc{} arm} \\
    \hhline{|>{\arrayrulecolor{hdrgray}}->{\arrayrulecolor{black}}||>{\arrayrulecolor{hdrgray}}->{\arrayrulecolor{black}}|-|-|-|-|}
    \rowcolor{hdrgray}
    \multicolumn{1}{|>{\centering\arraybackslash}p{\tableXwidth}||}{\multirow{-2}{*}{\graymergedcell{\tableXwidth}{Group}}}
    & \multicolumn{1}{c|}{\multirow{-2}{*}{\graymergedtext{Rows}{Rows}}}
    & \multicolumn{1}{c|}{X}
    & \multicolumn{1}{c|}{M}
    & \multicolumn{1}{c|}{X}
    & \multicolumn{1}{c|}{M} \\
    \hline\hline
        Composing, lossless & 5 & 0 & 0 & 3,402 & 0 \\
        None, lossless & 5 & 3,402 & 0 & 3,402 & 0 \\
        DeepSeek-V3 (Auto) & 1 & 0 & 3,402 & 1,392 & 1,604 \\
        Accent stripping & 5 & 0 & 3,402 & 0 & 3,402 \\
        mBART-50 & 1 & 0 & 13 & 3,357 & 13 \\
        NLLB-200 & 1 & 0 & 4 & 3,397 & 4 \\
        mDeBERTa-v3 & 1 & 0 & 1 & 3,400 & 1 \\
        XLM-R family & 4 & 3,324 & 45 & 3,357 & 13 \\
        mBERT cased & 1 & 2,290 & 1,050 & 3,058 & 278 \\
        mT5 & 1 & 3,356 & 45 & 3,400 & 1 \\
\Xhline{0.5pt}
    \end{tabularx}}
\par}
\caption{Encode--decode recovery (3,402 eligible surfaces per loading row).
    X denotes exact recovery, and M denotes mark deletion under \nfd{}. Rows with identical
    counts are grouped.}
    \label{tab:e7-decode}
\end{minipage}
\par\medskip
\begin{minipage}[t]{\columnwidth}
\normalsize
\section*{Archival table S8}
Hub census regrouping.
\par\medskip
{
    \centering
\small
\setlength{\tabcolsep}{3pt}
{\setlength{\tabcolsep}{\dimexpr\tabcolsep*4/5\relax}\begin{tabularx}{\linewidth}{|Y||r|r|r|r|}
\Xhline{1.25pt}
\rowcolor{hdrgray} \multicolumn{1}{|>{\centering\arraybackslash}p{\tableXwidth}||}{Group} & \multicolumn{1}{c|}{Repos} & \multicolumn{1}{c|}{Load.} & \multicolumn{1}{c|}{Aff.} & \multicolumn{1}{c|}{DL (\%)} \\
\hline\hline
All non-test & 234 & 202 & 93 & 50.2\% \\
Cased/multilingual & 74 & 57 & 9 & 11.0\% \\
English stripping & 20 & 20 & 20 & 100.0\% \\
Other/unclassified & 140 & 125 & 64 & 50.1\% \\
\Xhline{0.5pt}
\end{tabularx}}
\par}
\caption{Hub download shares under Transformers 5.2.0, excluding test
    repositories. Load./Aff.: loaded/affected repositories. DL: lower bound
    on each group's affected download share, retaining failed loads.}
    \label{tab:rr-hub}
\end{minipage}
\end{table*}

\begin{table*}[!tp]
\begin{minipage}[t]{\columnwidth}
\normalsize
\section*{Archival tables S9--S11}
These tables retain the census distributions, controlled QA stress test and
projection/re-decoding grid; the main paper states their key findings.
\end{minipage}
\par\medskip
{
\centering
\small
\begin{minipage}[t]{0.32\textwidth}
\centering
\begin{tabularx}{\linewidth}[t]{|X|r|}
\Xhline{1.25pt}
\rowcolor{hdrgray} \multicolumn{1}{|>{\centering\arraybackslash}p{\tableXwidth}|}{Change region} & \multicolumn{1}{c|}{Spans} \\
\hline\hline
Unchanged record & 81,914 \\
Prefix only & 1,571 \\
Suffix only & 1,820 \\
Prefix + suffix & 2,209 \\
Inside only & 233 \\
Inside + suffix & 579 \\
Prefix + inside & 667 \\
All three & 1,923 \\\hline
Changed record & 9,002 \\
Inside-changing & 3,402 \\\hline
\end{tabularx}
\end{minipage}\hfill
\begin{minipage}[t]{0.32\textwidth}
\centering
\begin{tabularx}{\linewidth}[t]{|X|r|r|}
\Xhline{1.25pt}
\rowcolor{hdrgray} \multicolumn{1}{|>{\centering\arraybackslash}p{\tableXwidth}|}{Split/type} & \multicolumn{1}{c|}{Native} & \multicolumn{1}{c|}{Eligible} \\
\hline\hline
Train & 40,655 & 1,653 \\
Dev & 22,611 & 752 \\
Test & 27,650 & 997 \\\hline\hline
DATE & 13,447 & 632 \\
LOC & 29,102 & 1,439 \\
ORG & 18,715 & 527 \\
PER & 29,652 & 804 \\\hline
Total & 90,916 & 3,402 \\\hline
\end{tabularx}
\end{minipage}\hfill
\begin{minipage}[t]{0.32\textwidth}
\centering
\begin{tabularx}{\linewidth}[t]{|X|r|r|r|}
\Xhline{1.25pt}
\rowcolor{hdrgray} \multicolumn{1}{|>{\centering\arraybackslash}p{\tableXwidth}|}{Lang.} & \multicolumn{1}{c|}{Elig.} & \multicolumn{1}{c|}{Crit.} & \multicolumn{1}{c|}{P1} \\
\hline\hline
bbj & 883 & 78 & 81 \\
ewe & 192 & 12 & 26 \\
mos & 253 & 9 & 17 \\
yor & 2,074 & 874 & 1,284 \\\hline
Total & 3,402 & 973 & 1,408 \\\hline
\end{tabularx}
\end{minipage}
\par}
\caption{Census construction and minimum-enclosing localization. Left: mutually exclusive change regions (the last two rows are totals). Middle: annotation counts by split/type. Right: eligible and distinct critical annotations, and critical tokenizer--annotation cells. Native label marginals are historical server aggregates whose source rows are unavailable in the portable numeric-audit inputs; eligible marginals are recountable.}
\label{tab:census-construction}\label{tab:data-inventory}\label{tab:language}
\par\medskip
\begin{minipage}[t]{\columnwidth}
\normalsize
{
\centering\setlength{\tabcolsep}{3pt}
\small
\begin{tabular}{|l||r|r|r|r|}
\Xhline{1.25pt}
\rowcolor{hdrgray} \multicolumn{1}{|c||}{Lang.} & \multicolumn{1}{c|}{$n$} & \multicolumn{1}{c|}{Final} & \multicolumn{1}{c|}{\ensuremath{\vcenter{\hbox{\shortstack[c]{\strut XLM-R\\\strut orig./NFD}}}}} & \multicolumn{1}{c|}{\ensuremath{\vcenter{\hbox{\shortstack[c]{\strut mDeBERTa\\\strut orig./NFD}}}}} \\
\hline\hline
ara & 1,164 & 2 & 63.36/60.61 & 56.68/56.66 \\
ell & 1,190 & 107 & 72.86/67.05 & 71.33/69.03 \\
hin & 1,177 & 0 & 65.31/65.81 & 65.23/65.23 \\
kor & 192 & 0 & 29.89/0.68 & 31.08/24.50 \\
tha & 1,180 & 0 & 61.19/61.33 & 59.15/59.15 \\
vie & 1,185 & 91 & 72.03/36.09 & 67.52/66.79 \\
\Xhline{0.5pt}
\end{tabular}
\par}
\caption{QA answer F1 before/after joint NFD. Final counts mark-final gold
answers after conversion. Korean's 192 records differ from the 170-record
held-out probe in the main paper (Appendix E.3).}
\label{tab:x5}
\end{minipage}
\par\medskip
{
\small
\centering\setlength{\tabcolsep}{3pt}
\begin{tabular}{|l||l|r|r|r|r|r|l|r|}
\Xhline{1.25pt}
\rowcolor{hdrgray} \multicolumn{1}{|c||}{Backbone} & \multicolumn{1}{c|}{TF} & \multicolumn{1}{c|}{\ensuremath{\vcenter{\hbox{\shortstack[c]{\strut Backoff\\\strut plain}}}}} & \multicolumn{1}{c|}{\ensuremath{\vcenter{\hbox{\shortstack[c]{\strut Overlap\\\strut plain}}}}} & \multicolumn{1}{c|}{\ensuremath{\vcenter{\hbox{\shortstack[c]{\strut Overlap\\\strut Close}}}}} & \multicolumn{1}{c|}{\ensuremath{\vcenter{\hbox{\shortstack[c]{\strut MinEnc\\\strut Close}}}}} & \multicolumn{1}{c|}{\ensuremath{\vcenter{\hbox{\shortstack[c]{\strut Diff.\\\strut records}}}}} & \multicolumn{1}{c|}{\ensuremath{\vcenter{\hbox{\shortstack[c]{\strut Back.$-$Over.\\\strut TOST}}}}} & \multicolumn{1}{c|}{\ensuremath{\vcenter{\hbox{\shortstack[c]{\strut Corrected/\\\strut harmed}}}}} \\
\hline\hline
mDeBERTa-v3 & 5.2.0 & 33.6 & 33.6 & 73.6 & 39.5$\pm$1.0 & 0 & +0.00 eq. & 3,210/0 \\
XLM-R & 4.57.6 & 34.3 & 34.3 & 75.3 & 32.2$\pm$1.3 & 0 & +0.00 eq. & 3,272/0 \\
AfroXLMR & 4.57.6 & 36.0 & 36.0 & 80.5 & 34.6$\pm$1.8 & 0 & +0.00 eq. & 3,486/0 \\
Qwen2.5-1.5B & 5.2.0 & 17.6 & 18.1 & 38.2 & 18.4$\pm$0.7 & 112 & -0.66 n.e. & 1,863/0 \\
XLM-R & 5.2.0 & 74.6 & 74.6 & 74.6 & 73.6$\pm$1.4 & 0 & +0.00 eq. & 0/0 \\
mBERT & 5.2.0 & 73.3 & 73.3 & 73.3 & 73.3$\pm$1.6 & 0 & +0.00 eq. & 0/0 \\
\Xhline{0.5pt}
\end{tabular}
\par}
\caption{Projection and same-checkpoint boundary controls on 750 aligned records (ten-seed F1). Same-checkpoint backoff/plain differs from separately tuned R/plain in the main paper's aligned eight-arm grid (Appendix D.1). Diff. records: training records with differing labels. Back.$-$Over.: backoff minus overlap with closing; TOST uses $\pm1$ F1 and Holm over 37 tests. Corrected/harmed events sum ten Keep/backoff checkpoints. Other repeated columns appear in the main paper's aligned eight-arm grid (Appendix D.1).}
\label{tab:rr-overlap}\label{tab:rr-decoders}
\end{table*}